\documentclass{article}

\usepackage{iclr2027_conference,times}
\usepackage{amsmath,amsfonts,bm}

\def\figref#1{figure~\ref{#1}}
\def\Figref#1{Figure~\ref{#1}}

\def\secref#1{section~\ref{#1}}

\def\eqref#1{equation~\ref{#1}}

\def\1{\bm{1}}

\def\vzero{{\bm{0}}}

\def\vmu{{\bm{\mu}}}
\def\vtheta{{\bm{\theta}}}
\def\va{{\bm{a}}}

\def\vc{{\bm{c}}}
\def\vd{{\bm{d}}}
\def\ve{{\bm{e}}}

\def\vg{{\bm{g}}}

\def\vm{{\bm{m}}}

\def\vu{{\bm{u}}}
\def\vv{{\bm{v}}}
\def\vw{{\bm{w}}}
\def\vx{{\bm{x}}}
\def\vy{{\bm{y}}}
\def\vz{{\bm{z}}}

\def\mH{{\bm{H}}}
\def\mI{{\bm{I}}}
\def\mJ{{\bm{J}}}

\def\mN{{\bm{N}}}

\def\mP{{\bm{P}}}

\def\mSigma{{\bm{\Sigma}}}

\DeclareMathAlphabet{\mathsfit}{\encodingdefault}{\sfdefault}{m}{sl}
\SetMathAlphabet{\mathsfit}{bold}{\encodingdefault}{\sfdefault}{bx}{n}

\newcommand{\E}{\mathbb{E}}

\newcommand{\R}{\mathbb{R}}

\usepackage[utf8]{inputenc}
\usepackage[T1]{fontenc}
\usepackage{amsmath,amssymb,amsthm}
\usepackage{graphicx}
\usepackage{hyperref}
\usepackage{url}
\usepackage{booktabs}
\usepackage{array}
\usepackage{multirow}
\usepackage{float}
\usepackage{placeins}
\usepackage{caption}
\usepackage{subcaption}
\usepackage{enumitem}
\usepackage{microtype}
\usepackage{algorithm}
\usepackage{algpseudocode}
\usepackage{xcolor}
\usepackage{bm}
\usepackage{listings}

\definecolor{darkcyan}{RGB}{0, 140, 150}
\definecolor{darkpink}{RGB}{190, 70, 120}
\definecolor{agamcomment}{RGB}{70,70,70}
\definecolor{agamadded}{RGB}{0,114,178}

\lstdefinestyle{agampy}{
  language=Python,
  basicstyle=\ttfamily\footnotesize,
  keywordstyle=\color{black}\bfseries,
  commentstyle=\color{agamcomment}\itshape,
  moredelim=[is][\color{agamadded}\bfseries]{`}{`},
  showstringspaces=false,
  columns=fullflexible,
  keepspaces=true,
  aboveskip=2pt,
  belowskip=2pt,
  xleftmargin=4pt,
}

\hypersetup{
  colorlinks=true,
  linkcolor=blue!70!black,
  citecolor=green!50!black,
  urlcolor=blue!80!black,
  pdftitle={AGAM: Alignment-Gated Momentum for Deep Learning Optimization},
  pdfauthor={Omar AlSuwaidi, Mohamed AlHajri, Yusra Abdulrahman}
}

\newtheorem{theorem}{Theorem}[section]
\newtheorem{lemma}[theorem]{Lemma}
\newtheorem{proposition}[theorem]{Proposition}
\newtheorem{corollary}[theorem]{Corollary}
\theoremstyle{remark}
\newtheorem{remark}[theorem]{Remark}
\theoremstyle{plain}
\newtheorem{assumption}{Assumption}

\newcommand{\layer}[1]{^{(#1)}}
\newcommand{\cosal}{\psi}
\newcommand{\inner}[2]{\langle #1, #2 \rangle}
\DeclareMathOperator{\cossim}{cossim}
\newcommand{\mmap}{\mathcal{M}}
\newcommand{\umap}{\mathcal{U}}
\newcommand{\gt}{{\vg_{t}}}
\newcommand{\gk}{{\vg\layer{k}_{t}}}
\newcommand{\mt}[1]{{\vm_{#1}}}
\newcommand{\mk}[1]{{\vm\layer{k}_{#1}}}
\newcommand{\ut}{{\vu_{t}}}
\newcommand{\uk}{{\vu\layer{k}_{t}}}
\newcommand{\gamt}{{\gamma_{t}}}
\newcommand{\gamk}{{\gamma_{t}^{(k)}}}
\newcommand{\beff}{\beta^{(k)}_{\mathrm{eff},t}}
\newcommand{\meff}{\vm_{\mathrm{eff},t}}
\newcommand{\hmeff}{\hat{\vm}_{\mathrm{eff},t}}
\newcommand{\meffk}{\vm^{(k)}_{\mathrm{eff},t}}
\newcommand{\ueff}{\vu_{\mathrm{eff},t}}
\newcommand{\ueffk}{\vu^{(k)}_{\mathrm{eff},t}}
\newcommand{\usgd}{\vu_{t}^{\text{SGD}}}
\newcommand{\usgdm}{\vu_{t}^{\text{SGDM}}}
\newcommand{\uagamsgd}{\vu_{t}^{\text{AGAM-SGD}}}
\newcommand{\uadam}{\vu_{t}^{\text{Adam}}}
\newcommand{\uagamadam}{\vu_{t}^{\text{AGAM-Adam}}}
\newcommand{\uagamadamw}{\vu_{t}^{\text{AGAM-AdamW}}}
\newcommand{\ulion}{\vu_{t}^{\text{Lion}}}
\newcommand{\uagamlion}{\vu_{t}^{\text{AGAM-Lion}}}

\def\vxi{{\bm{\xi}}}
\def\vdelta{{\bm{\delta}}}
\def\vF{{\bm{F}}}
\def\mzero{{\bm{0}}}
\DeclareMathOperator{\tr}{tr}

\definecolor{agmhue}{HTML}{FFE9A8}
\newcommand{\agmhl}[1]{{\setlength{\fboxsep}{1.6pt}\colorbox{agmhue}{#1}}}
\def\figref#1{Figure~\ref{#1}}
\def\eqref#1{Equation~\ref{#1}}
\def\secref#1{Section~\ref{#1}}
\def\appref#1{Appendix~\ref{#1}}
\def\Appref#1{Appendix~\ref{#1}}
\def\thmref#1{Theorem~\ref{#1}}
\def\lemref#1{Lemma~\ref{#1}}
\def\propref#1{Proposition~\ref{#1}}
\def\remref#1{Remark~\ref{#1}}
\def\Propref#1{Proposition~\ref{#1}}
\def\tabref#1{Table~\ref{#1}}
\def\Tabref#1{Table~\ref{#1}}

\title{AGAM: Alignment-Gated Momentum for Deep Learning Optimization}

\author{Omar AlSuwaidi$^{1}$ \quad Mohamed AlHajri$^{2}$ \quad Yusra Abdulrahman$^{1}$ \\
  $^{1}$Khalifa University \quad $^{2}$American University of Sharjah \\
\texttt{\{100067942,\,yusra.abdulrahman\}@ku.ac.ae},\enspace \texttt{mialhajri@aus.edu}}

\iclrfinalcopy

\begin{document}
\lhead{Published as a conference paper at ICLR 2027}

\raggedbottom
\maketitle

\begin{abstract}
  Momentum-based optimizers underpin modern deep learning training, relying on accumulated past gradients to provide a reliable descent direction. In practice, however, changing local loss geometry and mini-batch noise routinely violate this assumption, causing an optimizer's \emph{proposed update} direction to become misaligned with the current gradient. We introduce \textbf{AGAM}, a state-preserving, drop-in gating mechanism for momentum-based optimizers, implemented as a \textbf{two-line} modification with minimal computational overhead and no additional hyperparameters. AGAM transiently attenuates the contribution of historical momentum via a tensor-wise, alignment-adaptive gating coefficient. We instantiate AGAM with SGDM, AdamW, and Lion, characterize their exact relationship to quasi-hyperbolic optimization, and establish a sharp descent certificate for AGAM-SGD. Empirical evaluations across ResNet image classification, MAE ViT pre-training, and LLM fine-tuning demonstrate that AGAM-augmented optimizers consistently outperform both their base optimizers and alignment-aware baselines.
\end{abstract}

\section{Introduction}
\label{sec:intro}

Momentum-based optimizers have become ubiquitous in deep learning training, offering a reliable way to accelerate convergence and improve generalization~\citep{pmlr-v28-sutskever13, jelassi2022momentum}. Virtually all optimizers used to train modern neural networks maintain momentum as a running average of past gradients, most commonly an exponential moving average (EMA). Under a stationary mean and independent gradient noise, momentum reduces the variance of the gradient estimate, while also accumulating progress along low-curvature directions~\citep{goh2017momentum}. It is especially important in the large-batch, long-horizon regimes typical of contemporary pre-training~\citep{zhang2019algorithmic}.

However, successful training still requires carefully selecting and tuning the optimizer. With the rise of large language models (LLMs), many momentum-based optimizers have been proposed with increasing levels of sophistication over the canonical SGD with momentum (SGDM), Adam, and AdamW. Each optimizer typically introduces its own hyperparameters or operates robustly only within a specific hyperparameter range, requiring dedicated tuning~\citep{wen2026fantastic}. This greatly hinders their ease of use and adoption by practitioners.

Moreover, nearly all momentum-based optimizers use a fixed momentum coefficient throughout training, typically $\beta = 0.9$. This holds the effective historical horizon constant across every tensor of the network and every phase of training. The value of $\beta$ sets a fundamental trade-off: a larger $\beta$ reduces variance at the expense of optimizer responsiveness since it decreases the relative importance of recent gradients, delaying the updates' adaptation to local changes in the landscape. As the parameters traverse the landscape, the local geometry they encounter changes dynamically due to curvature shifts between regions~\citep{pascanu2013clipping}, learning-rate phase transitions, or heavy-tailed gradient outliers. Stochastic mini-batch gradients $\gt$ are therefore non-stationary along the optimization trajectory. Since each $\gt$ defines a local, first-order model of the loss, past gradients become less representative of the current geometry, and the information accumulated in the momentum buffer $\mt{t}$ grows stale. This staleness is most consequential precisely when momentum is most needed: in the non-stationary, high-noise regimes typical of transformer pre-training and self-supervised learning. Together with mini-batch noise, this can cause the current gradient $\gt$ to disagree with the momentum-based update direction $\ut$. We refer to this directional disagreement as \emph{update--gradient misalignment} (or \emph{momentum--gradient misalignment} when comparing $\gt$ against $\mt{t}$). In particular, when $\langle \gt, \ut \rangle < 0$, the proposed step $-\eta_t \ut$ increases the current mini-batch loss to first order, by an amount proportional to both the update norm $\|\ut\|$ and its \textbf{cosine misalignment} with $\gt$. This reasoning supports update--gradient alignment as a principled basis for identifying and adjusting destabilizing updates. However, disagreement with a single noisy gradient does not necessarily imply that the accumulated momentum has become uninformative and worth discarding.

Currently, the dominant misalignment mitigations are \emph{destructive}. Momentum restarts, whether triggered adaptively or on a schedule, erase the buffer and discard its accumulated gradient history~\citep{o2015adaptive, wang2022scheduled}. Masking schemes zero out the coordinates whose update disagrees in sign with the current gradient~\citep{liang2025cautious}, or drop entire parameter blocks at random and rescale the survivors by their alignment~\citep{joo2026masking}, discarding the masked part of the update. Methods that intervene at the momentum recurrence, such as Torque-Aware Momentum (TAM;~\citealp{malviya2024tam}) and Adaptive Memory (AM;~\citealp{topollai2025am}), write their corrections into the momentum buffer, and TAM, like AM in its global form, computes a single \emph{model-wide} correction. A model-wide cosine obscures the heterogeneity across tensors and layers. Indeed, we measure misalignment rates that differ by more than an order of magnitude across parameter groups and block depths over the same epochs (Figures~\ref{fig:tel-r50-mis-depth} and~\ref{fig:tel-mae-mis-groups}), whereas a model-wide gate computed at the same steps misses most of these conflicts. On ResNet-50, it tracks the convolutional weights and largely ignores the normalization parameters, and on a ViT, it never reports misalignment after epoch 21 of 300 while individual tensors still misalign (\appref{sec:telemetry}, Figures~\ref{fig:tel-r50-modelwide} and~\ref{fig:tel-mae-modelwide}).

\begin{figure}[t]
  \centering
  \includegraphics[width=0.9\linewidth]{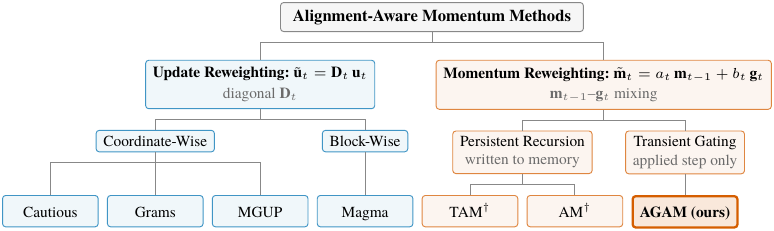}
  \caption{A taxonomy of alignment-aware momentum methods, classified by the intervention stage at which the alignment signal acts. \textbf{Update reweighting} applies a diagonal matrix $\mathbf{D}_t$ that masks or rescales the base optimizer's update $\ut$ and leaves the optimizer state untouched. \textbf{Momentum reweighting} changes how the memory $\vm_{t-1}$ and the mini-batch gradient $\gt$ are combined, either inside the stored recurrence, or transiently in the applied step alone. $^{\dagger}$Benchmarked in our experiments.}
  \label{fig:taxonomy}
\end{figure}

\paragraph{Our approach.} We argue that update--gradient misalignment should change how much of the historical momentum is \emph{spent} on the current step, not how much of it is \emph{kept}. We therefore propose \textbf{\underline{A}lignment-\underline{Ga}ted \underline{M}omentum (AGAM)}, which gates the contribution of historical momentum $\mt{t-1}$ by the alignment between $\gt$ and $\ut$. When the two directions agree, the gate approaches one and AGAM approaches the base optimizer, recovering it exactly at full alignment. The more they conflict, the further the gate closes and the more the step follows the current gradient, acting as a soft restart that deletes no state. Unlike coordinate masking, AGAM continuously rescales the momentum's contribution to the update. Relative to TAM and AM, its closest neighbors in the taxonomy of \figref{fig:taxonomy}, AGAM differs on three main axes. \emph{(i)~Transient:} the gated momentum is used for the current step exclusively, while the stored buffer and other states advance exactly as in the base optimizer, so a single spurious mini-batch cannot erase the accumulated history. \emph{(ii)~Tensor-wise:} the alignment-adaptive gate $\gamk$ is computed for each tensor at every step, unlike the single model-wide correction of TAM and of AM in its basic form. \emph{(iii)~Update-based:} alignment is measured against $\uk$, which already has $\gk$ folded in, rather than against the stored buffer $\mk{t-1}$. This makes $\gamk$ sensitive to relative norms and, in a zero-mean Gaussian model, centers it near a value above $\tfrac12$ set by $\beta$ alone.

\paragraph{Our key contributions.}
\begin{itemize}[leftmargin=1.5em,itemsep=1pt,topsep=2pt]
  \item \textbf{Methodological:} AGAM is a simple drop-in enhancement for momentum-based optimizers that improves training stability and generalization with no additional hyperparameters and negligible overhead. The AGAM-SGD and AGAM-Adam updates are convex combinations of the base update and a memoryless direction (AGAM-Lion forms the same mixture before its sign), which places AGAM in the quasi-hyperbolic optimization family with an adaptive, tensor-wise immediate-discount factor~\citep{ma2019qh}.
  \item \textbf{Theoretical:} We establish a sharp descent certificate for the ideal AGAM-SGD gate: the gated step can oppose the observed gradient only if the proposed update is more than $3+2\sqrt2\approx5.83$ times longer than it. We also derive a high-dimensional Gaussian reference value for the gate and prove a stationarity bound for AGAM-SGD and AGAM-Adam under explicit oracle and preconditioner assumptions.
  \item \textbf{Empirical:} AGAM-augmented optimizers outperform both their base optimizers and the alignment-aware baselines on every main-text benchmark, using the base optimizer's tuning range, and substantially improve the downstream fine-tuning accuracy of MAE pre-trained ViTs.
  \item \textbf{Diagnostic:} We provide a per-tensor telemetry analysis of update--gradient misalignment for AGAM-SGD and AGAM-AdamW, showing that misalignment varies substantially with the learning-rate schedule, parameter group, and block depth, which prior alignment-aware methods report at most as a single model-wide statistic.
\end{itemize}

\section{Related Work}
\label{sec:related}

\subsection{Momentum and adaptive methods}
\label{sec:background}

Heavy-ball momentum \citep{polyak1964} accumulates $\vm_t = \beta \vm_{t-1} + \gt$ from
mini-batch gradients $\gt = \nabla \ell(\vtheta_t; \xi_t)$, and Nesterov acceleration
\citep{nesterov1983} changes where momentum enters the gradient evaluation. Adaptive methods
\citep{duchi2011adagrad,tieleman2012rmsprop,kingma2015adam} rescale each
coordinate by a second-moment estimate, and AdamW \citep{loshchilov2019adamw}
decouples weight decay. Stochastic momentum is well understood
\citep{yan2018unified,liu2020improved,gitman2019momentum}, whereas Adam can fail
to converge under otherwise standard assumptions \citep{reddi2018convergence}. In these momentum methods, $\beta$
(or $\beta_1$) is a constant hyperparameter, so the averaging horizon $\approx 1/(1-\beta)$ is
the same for every parameter and every phase of training. AGAM preserves this stored horizon, but adapts \emph{how much} of the memory enters the applied step.

\subsection{Quasi-hyperbolic momentum}
\label{sec:related-qh}

\citet{ma2019qh} decouple the moving-average recurrence from the immediate
gradient--moment mixture, proposing $\vu_t = (1-\nu)\gt + \nu\vz_t$ with the
EMA $\vz_t = \beta\vz_{t-1} + (1-\beta)\gt$ for QHM
and its Adam counterpart QHAdam. QHM recovers plain SGD ($\nu=0$), momentum
($\nu=1$), and Nesterov momentum ($\nu=\beta$), and QHAdam recovers Adam
($\nu_1=\nu_2=1$). In both forms, $\nu$ is a \emph{fixed} hyperparameter shared by every parameter at every step, and
the analysis of \citet{gitman2019momentum} covers prescribed, non-random coefficients. AGAM-Adam has exactly the QHAdam form with $\nu_2=1$, and AGAM-SGD the QHM form up to a gate-dependent step scale (\propref{prop:unified}, \remref{rem:gain}), with the constant $\nu$ replaced by a time-dependent, per-tensor function of the gate. Lion \citep{chen2023lion} is itself quasi-hyperbolic before its sign, with $\nu=\beta_1/\beta_2$ (\secref{sec:agam_lion}). AdEMAMix \citep{pagliardini2024ademamix} adds a second, slower EMA of the gradient to AdamW's numerator under scheduled coefficients, whereas Simplified AdEMAMix \citep{morwani2025connections} drops the faster EMA and instead adds the current gradient directly, weighted by a fixed hyperparameter $\alpha$. In all of these methods, the mixing coefficients are constant hyperparameters or prescribed schedules that are tuned for each regime and may vary considerably across settings: \citet{ma2019qh} performed a $15\times14$ sweep over $(\nu,\beta)$, and \citet{morwani2025connections} reported an optimal $\alpha$ near $100$ at a small batch size and near $0.05$ at a large one. Moreover, none of these methods use an alignment signal. Whereas \citet{ma2019qh} identify an effective adapter for $\nu$ and $\beta$ as an open direction, AGAM realizes such an adapter for $\nu$ that is alignment-aware, introduces no new hyperparameters, and operates directly on the base optimizer's defaults. Fixing AGAM's gate recovers QHM up to step-size rescaling; hence, we include a fixed gate, matched-step SGDM, and QHM as controlled ablations (\appref{app:agam-control}).

\subsection{Alignment-aware methods}
\label{sec:related-conflict}

\Figref{fig:taxonomy} organizes methods that use gradient alignment as a control signal by the stage at which they intervene. Momentum-reweighting methods, whether persistent or transient, represent alternative design choices for the same decision: how to combine the memory $\vm_{t-1}$ and the gradient $\gt$ at each step based on directional alignment. Stacking them is therefore non-additive; in the two pairings we analyze, composition becomes either destructive or redundant when the directions conflict (\appref{app:composition}). Update-reweighting methods act one stage later on an already formed update, and can in principle be composed with a momentum-reweighting method; for example, by applying an update-reweighting rule to AGAM's step.

\paragraph{Momentum reweighting.} Torque-Aware Momentum \citep{malviya2024tam}
computes a model-wide cosine between $\gt$ and the \emph{stale} buffer
$\vm_{t-1}$, smooths it with an EMA, and uses it to damp the incoming gradient.
Adaptive Memory \citep{topollai2025am} derives a memory coefficient from a
model-based surrogate and modulates both terms. It is model-wide in its basic
form, and its AdamW formulation also supports per-layer coefficients. Both
introduce method-specific hyperparameters (a smoothing rate and a gradient floor
for TAM, a proximal weight and a momentum cap for AM), and both write the
modulation into the persistent state. In the terms of \figref{fig:taxonomy},
they perform persistent momentum reweighting. AGAM belongs to the same branch but
differs in its transient intervention and its update-based alignment signal, as
\appref{sec:connections} examines in detail.

\paragraph{Update reweighting.} Cautious optimizers
\citep{liang2025cautious} zero the coordinates whose proposed update disagrees
in sign with the gradient and rescale the rest. MGUP \citep{chang2025mgup}
gives a larger step to the fraction of coordinates with the largest
update--gradient product and a smaller, nonzero step to the rest. Grams
\citep{cao2024grams} pairs the gradient's sign with the momentum's magnitude,
and Magma \citep{joo2026masking} randomly masks whole parameter blocks and
scales the surviving updates by a smoothed momentum--gradient alignment score.
These rules act through signs, rankings, or random masks, and their analyses
must handle the resulting discontinuities. MGUP needs a strictly
positive step for unselected coordinates. By contrast, AGAM's gate is continuous.

\paragraph{Choice of baselines.} We compare AGAM with TAM and AM because all three represent alternative alignment-aware mechanisms for answering the same question: how to combine the stored momentum $\vm_{t-1}$ and the incoming gradient $\gt$ at each step based on directional alignment. Although all three reweight either or both terms continuously, their contrast is sharpest under misalignment, and their interventions do not combine constructively. TAM trusts the momentum and damps the gradient, whereas AGAM trusts the gradient and attenuates the momentum. Thus, under sustained misalignment, TAM essentially removes the gradient, and AGAM's gate then closes on the remaining momentum, causing the applied step to vanish precisely when a correction matters most. Conversely, AM lowers its memory coefficient under conflict and stores the result, so the update passed to AGAM is already aligned with the gradient and AGAM's gate stays near one, making it redundant. \Appref{app:composition} analyzes both compositions on a single tensor. In practice, one would deploy only one of these three methods. Update-reweighting methods act one stage later, on the update the base optimizer has already formed. Thus, they could technically be applied on top of AGAM rather than in its place. We have not evaluated such combinations and leave them to future work. Our experiments therefore compare against the base optimizer that AGAM augments and against TAM and AM, just as MGUP and Magma compare against Cautious. Since TAM and AM also differ from AGAM in their statistic and state handling, \appref{app:ablations} ablates AGAM's design choices one at a time.

\subsection{Momentum restarts}
Momentum restarts are the most direct precedent for reacting to misalignment.
\citet{o2015adaptive} restart accelerated gradient methods whenever the
objective increases or the momentum step makes an obtuse angle with the
negative gradient, and scheduled restarts reset the buffer at fixed intervals
\citep{wang2022scheduled}. Both erase the accumulated history, whereas a closed
AGAM gate suppresses memory for a single step and leaves the buffer intact
(further related work in \appref{app:ext-related}).

\section{Method: Alignment-Gated Momentum}
\label{sec:method}

\begin{algorithm}[t]
  \caption{AGAM (optimizer-agnostic). \agmhl{Two-line modification}. PyTorch versions in \appref{app:implementation}.}
  \label{alg:agam}
  \begin{algorithmic}[1]
    \Require parameter tensors $\{\vtheta^{(k)}\}_{k=1}^{K}$,
    momentum map $\mmap$ and update map $\umap$ of the base momentum-based optimizer,
    learning rate $\eta_t$, momentum coefficient $\beta$,
    remaining base-optimizer state $\Psi_t$ if any
    (e.g., Adam's second moment)
    \State initialize $\vm_0^{(k)} \gets \vzero$ for all $k$
    \For{$t = 1, 2, \dots, T$}
    \State $\gt \gets \nabla \mathcal{L}_t(\vtheta_t)$
    \For{$k=1, 2,\dots,K$}
    \State $\mk{t}
    \gets \mmap\!\left(
      \beta,\, \mk{t-1},\, \gk
    \right)$
    \Comment{buffer advances exactly as in the base optimizer}

    \State $\uk
    \gets \umap\!\left(
      \mk{t},\, \Psi_t^{(k)}
    \right)$

    \State \agmhl{$\gamk\gets \bigl(1 + \cossim(\gk,\, \uk)\bigr)/2 $}
    \Comment{tensor-wise alignment gate}
    \State $
    \meffk
    \gets
    \mmap\!\left(
      \agmhl{\(\gamk\beta\)},\,
      \mk{t-1},\,
      \gk
    \right)
    $
    \Comment{gated momentum ($\beff := \gamk\beta$)}

    \State $\ueffk
    \gets \umap\!\left(
      \meffk,\, \Psi_t^{(k)}
    \right)$
    \Comment{AGAM update direction}

    \State $\vtheta_{t+1}^{(k)}
    \gets
    \vtheta_t^{(k)}
    - \eta_t \ueffk$
    \EndFor
    \EndFor
  \end{algorithmic}
\end{algorithm}

We now present AGAM (Algorithm~\ref{alg:agam}) and its instantiations for SGDM, AdamW, and Lion. For each parameter tensor, AGAM derives a gate from the cosine similarity between the current gradient and the base optimizer's \emph{proposed update}, and uses it to attenuate the momentum coefficient for the current step only, preserving the base momentum recursion.

\subsection{Optimizer-agnostic gating}
\label{sec:agnostic}
Let $\uk$ and $\gk$ denote, respectively, the base optimizer's proposed update direction and current gradient for parameter tensor $k$ at step $t$, and let $s^{(k)}_t$ be the cosine similarity between them. AGAM \emph{attenuates} the base optimizer's constant momentum coefficient $\beta$ via a tensor-wise, step-wise gate $\gamk \in [0, 1]$, obtained by passing $s^{(k)}_t$ through the bounded, monotone map $\phi : [-1,1] \to [0, 1]$:
\begin{equation}
  \label{eq:gate}
  \gamk
  =
  \phi\!\left(s_t^{(k)}\right)
  =
  \frac{1+s_t^{(k)}}{2}
  =
  \cos^2\!\left(
    \frac{\theta \left(\gk,\, \uk \right)}{2}
  \right).
\end{equation}

The gated momentum is used solely for the current step and never stored (\emph{transient} gating). The gate in~\eqref{eq:gate} is a principled alignment control signal because (i)~its argument $s_t^{(k)}$ shares the sign of $\inner{\gk}{\uk}$, which determines whether the proposed step decreases or increases the mini-batch loss to first order, so $\gamk < \tfrac{1}{2}$ precisely when that step ascends; (ii)~it is invariant to positive rescaling of either vector (e.g., loss scaling) and does not involve the learning rate or decoupled weight decay; and (iii)~it is computed cheaply from existing optimizer states. In practice, AGAM is a \textbf{drop-in}, \textbf{two-line} modification that adds no hyperparameters. Below, we omit the tensor index $(k)$ when no ambiguity arises.

\subsection{AGAM-SGD}
\label{sec:agam_sgd}
AGAM-SGD takes the momentum map $\mmap$ of Algorithm~\ref{alg:agam} to be the heavy-ball recursion and the update map $\umap$ to be the identity:
\begin{equation*}
  \mt{t} = \mmap(\beta,\, \mt{t-1},\, \gt) = \beta\mt{t-1} + \gt,
  \qquad
  \usgdm = \umap(\mt{t}) = \operatorname{Id}(\mt{t}) = \mt{t}.
\end{equation*}
The \emph{effective} momentum applied by AGAM-SGD is then:
\begin{equation}
  \label{eq:agam_sgd_m}
  \meff = \mmap(\gamt\beta,\, \mt{t-1},\, \gt) = \gamt\beta\mt{t-1} + \gt.
\end{equation}
Since $\umap$ is the identity, $\meff$ is the applied update $\uagamsgd$ itself, which satisfies:
\begin{equation}
  \label{eq:agam_sgd_update}
  \uagamsgd = \gamt\usgdm + (1 - \gamt)\usgd,
\end{equation}
where $\usgd := \gt$ denotes the standard \emph{memoryless} SGD update direction. The AGAM-SGD update is thus an adaptive convex combination of the SGDM update and the memoryless SGD update: perfect alignment ($\gamt = 1$) recovers $\usgdm$ exactly, and antiparallel directions ($\gamt = 0$) give $\usgd$, which ignores the conflicting momentum for that step. The EMA version of SGDM, with $\mmap(\beta,\, \mt{t-1},\, \gt) = \beta\mt{t-1} + (1 - \beta)\gt$, also satisfies Equation~\ref{eq:agam_sgd_update} unchanged.

\subsection{AGAM-Adam}
\label{sec:agam_adam}
Following Algorithm~\ref{alg:agam}, AGAM-Adam is derived by defining:
\begin{equation*}
  \mt{t} = \mmap(\beta_1,\, \mt{t-1},\, \gt) = \beta_1\mt{t-1} + (1-\beta_1)\gt,
  \qquad
  \uadam = \umap(\mt{t},\, \Psi_t) = \mathbf{D}_t^{-1}\hat{\vm}_t,
\end{equation*}
where $\hat{\vm}_t = \vm_t/(1-\beta_1^t)$ and $\mathbf{D}_t = \operatorname{diag}(\sqrt{\hat{\vv}_{t}}) + \epsilon\mI$ is Adam's diagonal preconditioner, with the bias-corrected second moment $\hat{\vv}_t = \vv_t/(1-\beta_2^t)$. The gate modulates both the retained momentum and the current-gradient contribution, yielding the effective first moment:
\begin{equation}
  \label{eq:agam_adam_meff}
  \meff = \mmap(\gamt\beta_1,\, \mt{t-1},\, \gt) = \gamt\beta_1\mt{t-1} + (1-\gamt\beta_1)\gt.
\end{equation}
Because $\mt{t-1}$ is zero-initialized, the gradient weights in $\meff$ sum to $\gamt\beta_1(1-\beta_1^{t-1})+(1-\gamt\beta_1) = 1-\gamt\beta_1^t$. Adam's bias correction divides a moment by the total weight it places on past gradients, which is $1-\beta_1^t$ for $\mt{t}$. Hence, to get the effective first-moment estimate and the AGAM-Adam update, we normalize by the realized mass:
\begin{equation}
  \label{eq:agam_adam_m}
  \hmeff = \frac{\meff}{1 - \gamt\beta_1^t},
\end{equation}
\begin{equation}
  \label{eq:agam_adam}
  \uagamadam = \mathbf{D}_t^{-1}\hmeff.
\end{equation}
Writing $\meff = \gamt\mt{t} + (1-\gamt)\gt$ and $\mt{t} = (1-\beta_1^t)\hat{\vm}_t$ (\appref{app:representations}) turns Equation~\ref{eq:agam_adam_m} into
\begin{equation}
  \label{eq:agam_adam_identity1}
  \hmeff = \nu_t\hat{\vm}_t + (1-\nu_t)\gt,
\end{equation}
where
\begin{equation}
  \label{eq:adaptive_nu}
  \nu_t^{(k)} := \frac{\gamma_t^{(k)}(1-\beta_1^t)}{1-\gamma_t^{(k)}\beta_1^t}, \qquad \nu_t^{(k)}-\gamk \longrightarrow 0, \qquad \nu_t^{(k)} \in[0,\gamma_t^{(k)}]\subseteq[0,1],
\end{equation}
and therefore:
\begin{equation}
  \label{eq:agam_adam_identity2}
  \uagamadam = \nu_t\uadam + (1-\nu_t)\mathbf{D}_t^{-1}\usgd.
\end{equation}
AGAM-Adam's update is thus an adaptive convex combination of the Adam update and the preconditioned memoryless update $\mathbf{D}_t^{-1} \usgd$, recovering $\uadam$ upon exact alignment. Normalizing the realized mass is an algebraic correction, not a claim that the gated estimate is statistically unbiased. Equation~\ref{eq:agam_adam_identity2} is \emph{exactly} the QHAdam form with \(\nu_2=1\) and the fixed \(\nu_1\) replaced by the adaptive, tensor-wise immediate discount \(\nu_t^{(k)}\), whose difference from $\gamk$ vanishes as $\beta_1^t \to 0$. Likewise, AGAM-SGD with the EMA buffer has the QHM form with the fixed $\nu$ replaced by $\gamk$. The heavy-ball buffer gives the QHM form with a gate-dependent discount and step gain (\remref{rem:gain}). AGAM is therefore an adaptive generalization of QHM's interpolation structure.

All Adam-based experiments in~\secref{sec:experiments} use the decoupled weight-decay version AGAM-AdamW: $\uagamadamw = \uagamadam + \lambda \vtheta_t$. As the shrinkage leaves both moments, $\gt$, $\gamt$, and $\uagamadam$ unchanged, the identities above apply to $\uagamadamw$ with the shrinkage added separately.

\subsection{AGAM-Lion}
\label{sec:agam_lion}
Lion \citep{chen2023lion} applies the sign of an immediate mixture of its stored EMA and the current gradient, and advances the EMA with a second, slower coefficient:
\begin{gather*}
  \ulion = \operatorname{sign}\bigl(\beta_1\mt{t-1} + (1-\beta_1)\gt\bigr),
  \qquad
  \mt{t} = \beta_2\mt{t-1} + (1-\beta_2)\gt,
\end{gather*}
with $0\le\beta_1\le\beta_2<1$ ($0.9$ and $0.99$ by default). In Algorithm~\ref{alg:agam}, Lion's momentum map $\mmap$ corresponds to the immediate mixture and $\umap=\operatorname{sign}$, except that its stored EMA advances with $\beta_2$ instead of through $\mmap$. AGAM-Lion computes the gate against Lion's proposed signed update $\ulion$ and gates only the immediate coefficient $\beta_1$:
\begin{equation}
  \label{eq:agam_lion}
  \uagamlion = \operatorname{sign}\bigl(\gamt\beta_1\mt{t-1} + (1-\gamt\beta_1)\gt\bigr).
\end{equation}
Substituting $\mt{t-1} = \bigl(\mt{t}-(1-\beta_2)\gt\bigr)/\beta_2$ reveals that the \emph{argument} of the sign is an adaptive quasi-hyperbolic mixture:
\begin{equation}
  \label{eq:agam_lion_qh}
  \gamt\beta_1\mt{t-1} + (1-\gamt\beta_1)\gt
  = \nu_t\mt{t} + (1-\nu_t)\usgd,
  \qquad
  \nu_t = \gamt\,\frac{\beta_1}{\beta_2} \in \Bigl[0, \frac{\beta_1}{\beta_2}\Bigr],
\end{equation}
for $\beta_2>0$. Lion itself is the case $\gamt = 1$, a quasi-hyperbolic mixture with the fixed discount $\nu = \beta_1/\beta_2$ before the sign, and a closed gate ($\gamt = 0$) yields signSGD \citep{bernstein2018signsgd}. Because the sign is applied after the mixing, the applied step is not a convex combination of two update directions, so the descent certificate of \lemref{lem:descent} does not apply to AGAM-Lion. Nevertheless, mixing toward the gradient never turns an agreeing coordinate sign into a disagreeing one (\propref{prop:lion-agreement}).

\subsection{Design rationale}
\label{sec:design}
Three choices together distinguish AGAM from prior methods. \appref{app:design} discusses each in detail.

\paragraph{Transient gating.} AGAM leaves the base recursion $\vm_t = \mmap(\beta,\, \vm_{t-1},\, \gt)$ \emph{untouched} and alters only the applied step. Because the gate depends on a single mini-batch gradient, storing the gated momentum could allow one spurious measurement to \emph{permanently} attenuate the history that momentum needs in ill-conditioned ravines~\citep{goh2017momentum}. The proof of \thmref{thm:alt} controls the gate's indirect effect on future momentum through the tracking error of the stored moment.

\paragraph{Tensor-wise gating.} One alignment gate $\gamk$ computed independently for each
parameter tensor $k$ at every step enables tensors to retain different effective coefficients $\beff=\gamk\beta$. A model-wide cosine is dominated by the tensors with the largest gradient and update norms, so agreement in some can mask disagreement in others (\appref{sec:telemetry}).

\paragraph{Alignment with the proposed update.} The first-order change of the mini-batch loss along $-\ut$ is $\propto -\inner{\gt}{\ut}$, so update--gradient alignment decides whether a step ascends, whereas disagreement between $\vm_{t-1}$ and $\gt$ does not. Folding $\gt$ into $\ut$ also makes the gate \emph{norm-sensitive}; for heavy ball:
\begin{equation}
  \label{eg:misalign}
  \begin{aligned}
    \gamt < \tfrac12
    &\;\Longleftrightarrow\;
    \beta\langle \gt,\vm_{t-1}\rangle < -\|\gt\|^2
    \\
    &\;\Longleftrightarrow\;
    \beta\,
    \underbrace{\frac{\|\vm_{t-1}\|}{\|\gt\|}}_{\text{relative norm}}\,
    \underbrace{\cossim(\gt,\, \vm_{t-1})}_{\text{angular alignment}}
    < -1,
  \end{aligned}
\end{equation}
so misalignment requires both angular disagreement and a large relative momentum norm. For independent zero-mean Gaussian gradients, the stale-buffer $\vm_{t-1}$ cosine has zero expectation, whereas AGAM's cosine concentrates around a strictly positive value set by $\beta$ in high dimension (\propref{prop:snr}). If gradient norms fall faster than the stored buffer adapts (e.g., near convergence), the norm condition becomes easier to meet. Learning-rate decay alone does not guarantee this ordering, but empirically, misalignment does rise again late in training under cosine decay and not at a constant learning rate (Figures~\ref{fig:tel-r50-mis-evo} and~\ref{fig:tel-r50-mis-group}).

\section{Empirical Evaluation}
\label{sec:experiments}

To evaluate AGAM as a drop-in enhancement, we ask four questions. \textbf{Q1:} Does AGAM improve on its base optimizer and on the alignment-aware methods closest to it? \textbf{Q2:} Is it more robust across learning rates and batch sizes? \textbf{Q3:} Does it reach a target accuracy in fewer epochs? \textbf{Q4:} Does it transfer across base optimizers and training modalities?

\textbf{Setup.} \emph{(i)~Image classification:} ResNet-18 on CIFAR-10 and ResNet-50 on CIFAR-100 \citep{he2016resnet,krizhevsky2009cifar}, trained from scratch for 200 epochs over full grids of doubling learning rates $\eta \in \{0.025, \dots, 0.8\}$ and batch sizes $B \in \{64, \dots, 4096\}$ ($6\times7$) and $B \in \{128, \dots, 4096\}$ ($6\times6$), respectively. \emph{(ii)~MAE pre-training:} a masked autoencoder \citep{he2022mae} with a ViT-Tiny encoder \citep{dosovitskiy2021vit}, pre-trained for 300 epochs on $64\times64$ Tiny-ImageNet \citep{le2015tiny} at batch size 1024. \emph{(iii)~LLM fine-tuning:} full-parameter fine-tuning of SmolLM2-135M \citep{allal2025smollm2} on WikiText-2 \citep{merity2017pointer} for 5 epochs, and LoRA \citep{hu2022lora} fine-tuning of Qwen2.5-3B \citep{qwen2025qwen25} on GSM8K \citep{cobbe2021gsm8k} for 3 epochs. The base optimizer is SGDM for the ResNets and AdamW \citep{loshchilov2019adamw} or Lion for the transformers. The baselines are TAM (TAM, AdaTAMW) and AM (AM-MSGD, AM-AdamW), neither of which has a Lion variant.

\textbf{Protocol.} Every method sees the same schedule, budget, and three seeds. Optimizer families work in different hyperparameter regimes: Lion needs a much smaller learning rate and a larger weight decay than AdamW \citep{chen2023lion}, so each family has its own grid. TAM and AM have their extra hyperparameters at the published defaults, so the comparison concerns their published configurations. AGAM is never tuned separately, as it merely inherits its base optimizer's momentum coefficient(s) and hyperparameter grid. On the classification grids, we report the final-epoch test accuracy and a \emph{validation-selected} test accuracy, whose checkpoint is chosen on a held-out $15\%$ split. MAE configurations are selected by validation probe accuracy on a held-out $10\%$ split and LLM checkpoints by validation loss (\appref{app:experimental-details}).

\subsection{Image classification}
\label{sec:classification}

\begin{figure}[h]
  \centering
  \includegraphics[width=\textwidth]{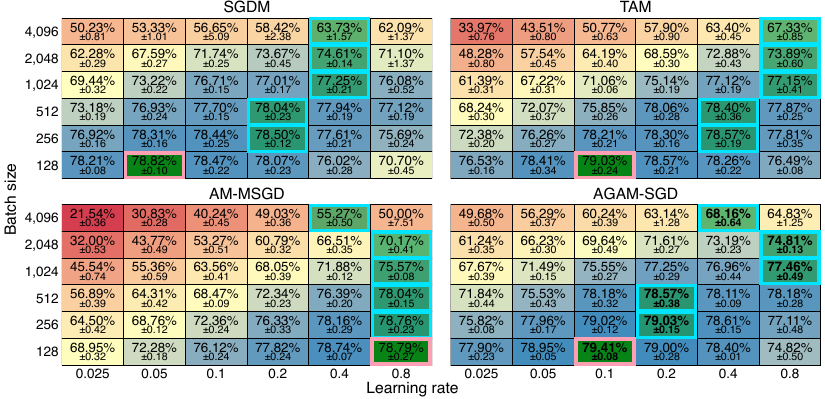}
  \caption{Final test accuracy (\%) of ResNet-50 on CIFAR-100 over the $6\times6$ learning-rate $\times$ batch-size grid (mean $\pm$ s.e.\ over three seeds). \textcolor{darkcyan}{Cyan} marks each optimizer's best learning rate per batch size, \textcolor{darkpink}{pink} its best cell overall, and \textbf{bold} the best cell among all optimizers in each row. AGAM-SGD holds the \emph{best} cell overall and in \emph{every} row.}
  \label{fig:heatmap}
\end{figure}
\begin{figure}[ht]
  \begin{center}
    \begin{subfigure}{0.40\textwidth}
      \includegraphics[width=\linewidth]{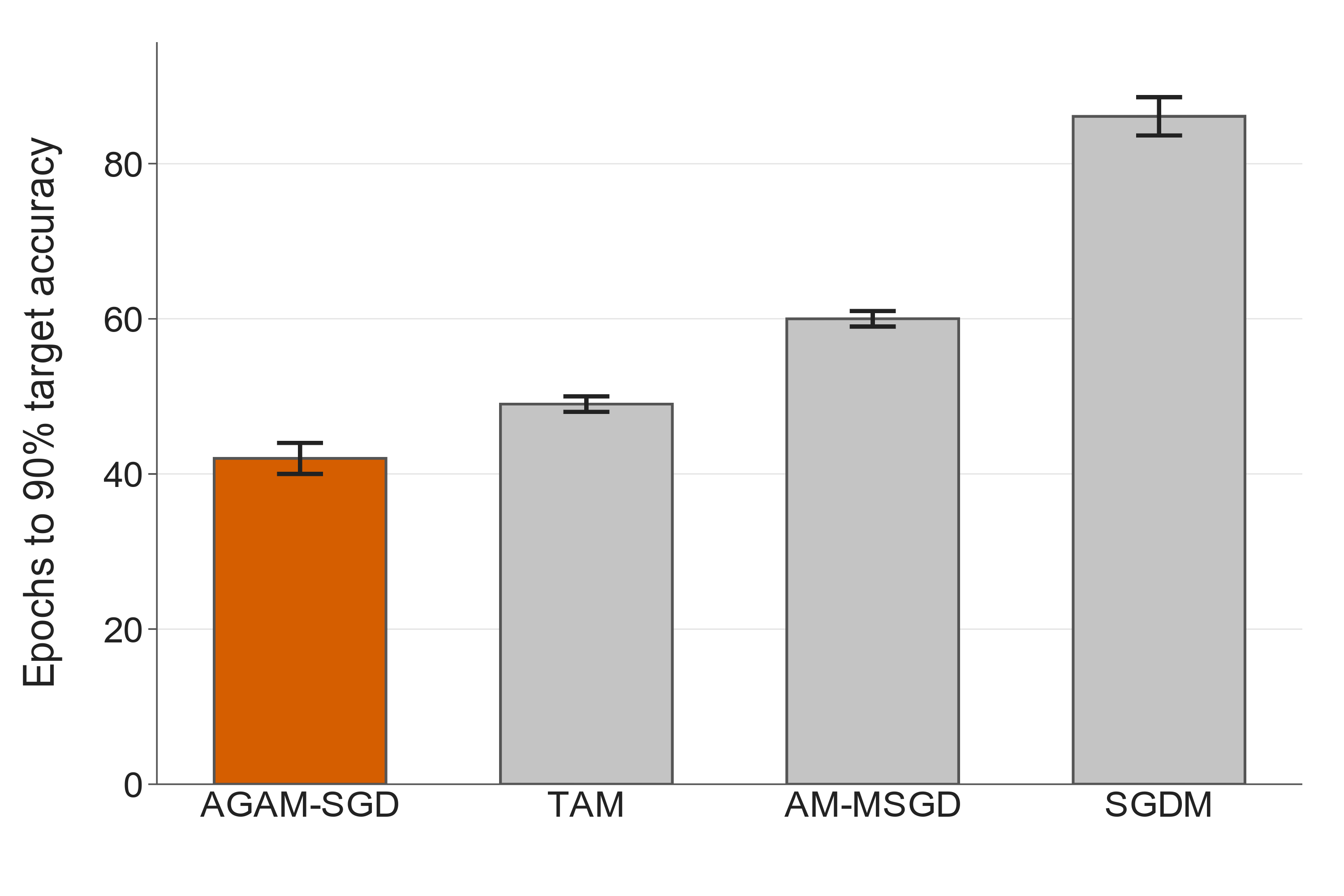}
      \caption{ResNet-18/CIFAR-10, target $90\%$.}
      \label{fig:speedup-a}
    \end{subfigure}\hspace{0.05\textwidth}
    \begin{subfigure}{0.40\textwidth}
      \includegraphics[width=\linewidth]{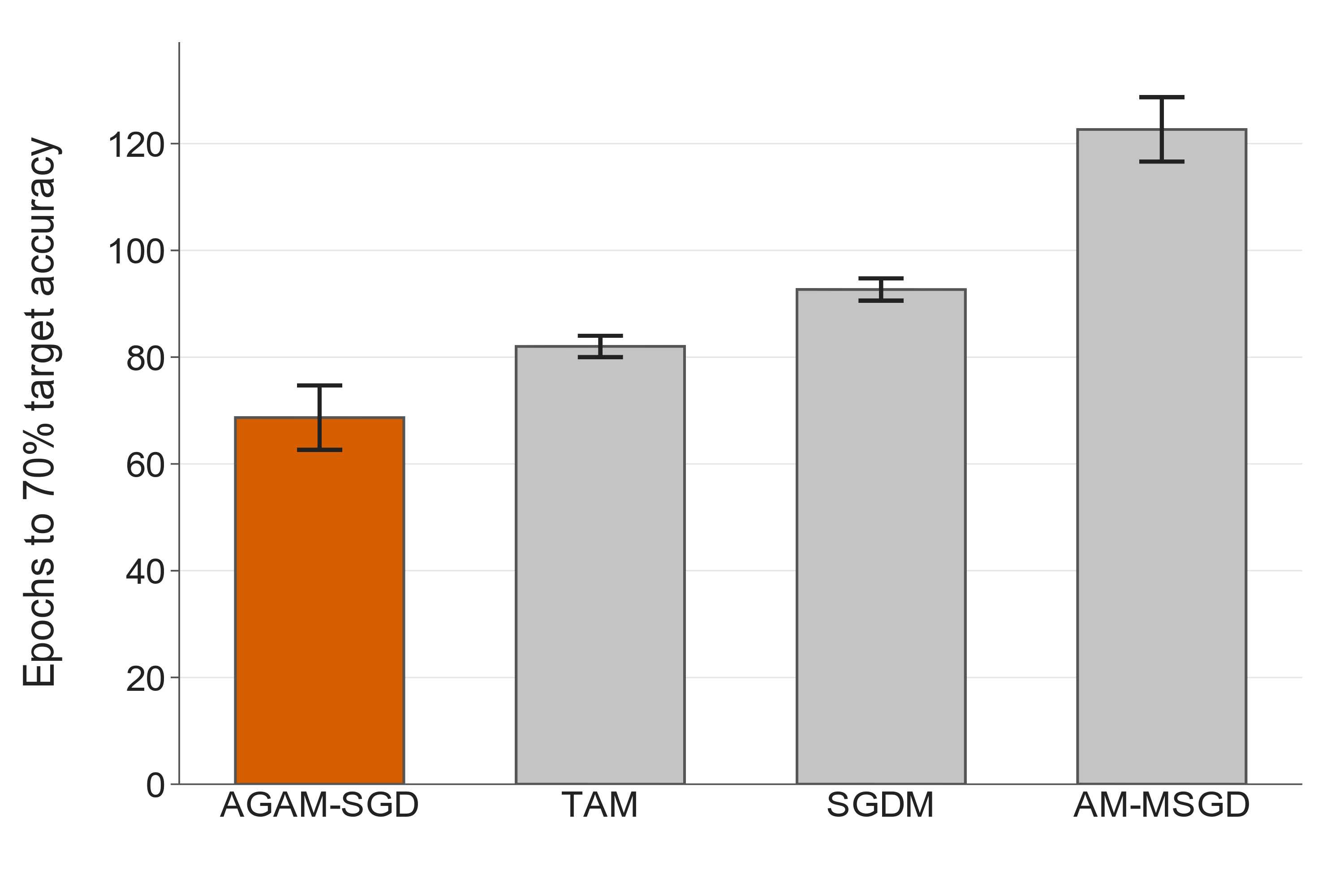}
      \caption{ResNet-50/CIFAR-100, target $70\%$.}
      \label{fig:speedup-b}
    \end{subfigure}
  \end{center}
  \caption{Epochs until the validation accuracy first reaches a fixed target at $\eta = 0.1$, $B = 256$ (mean $\pm$ s.d.\ over three seeds). AGAM-SGD, TAM, AM, and SGDM need $42.0$, $49.0$, $60.0$, and $85.3$ epochs on CIFAR-10, and $68.7$, $82.0$, $122.7$, and $92.7$ on CIFAR-100.}
  \label{fig:speedup}
\end{figure}

\textbf{ResNet-18 on CIFAR-10.} AGAM-SGD attains the highest accuracy on the grid under both protocols, reaching $95.75\%$ after the final epoch and $95.48\%$ under validation selection (Q1, \appref{app:additional}). Its clearest gains over SGDM appear at large learning rates (Q2), and it outperforms all baselines at small batch sizes. Under validation selection, SGDM collapses at $\eta=0.8$ for $B\le256$, reaching only $40.7$--$55.5\%$, whereas AGAM-SGD remains between $92.1\%$ and $94.2\%$ (\figref{fig:c10-heatmap}). At larger batch sizes, however, AGAM-SGD does not win every row, as TAM or SGDM leads some of them by less than one percentage point.

\textbf{ResNet-50 on CIFAR-100.} On the harder task, AGAM-SGD still attains the best cell of the full grid, $79.41\%$ against $78.82\%$ for SGDM, $79.03\%$ for TAM, and $78.79\%$ for AM, and it is the best optimizer in every batch-size row (\figref{fig:heatmap}, Q1). The same holds under validation selection (\figref{fig:c100-heatmap-val}). Telemetry at $\eta=0.1$ and $B=256$ shows that SGDM's \emph{applied} update opposes the gradient on up to $18\%$ of tensor-steps, and while TAM and AM reduce this rate, AGAM-SGD's update almost never does (\figref{fig:tel-r50-mis-opt}). Its advantage is again largest where SGDM struggles (Q2). At $B=4096$, AGAM-SGD's best cell exceeds SGDM's by $4.4$ points ($68.16\%$ against $63.73\%$). TAM and AM fail at the other end of that row: at $\eta=0.025$ and $B=4096$ they drop to $33.97\%$ and $21.54\%$, far below the $50.23\%$ of the base optimizer they modify, while AGAM-SGD stays close to SGDM at $49.68\%$. Because the gate only attenuates $\beta$, AGAM takes shorter effective steps than SGDM at the same $\eta$ (\remref{rem:gain}), and its best learning rate across batch sizes equals SGDM's or lies one grid point above it.

\textbf{Convergence speed.} AGAM-SGD also reaches a fixed validation accuracy in the fewest epochs on both tasks (Q3). At $\eta=0.1$ and $B=256$, it needs about half as many epochs as SGDM to reach $90\%$ on CIFAR-10, and $1.35\times$ fewer to reach $70\%$ on CIFAR-100 (\figref{fig:speedup}). The ordering is unchanged at $\eta=0.05$ and $B=128$ (\figref{fig:speedup-alt}), and similar speedups appear at other grid points. The gate is computationally light, adding only one inner product and two norms per tensor to each step, which costs about $1\%$ of the wall-clock training time (\appref{app:implementation}).

\subsection{MAE pre-training and fine-tuning}
\label{sec:vit}

\begin{table}[H]
  \centering
  \caption{MAE-pretrained ViT-Tiny on Tiny-ImageNet in \% (mean $\pm$ s.e., three seeds, best per family in \textbf{bold}).}
  \label{tab:mae}
  \begin{tabular}{lccc}
    \toprule
    \textbf{Optimizer} & \textbf{Linear probe} & \textbf{Fine-tune top-1} & \textbf{Fine-tune top-5} \\
    \midrule
    AdamW      & $28.66 \pm 0.30$ & $52.71 \pm 0.05$ & $77.86 \pm 0.21$ \\
    AdaTAMW    & $27.90 \pm 0.25$ & $51.05 \pm 0.20$ & $76.40 \pm 0.18$ \\
    AM-AdamW   & $29.17 \pm 0.40$ & $52.62 \pm 0.26$ & $77.73 \pm 0.11$ \\
    AGAM-AdamW & $\mathbf{29.77 \pm 0.16}$ & $\mathbf{58.42 \pm 0.10}$ & $\mathbf{81.99 \pm 0.09}$ \\
    \midrule
    Lion       & $28.22 \pm 0.80$ & $51.47 \pm 0.40$ & $76.98 \pm 0.36$ \\
    AGAM-Lion  & $\mathbf{28.99 \pm 0.31}$ & $\mathbf{59.51 \pm 0.26}$ & $\mathbf{82.55 \pm 0.02}$ \\
    \bottomrule
  \end{tabular}
\end{table}

\Tabref{tab:mae} evaluates the pre-trained encoders in two ways, with a linear probe on frozen class-token features, and with end-to-end fine-tuning under one fixed 100-epoch AdamW recipe. With either base optimizer, AGAM produces the best encoder under both protocols (Q1, Q4). Although the probe gains are relatively modest ($+1.11$ points over AdamW and $+0.77$ over Lion), they increase to $5.71$ (AdamW) and $8.04$ (Lion) points in top-1 accuracy after fine-tuning. AdaTAMW and AM-AdamW, in contrast, stay within $1.7$ points of AdamW.

The margins differ because the protocols measure different things. All checkpoints are selected by probe accuracy and fine-tuned identically, so the gap comes from the pre-trained weights. The probe reads only the class token, which the reconstruction loss never supervises directly. Fine-tuning pools the patch tokens and adapts every layer, so it measures the encoder's value as an initialization. MAE features are known to fine-tune far better than they probe \citep{he2022mae}. AGAM's gate is most active early in warmup, when $30$--$50\%$ of tensor-steps are misaligned (\appref{sec:telemetry-mae}).

\subsection{LLM fine-tuning}
\label{sec:llm}

\begin{table}[t]
  \centering
  \begin{minipage}[t]{0.47\textwidth}
    \centering
    \caption{SmolLM2-135M on WikiText-2, mean $\pm$ s.e.\ over three seeds, best in \textbf{bold}.}
    \label{tab:smollm_wikitext}
    \begin{tabular}{lc}
      \toprule
      \textbf{Optimizer} & \textbf{Test PPL $\downarrow$} \\
      \midrule
      AdamW      & $14.405 \pm 0.001$ \\
      AdaTAMW    & $14.947 \pm 0.003$ \\
      AM-AdamW   & $14.402 \pm 0.008$ \\
      AGAM-AdamW & $\mathbf{14.388 \pm 0.002}$ \\
      \bottomrule
    \end{tabular}
  \end{minipage}\hfill
  \begin{minipage}[t]{0.47\textwidth}
    \centering
    \caption{Qwen2.5-3B LoRA on GSM8K, mean $\pm$ s.e.\ over three seeds, best per family in \textbf{bold}.}
    \label{tab:gsm8k_qwen}
    \begin{tabular}{lc}
      \toprule
      \textbf{Optimizer} & \textbf{Exact match (\%) $\uparrow$} \\
      \midrule
      AdamW       & $68.69 \pm 0.31$ \\
      AdaTAMW     & $68.16 \pm 0.42$ \\
      AM-AdamW    & $67.96 \pm 0.34$ \\
      AGAM-AdamW  & $\mathbf{69.37 \pm 0.36}$ \\
      \midrule
      Lion        & $67.80 \pm 0.21$ \\
      AGAM-Lion   & $\mathbf{69.57 \pm 0.50}$ \\
      \bottomrule
    \end{tabular}
  \end{minipage}
\end{table}

On WikiText-2, AGAM-AdamW reaches the lowest test perplexity (\tabref{tab:smollm_wikitext}). The margins there are small because SmolLM2 starts from a strong pre-trained checkpoint and is fine-tuned for 780 steps, which leaves little misalignment for the gate to act on compared to training from scratch. The gains are larger on GSM8K (\tabref{tab:gsm8k_qwen}), where AGAM improves exact match by $0.68$ points over AdamW and by $1.77$ points over Lion, while AdaTAMW and AM-AdamW both fall below plain AdamW. AGAM is therefore the only alignment-aware method evaluated that improves on its base optimizer in both tasks (Q1, Q4). Its gains are also larger with Lion than with AdamW in both transformer-based experiments. Moreover, across all of our AdamW- and Lion-based experiments (MAE pre-training and LLM fine-tuning), AGAM's best hyperparameter configuration coincides exactly with that of its base optimizer, indicating that settings already tuned for AdamW or Lion can be reused directly.

\textbf{Is the adaptive gate necessary?} Holding the gate at a constant turns AGAM-SGD into QHM up to a step scale (\remref{rem:gain}), which separates the gradient--momentum mixture from its adaptation (\appref{app:agam-control}). In every experiment, the fixed gate is the best of $c\in\{0.2, 0.5, 0.9, \bar{c}\}$, with $\bar{c}$ AGAM's mean gate. Adaptivity yields consistent gains in standard training. On ResNet-50/CIFAR-100, at each method's best learning rate, AGAM leads the fixed gate by $0.28$ points with cosine decay and by $0.55$ at a constant learning rate (\tabref{tab:agam-control}), and it reaches the validation target sooner in $8$ of the $10$ cells in which both reach it. The transformers show the same pattern. Against a fixed gate, the adaptive gate improves GSM8K exact match by $1.26$ points with AdamW and by $1.56$ with Lion, and the MAE linear probe by $0.55$ and $2.21$ points (Tables~\ref{tab:fixed-gate-mae} and~\ref{tab:fixed-gate-gsm8k}). The gains grow where training is unstable. At $B=4096$, the fixed gate finishes below $60\%$ in three of eight seeds (one collapses to $7.4\%$) and trails AGAM by $11.45$ points (\tabref{tab:fixed-gate-harsh}). A fixed gate is also not hyperparameter-free. Its value must be tuned for different training settings (e.g., \figref{fig:fixed-gate-sensitivity}), and it also lacks AGAM's descent certificate (\remref{rem:fixed-certificate}). The best gate typically coincides with $\bar{c}$, which is unknown in advance and ranges from $0.65$ to $0.815$ across our tasks. Adaptivity also turns the alignment gate into a diagnostic of the training dynamics, a signal that a fixed gate cannot provide. Its per-tensor telemetry shows when and where the proposed update conflicts with the gradient (\appref{sec:telemetry}), and the misalignment statistics it measures are reliable predictors of AGAM's gain over SGDM, especially in the first $20$ epochs, where the rank correlation $\rho$ is between $0.81$ and $0.83$ (\appref{sec:telemetry-gain}).

\section{Conclusion}
\label{sec:conclusion}
We introduced AGAM, a simple drop-in gating mechanism for momentum-based optimizers that attenuates the contribution of historical momentum while preserving the base optimizer's state recurrences. Optimizers augmented with AGAM require no additional hyperparameters or special tuning. Our analysis establishes exact connections to quasi-hyperbolic optimization and a sharp descent certificate for AGAM-SGD. Across diverse tasks, AGAM consistently outperforms both its base optimizers and the evaluated alignment-aware baselines. Compared with a fixed gate, which reduces AGAM to quasi-hyperbolic variants, the adaptive gate yields steady gains in standard training and larger gains in unstable regimes, without the burden of tuning a regime-dependent gate hyperparameter. These results support a practical design principle: let the alignment between the current gradient and the proposed update govern how much of the accumulated momentum enters each step, while preserving the full history for future updates.

\subsubsection*{Reproducibility statement}

Algorithm~\ref{alg:agam} specifies AGAM for a generic momentum-based optimizer, Equations~\ref{eq:agam_sgd_m}, \ref{eq:agam_adam_meff}--\ref{eq:agam_adam}, and~\ref{eq:agam_lion} give the SGDM, AdamW, and Lion instantiations, and Algorithm~\ref{alg:agam_pytorch} gives their PyTorch code. \Appref{app:experimental-details} lists the architecture, data pipeline, training recipe, hyperparameter grid, selection rule, and seeds of every experiment, including the frozen linear-probe and fine-tuning protocols used to evaluate the MAE encoders. The complete assumptions and proofs of \lemref{lem:descent}, \propref{prop:snr}, and \thmref{thm:alt} are in Appendices~\ref{sec:theory}, \ref{app:proofs}, and~\ref{app:altthm}, and \appref{app:verification} describes the numerical checks of every derived identity against the implementation. The implementation of AGAM's variants and of every baseline is available at \url{https://github.com/OSuwaidi/AGAM}.

\subsubsection*{Ethics statement}

This work studies a general-purpose optimization algorithm and does not involve human subjects, personally identifiable information, or new data collection. All datasets and pre-trained models we use are publicly available and are used under their released licenses. We are not aware of any conflicts of interest.

\subsubsection*{AI use statement}

We used generative AI tools in several parts of this work. They assisted with literature search, helping identify prior work, pertinent methods, and candidate baselines. We also used them to proofread, polish, and restructure the text. Further assistance involved developing plotting code and validating analyses. The tools also assisted in drafting, verifying, and refining mathematical derivations and proofs. We reviewed all AI-assisted contributions and take full responsibility for the final manuscript, including its text, claims, and results.

\subsubsection*{Acknowledgments}
This research was supported in part by the High-Performance Computing (HPC) environment at the American University of Sharjah (AUS). The authors acknowledge the AUS-HPC team for providing the computational infrastructure and technical support. This research was also supported by Khalifa University of Science and Technology (KU) under Award 8474000660. Additional support came from the Advanced Research and Innovation Center (ARIC), which is jointly funded by Aerospace Holding Company LLC, a wholly owned subsidiary of Mubadala Investment Company PJSC, and KU.

\bibliography{references}
\bibliographystyle{iclr2027_conference}

\appendix

\section{Extended Related Work}
\label{app:ext-related}

\paragraph{Momentum and adaptive methods.}
We consider the stochastic minimization problem
$\min_{\vtheta \in \R^d} f(\vtheta) = \E_{\xi \sim \mathcal{D}}[\ell(\vtheta;
\xi)]$, with stochastic gradient $\gt = \nabla \ell(\vtheta_t; \xi_t)$.
Heavy-ball momentum \citep{polyak1964} accumulates $\vm_t = \beta \vm_{t-1} + \gt$,
and Nesterov acceleration \citep{nesterov1983} changes where momentum enters the
gradient evaluation. Adaptive
methods \citep{duchi2011adagrad,tieleman2012rmsprop,kingma2015adam} additionally
rescale each coordinate by a second-moment estimate, a running sum in AdaGrad
and an EMA $\vv_t = \beta_2 \vv_{t-1} + (1-\beta_2)\gt^2$ in RMSProp and Adam.
Adam updates $\vtheta_{t+1} = \vtheta_t - \eta_t \hat\vm_t / (\sqrt{\hat\vv_t} +
\epsilon)$ with bias-corrected EMAs of both moments, and AdamW
\citep{loshchilov2019adamw} decouples weight decay from this adaptive
rescaling. On the theory side, \citet{yan2018unified} give a unified
stationarity analysis of stochastic momentum, which \citet{liu2020improved}
sharpen. \citet{gitman2019momentum} characterize asymptotic convergence, local
stability, and the stationary distribution of momentum methods.
\citet{reddi2018convergence} show that Adam can fail to converge under
otherwise standard assumptions, which is why our stationarity bound for
AGAM-Adam (\appref{sec:theory}) assumes explicit spectral bounds on the
preconditioner. In the canonical implementations of these methods, $\beta$ (or $\beta_1$) is a
constant, so the averaging horizon $\approx 1/(1-\beta)$ is the same for every
parameter and every phase of training. AGAM keeps this stored horizon and
adapts how much of the memory enters the applied step.

\paragraph{Coefficient schedules.} A separate line of work changes Adam's moment coefficients or statistics by a
fixed rule: increasing $\beta_2$ over time \citep{reddi2018convergence},
rectifying the variance of the adaptive step early in training
\citep{liu2020radam}, or replacing the second moment with the gradient's squared
deviation from its EMA \citep{zhuang2020adabelief}. Convergence proofs for
adaptive momentum often lean on coefficient schedules: \citet{defossez2022adam}
take $\beta_2 = 1-1/T$, and MGUP's convergence theorem \citep{chang2025mgup} takes
$\beta_{1,t} = 1-t^{-1/2}$. Both tie the coefficient to the training horizon or the step
count rather than to the iterate. AGAM is instead \emph{state-dependent}, and
\thmref{thm:alt} allows a fixed $\beta=0.9$ under its step-size and spectral
restrictions, at the price of an explicit stochastic residual.

\paragraph{The unit of adaptation.} Treating each tensor as the unit of adaptation also has strong precedent: LARS
\citep{you2017lars} and LAMB \citep{you2020lamb} set per-layer trust ratios
from weight and update norms, Adafactor \citep{shazeer2018adafactor} factorizes
second-moment state per tensor, and Muon \citep{jordan2024muon} orthogonalizes
updates matrix-wise. This granularity is attractive here as well: it
captures genuine heterogeneity across the network while keeping the bookkeeping
to a handful of scalars per tensor and avoiding the noise of per-coordinate statistics.
AGAM adopts the same unit for a different quantity: the temporal alignment
between the optimizer's proposed step and the gradient that step is meant to
follow.

\paragraph{Magnitude-based controls.} Further from AGAM,
signSGD \citep{bernstein2018signsgd} and Lion \citep{chen2023lion} discard
update magnitude entirely, Grokfast \citep{lee2024grokfast} reshapes the
frequency content of the gradient with fixed coefficients, and gradient
clipping \citep{pascanu2013clipping} bounds magnitude but is blind to
direction.

\section{Design Rationale in Detail}
\label{app:design}

This appendix expands on \secref{sec:design}.

\paragraph{Transient gating.} AGAM leaves the base optimizer's persistent momentum recursion $\vm_t =
\mmap(\beta,\, \vm_{t-1},\, \gt)$ \emph{untouched}: the gate is applied transiently, altering only the applied step. This preserves the accumulated gradient history needed to navigate ill-conditioned, high-curvature ravines~\citep{goh2017momentum}. Because the gate depends on a stochastic mini-batch gradient, this design avoids permanently attenuating the stored history in response to a single potentially spurious misalignment measurement. The gate can still affect future momentum by changing the parameter trajectory, and the proof of \thmref{thm:alt} controls this effect through the tracking error of the stored moment.

\paragraph{Tensor-wise gating.} AGAM computes one scalar alignment gate $\gamma_t^{(k)}$ independently for each
parameter tensor $k$ at every step, so different tensors can retain different effective momentum coefficients $\beff=\gamk\beta$ rather than sharing a single model-wide response. A model-wide cosine aggregates tensors that may be in substantially different alignment states: it can be dominated by the tensors with the largest gradient and update norms, so agreement in some tensors can offset disagreement in others. \Appref{sec:telemetry} shows that AGAM's gates indeed follow different trajectories across parameter groups and depths.

\paragraph{Alignment with the proposed update.} AGAM evaluates alignment against the base optimizer's proposed direction $\ut$ (including any preconditioning), \emph{after} incorporating the current gradient, rather than against the previous, stale momentum $\vm_{t-1}$. The justification for this choice is threefold: intuitive, theoretical, and empirical. First, because deep learning training is inherently stochastic, each gradient is computed on a slightly different landscape whose shape is determined by the mini-batch sampled at that step. Hence, $\vm_{t-1}$ reflects the average landscape seen up to step $t-1$, whereas $\gt$ reflects only the most recent one. To avoid mistaking mini-batch noise for genuine directional misalignment, we fold $\gt$ into the buffer before measuring alignment, which yields an up-to-date reference direction. Moreover, the first-order change in the mini-batch loss along $-\ut$ is proportional to $-\langle \gt,\ut\rangle$, which motivates update--gradient alignment as the gating signal. Disagreement between $\vm_{t-1}$ and $\gt$, by contrast, does not imply that the resulting proposal opposes $\gt$.

Second, incorporating the current gradient makes the probe deliberately conservative and \emph{norm-sensitive}. Consider heavy-ball momentum, for which $\ut = \vm_t=\beta\vm_{t-1}+\gt$. For nonzero orthogonal $\gt$ and $\vm_{t-1}$, that is, $\inner{\gt}{\vm_{t-1}}=0$, we obtain $\cossim(\gt,\, \vm_t) = \|\gt\|/\|\vm_t\| = \bigl(1+\beta^2\|\vm_{t-1}\|^2/\|\gt\|^2\bigr)^{-1/2} > 0$.
Thus, the cosine still yields a positive alignment despite the orthogonality, because the proposed-direction statistic reflects the relative norms. Only when $\beta\|\vm_{t-1}\| \gg \|\gt\|$, so that adding the current gradient leaves the proposed direction essentially unaltered, does the similarity approach zero and $\gamma_t$ approach $1/2$. In that case, the applied momentum coefficient is halved ($\beta_{\mathrm{eff},t} \approx 0.5\beta$), which makes the update more gradient-driven. More generally, for $0<\beta<1$ and nonzero vectors, the proposed update is misaligned precisely when
\begin{equation}
  \label{eg:misalign-app}
  \gamt < \tfrac12
  \;\Longleftrightarrow\;
  \beta\langle \gt,\vm_{t-1}\rangle < -\|\gt\|^2
  \;\Longleftrightarrow\;
  \beta\,
  \underbrace{\frac{\|\vm_{t-1}\|}{\|\gt\|}}_{\text{relative norm}}\,
  \underbrace{\cossim(\gt,\, \vm_{t-1})}_{\text{angular alignment}}
  < -1.
\end{equation}
Unlike the sign of the stale-buffer cosine alone, this condition depends jointly on the angular disagreement and on the relative magnitude of the historical component. \Appref{sec:theory} makes the argument quantitative: under the independent zero-mean Gaussian model, the stale-buffer cosine has expectation zero, while the updated-probe cosine concentrates around a positive value in high dimension (\propref{prop:snr}). \Appref{sec:telemetry} compares this reference value with training telemetry.

Third, because the misalignment condition in Equation~\ref{eg:misalign-app} is norm-sensitive, it requires the scaled momentum norm $\beta\|\vm_{t-1}\|$ to exceed the gradient norm. If gradient norms fall faster than the stored buffer adapts, this relative norm grows and misalignment becomes easier to reach, although learning-rate decay alone does not imply that ordering. Consistent with this, the share of misaligned steps rises again late in training under warmup and cosine decay, but not under a constant learning rate: on ResNet-50, the misalignment rate of the normalization parameters under AGAM-SGD bottoms out near $0.2\%$ around epochs 20--30 and climbs back to about $2\%$ as the learning rate anneals (\figref{fig:tel-r50-mis-evo}), and that of the biases under AGAM-AdamW during MAE pre-training rises to $1$--$3\%$ over the final fifty epochs (\figref{fig:tel-mae-mis-groups}). Late in training, the gate is therefore more active under the standard decayed schedule, which highlights a practical benefit of folding the current gradient into the buffer before computing the similarity.

\section{Connections to Related Methods}
\label{sec:connections}

AGAM does not write the gated momentum to the state because the gate is driven by a single stochastic mini-batch gradient: a strong but spurious misalignment would otherwise permanently erase the buffer's accumulated gradient history. AGAM also introduces no additional hyperparameters and merely inherits those of its base optimizer, whereas TAM adds a smoothing rate and a gradient floor, and AM a proximal weight and a momentum cap. A related distinction is that AGAM \emph{attenuates} the coefficient used in the immediate direction rather than replacing the stored one: $\beff=\gamk\beta\in[0,\beta]$, while the stored recurrence keeps $\beta$, and the base direction is recovered exactly at $\gamk=1$. AM instead adapts the coefficient inside the stored recurrence, clipped to $[0,\beta_{\max}]$, and TAM keeps its stored coefficient fixed and damps the incoming gradient.

The formulation of AGAM's adaptive gating coefficient in Equation~\ref{eq:gate} uses the same affine remapping $\phi$ of $s_t$ as the TAM optimizer \citep{malviya2024tam}. However, unlike the model-wide gate used by TAM and by the global AM variants \citep{topollai2025am}, AGAM computes one scalar alignment gate \(\gamma_t^{(k)}\) independently for each parameter tensor \(k\) at every optimization step. This fine-grained resolution lets each tensor respond to its own local optimization geometry. Consequently, different tensors may retain substantially different effective momentum coefficients $\beff=\gamk\beta$ at the same step and follow different evolution profiles, as we show in \appref{sec:telemetry}. Writing a model-wide cosine as $\sum_k w_k\cossim(\gk,\, \uk)$ with $w_k = \|\gk\|\|\uk\|/(\|\gt\|\|\ut\|)$ shows how tensors with large gradient and update norms can dominate it. These weights are nonnegative and sum to at most one, so cancellation across tensors and norm imbalance can obscure tensor-level disagreement. AM also has a per-layer AdamW variant, and our AM-AdamW baseline uses per-tensor coefficients, so tensor-wise adaptation alone does not distinguish AGAM from every AM formulation.

A further distinction is that AGAM acts entirely through the base optimizer's momentum map $\mmap$, applied transiently, whereas TAM damps the incoming gradient inside its recursion and AM modulates both terms through a weighted combination. AGAM and AM resolve the momentum--gradient conflict in the same direction: strong disagreement shrinks the effective momentum coefficient, making the update more gradient-driven and less dependent on stale history. TAM instead shrinks the mini-batch gradient upon misalignment, giving precedence to the momentum direction, which is the opposite resolution of the same conflict.

Perhaps the most consequential difference, however, is that AGAM derives its gate from the \emph{updated} direction $\ut$ proposed by the base optimizer, rather than from the prior, stale buffer $\vm_{t-1}$. To see why this matters, consider the zero-mean isotropic noise model of the steady state, $\gt \sim \mathcal{N}(\mzero, \sigma^2 \mI)$, with gradients at different iterations independent, $\gt \perp\!\!\!\perp \vg_{t-1},\vg_{t-2},\ldots$. Then $\gt$ is independent of $\vm_{t-1}$ and symmetric about zero, so
\[
  \mathbb E[\vm_{t-1}^{\top}\gt]=0
  \qquad\text{and}\qquad
  \mathbb E[\cossim(\gt,\, \vm_{t-1})] = 0 .
\]
In this steady state, $\gt$ and $\vm_{t-1}$ are therefore nearly orthogonal in high dimension, and the stale-buffer cosine carries little information about the relationship between the two directions. Consistent with this, \citet[App.~A.2.1]{malviya2024tam} report that TAM's smoothed correlation $\hat s_t$ settles near zero as training progresses. Since TAM also initializes $\hat{s}_0 = 0$, its damping factor $(1+\hat s_t)/2$ stays close to $1/2$: on average, TAM simply halves the incoming mini-batch gradient before committing it to memory, giving precedence to the variance-reduced momentum over the instantaneous stochastic direction.

Because AGAM absorbs the current gradient into the momentum buffer first, its statistic is instead \emph{norm-sensitive}. In the same orthogonal case, the heavy-ball probe gives $\cossim(\gt,\, \vm_t) = \bigl(1+\beta^2\|\vm_{t-1}\|^2/\|\gt\|^2\bigr)^{-1/2} > 0$ (\appref{app:design}): a gradient whose norm is comparable to or larger than the scaled momentum norm yields clearly positive alignment, indicating that it still shapes the effective update direction. Only when the momentum's relative norm is much larger does the similarity approach zero and the gate approach $1/2$, which halves the applied momentum coefficient and makes the update more gradient-driven.

\subsection{Composing two momentum-reweighting rules}
\label{app:composition}

The resolutions below explain why we treat TAM, AM, and AGAM as alternatives rather than as components to stack. Consider one tensor with $s=\cossim(\gt,\, \vm_{t-1})$, and apply AGAM's transient gate once to the step proposed by TAM and once by AM.

\emph{TAM followed by AGAM.} TAM proposes $\ut=\beta\vm_{t-1}+d_t\gt$ with $d_t=\epsilon+(1+\hat s_t)/2$. Under sustained opposition $\hat s_t\to-1$, so $d_t\to\epsilon$ and $\ut\to\beta\vm_{t-1}$: TAM drops the gradient and keeps the history. AGAM's gate on this proposal is $\gamt=(1+\cossim(\gt,\, \ut))/2\to(1+s)/2\to0$, which drops the history. The applied step $\gamt\beta\vm_{t-1}+d_t\gt$ therefore vanishes in exactly the situation that both methods target. With the unsmoothed cosine ($\hat s_t=s$, $\epsilon=0$) and $s=-0.9$, the composite step has norm $0.03$, $0.02$, and $0.11$ in units of $\|\gt\|$ for $\beta\|\vm_{t-1}\|/\|\gt\|=0.5$, $1$, and $3$, against $0.60$, $0.52$, and $0.73$ for AGAM alone.

\emph{AM followed by AGAM.} With buffer $\vm_{t-1}$, AM-MSGD sets
$\beta_t=\operatorname{clip}_{[0,\beta_{\max}]}\bigl((\|\gt\|^2+2\lambda\inner{\gt}{\vm_{t-1}}-\lambda\|\vm_{t-1}\|^2)/\|\vm_{t-1}-\gt\|^2\bigr)$
and stores $\vm_t=\tfrac{\beta_t+\lambda}{1+\lambda}\vm_{t-1}+\tfrac{1-\beta_t}{1+\lambda}\gt$. At exact opposition with $\|\vm_{t-1}\|\ge0.5\|\gt\|$ and $\lambda=0.1$, $\beta_t$ falls from $\beta_{\max}=0.9$ to at most $0.39$, so the stored direction is already dominated by the gradient. For $\cossim(\gt,\, \vm_{t-1})\le-0.5$ and $\|\vm_{t-1}\|/\|\gt\|\in[0.5,3]$, its cosine with $\gt$ is at least $0.75$ and AGAM's gate on it is at least $0.87$, so the second correction has almost nothing left to act on.

In these regimes, stacking two of these rules is thus either destructive or redundant, and a practitioner would use one of them. Update-reweighting rules have no such overlap, because they act on the coordinates of a step that has already been formed.

\section{Theoretical Analysis}
\label{sec:theory}

We distinguish exact update identities, geometric statements about the observed
gradient, and convergence under an explicit stochastic oracle model. The
analysis uses fixed first-moment coefficients in $[0,1)$ and the default transient gate of \eqref{eq:gate}
with no Nesterov term. AGAM-SGD uses the undampened heavy-ball buffer, and
AGAM-Adam uses complementary gradient weighting and the coefficient-mass
normalization in \eqref{eq:agam_adam_m}. Decoupled weight decay is excluded
from the convergence theorem and treated in \appref{app:wd}.

The identities and geometric results apply to individual parameter tensors.
The convergence theorem instead treats the concatenated parameter vector,
with a separate gate for each tensor and a global smoothness constant. Mere
blockwise smoothness does not justify replacing this constant by separate
block constants when all blocks move simultaneously.

\subsection{Exact representations and state preservation}

\begin{proposition}[Quasi-hyperbolic representations]
  \label{prop:unified}
  For each tensor, the AGAM-SGD direction is
  \[
    \ueff=(1-\gamt)\gt+\gamt\vm_t,
    \qquad \vm_t=\beta\vm_{t-1}+\gt.
  \]
  For AGAM-Adam, with $\vm_t=\beta_1\vm_{t-1}+(1-\beta_1)\gt$,
  \[
    \ueff=\mathbf D_t^{-1}\bigl[(1-\nu_t)\gt+\nu_t\hat\vm_t\bigr],
    \qquad
    \nu_t=\frac{\gamt(1-\beta_1^t)}{1-\gamt\beta_1^t}\in[0,\gamt].
  \]
  Thus AGAM-Adam has the QHAdam update form with $\nu_2=1$ and an adaptive
  first-moment mixture. AGAM-SGD has a QHM representation with the gain given
  in \remref{rem:gain}. AGAM-Lion applies the sign of the QHM mixture in
  \eqref{eq:agam_lion_qh}, but the signed step itself is not a QHM step.
\end{proposition}

For SGD and Adam, setting every gate to one recovers the corresponding base
update, and setting it to zero removes the historical first-moment
contribution for that step. Adam's second-moment history remains present.
These identities concern the gradient-driven direction, and identical decoupled
weight decay can be added to both sides. Normalizing Adam's realized
coefficient mass is an algebraic correction, not a claim of statistical
unbiasedness for a gradient-dependent gate.

State preservation means that the stored moments follow the base recurrences
on the gradients encountered by AGAM. A separate base-optimizer run generally
encounters different gradients and therefore has different numerical states.
The applied memory coefficient lies in $[0,\beta]$, while the decay rate of
the stored memory remains $\beta$. For SGD,
$\|\ueff\|\le\max\{\|\gt\|,\|\vm_t\|\}$.

With empty memory and a nonzero gradient, the ideal SGD gate equals one.
For Adam and Lion the proposed direction need not be parallel to the gradient,
so their first-step gates need not equal one. Nevertheless, Adam's
coefficient-mass normalization and Lion's sign operation recover their base
updates on the first step. The cosine is exactly invariant to positive rescaling of either of its two
vector arguments. Numerical norm floors and Adam's fixed additive $\epsilon$
can break invariance of an entire run to rescaling the loss.

\begin{remark}[Effective gain]
  \label{rem:gain}
  For AGAM-SGD, set $\vz_t=(1-\beta)\vm_t$. Then
  \[
    \ueff=k_t\bigl[(1-\nu_t)\gt+\nu_t\vz_t\bigr],\qquad
    k_t=\frac{1-\beta+\beta\gamt}{1-\beta},\qquad
    \nu_t=\frac{\gamt}{1-\beta+\beta\gamt}.
  \]
  The gate changes both the QHM mixture and its gain. Even with a fixed
  gate $\gamma$, the historical gradient weights are $\gamma\beta^j$ for
  $j\ge1$, not $(\gamma\beta)^j$. A fixed gate therefore gives a fixed QHM
  mixture with stored decay $\beta$, not heavy ball with decay $\gamma\beta$.
\end{remark}

\subsection{Geometry of the applied direction}

\begin{lemma}[Sharp descent certificate for AGAM-SGD]
  \label{lem:descent}
  Let $\gt\ne0$, $\vm_t\ne0$, and use the ideal cosine gate
  $\gamt=(1+s_t)/2$, where $s_t=\cossim(\gt,\, \vm_t)$ and
  $\cosal_t=\|\vm_t\|/\|\gt\|$. Then the alignment score between the applied direction $\ueff$ and the observed gradient $\gt$ is:
  \begin{equation}
    \label{eq:descent-score}
    \frac{\inner{\gt}{\ueff}}{\|\gt\|^2}
    =\frac{1-s_t+\cosal_t s_t(1+s_t)}{2}.
  \end{equation}
  The score is strictly positive if $s_t\ge0$ or $s_t=-1$. For
  $-1<s_t<0$ (misalignment), it is positive exactly when
  \[
    \cosal_t<\frac{1-s_t}{-s_t(1+s_t)}.
  \]
  Consequently $\cosal_t<3+2\sqrt2$ guarantees strict positivity at every
  angle. At $\cosal_t=3+2\sqrt2$ the score is nonnegative and vanishes only
  at $s_t=1-\sqrt2$. The threshold is sharp and cannot be improved for tensors with at
  least two entries: for every $\cosal_t>3+2\sqrt2$, there exists an angle such that $s_t$ makes the score negative. At exact antiparallel alignment, the gate is zero and $\ueff=\gt$.
\end{lemma}

The certificate concerns the observed gradient and the gradient-driven
direction. It does not guarantee descent of the population objective for a
noisy mini-batch, nor a decrease for an arbitrary learning rate. If
$\gt=\nabla f(\vtheta_t)$, $f$ is $L$-smooth, and
$\inner{\gt}{\ueff}>0$, then
\[
  0<\eta_t<\frac{2\inner{\gt}{\ueff}}{L\|\ueff\|^2}
  \quad\Longrightarrow\quad
  f(\vtheta_t-\eta_t\ueff)<f(\vtheta_t).
\]
For nonzero directions, the SGD interpolation also gives
$\cossim(\gt,\, \ueff)\ge\cossim(\gt,\, \vm_t)$. The angle can improve while
remaining obtuse: $\gt=(1,0)$ and $\vm_t=(-10,10)$ give
$\inner{\gt}{\ueff}\approx-0.611$. Numerical norm clamping preserves the
interpolation but not the angle-specific constant above
(\appref{app:representations}).

\begin{figure}[t]
  \centering
  \includegraphics[width=0.8\linewidth]{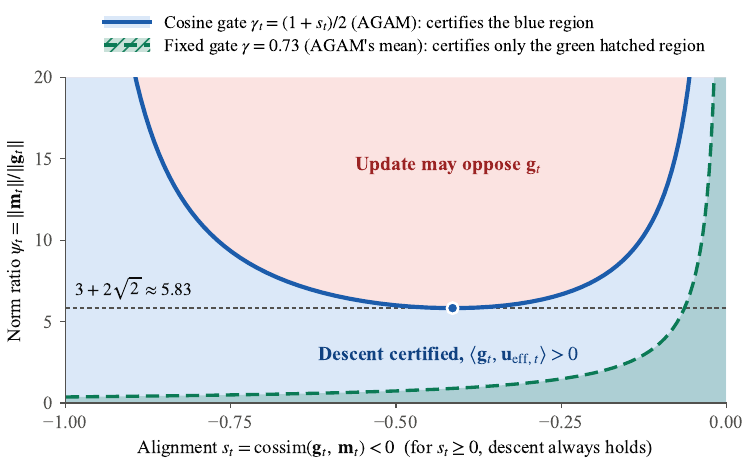}
  \caption{Descent certificate of AGAM-SGD for misaligned steps: $s_t=\cossim(\gt,\, \vm_t)<0$ (for
    $s_t\ge0$ both gates always descend). The cosine gate keeps $\inner{\gt}{\ueff}>0$ throughout the
    blue region below the solid curve and can oppose $\gt$ only in the red region, which requires
    $\cosal_t=\|\vm_t\|/\|\gt\|>3+2\sqrt2$ (\lemref{lem:descent}). The curve diverges as $s_t\to-1$
    because the gate fully closes there. A fixed gate at AGAM's mean $(\gamma=0.73)$ certifies only the green hatched region below the dashed curve, $\cosal_t<0.37/|s_t|$, and heavy ball ($\gamma=1$)
  certifies no misaligned step.}
  \label{fig:descent-certificate}
\end{figure}

\begin{remark}[Fixed gates do not share the certificate]
  \label{rem:fixed-certificate}
  For a fixed gate $\gamt\equiv\gamma\in[0,1]$, $\ueff=(1-\gamma)\gt+\gamma\,\vm_t$ gives
  $\inner{\gt}{\ueff}/\|\gt\|^2=(1-\gamma)+\gamma\,s_t\cosal_t$, which is affine in $s_t$
  and smallest at $s_t=-1$. It is therefore positive at every angle exactly when
  $\cosal_t<(1-\gamma)/\gamma$, which is $0.37$ at AGAM-SGD's mean gate $\gamma=0.73$
  (\appref{sec:telemetry}). The cosine gate keeps the score positive at every
  angle for all $\cosal_t<3+2\sqrt2$ (\lemref{lem:descent}). A fixed gate
  reaches this radius only if $\gamma\le1/(4+2\sqrt2)\approx0.146$, which weights the
  stored buffer by $0.13$ instead of $\beta=0.9$ at every step, whereas AGAM
  keeps $\gamt\approx0.73$ on average because its gate is small exactly when
  $s_t<0$ (\figref{fig:descent-certificate}). Theorem~\ref{thm:alt}, in contrast,
  holds for every gate in $[0,1]$ and does not distinguish AGAM from a fixed
  mixture.
\end{remark}

For Adam, the same interpolation argument applies relative to $\mathbf D_t^{-1}\gt$,
not necessarily to $\gt$. Writing
$A=\gt^\top\mathbf D_t^{-1}\gt>0$ and
$B=\gt^\top\mathbf D_t^{-1}\hat\vm_t$ gives
\begin{equation}
  \label{eq:adam-score}
  \inner{\gt}{\ueff}=(1-\nu_t)A+\nu_t B.
\end{equation}
If $B<0$, this is positive exactly when $\nu_t<A/(A-B)$, but the cosine gate
does not enforce that condition universally.

\begin{proposition}[Signed agreement for AGAM-Lion]
  \label{prop:lion-agreement}
  Let $\vc_t=\beta_1\vm_{t-1}+(1-\beta_1)\gt$ and
  $\widetilde\vc_t=(1-\gamt)\gt+\gamt\vc_t$, with $\gamt\in[0,1]$.
  Using $\operatorname{sign}(0)=0$:
  \[
    \inner{\gt}{\operatorname{sign}(\widetilde\vc_t)}
    \ge \inner{\gt}{\operatorname{sign}(\vc_t)}.
  \]
\end{proposition}
\begin{proof}
  Coordinatewise, mixing $c_{t,i}$ with $g_{t,i}$ cannot change an agreeing
  sign into a disagreeing sign. A disagreeing sign can remain unchanged,
  become zero, or become agreeing, and a zero sign can only remain zero or become agreeing. Thus
  $g_{t,i}\operatorname{sign}(\widetilde c_{t,i})\ge
  g_{t,i}\operatorname{sign}(c_{t,i})$, and summing over $i$ proves the claim.
\end{proof}
The resulting score can still be negative. This comparison neither extends
the SGD norm-ratio certificate to Lion nor includes decoupled weight decay.
The one-step smoothness interpolation for SGD is proved separately in
\appref{app:interp}. It is an upper bound, not a guarantee that the chosen
gate minimizes loss.

\subsection{A local noise model for the gate}
\label{sec:theory-snr}

The inclusion of the current gradient in the probe creates positive
alignment even without population signal. The following calculation makes
that effect explicit for AGAM-SGD.

\begin{proposition}[High-dimensional Gaussian reference]
  \label{prop:snr}
  Fix $0<\beta<1$ and $\sigma>0$. In dimension $d$, let
  $\gt=\vmu_d+\vxi_t$, with $\vxi_t$ independent across time and distributed as
  $\mathcal N(\mzero,\sigma^2\mI_d)$. Use the equilibrated heavy-ball buffer and the
  ideal cosine. If $\|\vmu_d\|^2/(d\sigma^2)=\kappa$ is fixed as
  $d\to\infty$, then $s_t=s_\infty(\kappa)+\mathcal O_p(d^{-1/2})$, where
  \begin{equation}
    \label{eq:snr}
    s_\infty(\kappa)
    =\frac{\kappa+1-\beta}
    {\sqrt{(\kappa+1)\{\kappa+(1-\beta)/(1+\beta)\}}},
    \qquad
    \gamma_\infty(\kappa)=\frac{1+s_\infty(\kappa)}2.
  \end{equation}
  The gate converges in probability and in expectation to
  $\gamma_\infty(\kappa)$. The limiting cosine is strictly increasing in
  $\kappa\ge0$ and tends to one as $\kappa\to\infty$. At zero signal,
  \begin{equation}
    \label{eq:floor}
    \gamma_\infty(0)=\frac{1+\sqrt{1-\beta^2}}2
    \approx0.71794\quad(\beta=0.9).
  \end{equation}
  For the zero-mean case of this model only,
  $\operatorname{Var}(\gamt)=\beta^4/(4d)+o(d^{-1})$.
\end{proposition}

Equation~\ref{eq:floor} is a reference value for a specified limiting model,
not a lower bound on individual gates or on means measured during training.
Finite tensors can have gates below $1/2$, and anisotropy, temporal
dependence, and a drifting mean can change the reference. Isotropy alone
does not imply the concentration used in the proof. A gate near $0.718$
therefore does not itself demonstrate useful signal or an improved signal-to-noise ratio (SNR).
In the same zero-mean model, the stale-buffer cosine used by TAM has expectation zero
and converges to zero in high dimension. These statements compare
statistics and do not assert that TAM gates momentum in the same way as
AGAM. The calculation also does not apply directly to the preconditioned
Adam or signed Lion probes.

\subsection{Stationarity with a fixed momentum coefficient}

For the full parameter vector, both AGAM-SGD and AGAM-Adam admit the representation
\begin{equation}
  \label{eq:common}
  \ueff=\mH_t\bigl[(\mI-\mN_t)\gt+\mN_t\vz_t\bigr],
  \qquad 0\preceq\mN_t\preceq\mI,
\end{equation}
where $\mN_t$ is block-scalar. For SGD,
$\vz_t=(1-\beta)\vm_t$,
$\mH_t=\operatorname{blockdiag}(k_t^{(k)}\mI)$, and $\mN_t=\operatorname{blockdiag}(\nu_t^{(k)}\mI)$, with $k_t$ and $\nu_t$
from \remref{rem:gain}. For Adam,
$\vz_t=\hat\vm_t$, $\mH_t=\mathbf D_t^{-1}$, and the blocks of
$\mN_t$ are given by \eqref{eq:adaptive_nu}.

Let $\mathcal F_{t-1}$ contain the initialization and all randomness before
sampling $\gt$. We assume a deterministic initial point and the following.
\begin{assumption}[Smooth objective]
  \label{ass:smooth}
  $f$ has an $L$-Lipschitz gradient, with $L>0$, and is bounded below by $f^\star$.
\end{assumption}
\begin{assumption}[Unbiased oracle with bounded conditional variance]
  \label{ass:unbiased}
  $\gt=\nabla f(\vtheta_t)+\vxi_t$, where
  $\E[\vxi_t\mid\mathcal F_{t-1}]=0$ and
  $\E[\|\vxi_t\|^2\mid\mathcal F_{t-1}]\le\sigma_t^2$ for deterministic
  finite variance bounds $\sigma_t^2$.
\end{assumption}
\begin{assumption}[Moment clocks and spectral bounds]
  \label{ass:preconditioner}
  All blocks receive a gradient at every step, their moment states start at
  zero, and they share a fixed first-moment coefficient $\beta\in(0,1)$
  ($\beta=\beta_1$ for Adam). There are deterministic constants
  $0<h_-\le h_+<\infty$ such that
  $h_-\mI\preceq\mH_t\preceq h_+\mI$ almost surely.
\end{assumption}

For SGD the spectral bounds hold with $h_-=1$ and
$h_+=(1-\beta)^{-1}$. For Adam, a bound
$\|\gt\|_\infty\le G_\infty$ on all gradients suffices, with
$h_-=(G_\infty+\epsilon)^{-1}$ and $h_+=\epsilon^{-1}$.
The lower spectral bound is an additional assumption, since a positive $\epsilon$
alone supplies only the upper bound. Neither $\mH_t$ nor $\mN_t$ is assumed
independent of the current gradient.

\begin{theorem}[Stationarity bound]
  \label{thm:alt}
  Under Assumptions~\ref{ass:smooth}--\ref{ass:preconditioner}, with no
  decoupled weight decay, define
  $\ve_t=\vz_t-\nabla f(\vtheta_t)$,
  $\kappa_{\mH}=h_+/h_-$, and
  $\bar\sigma_T^2=T^{-1}\sum_{t=1}^T\sigma_t^2$.
  For a constant step size satisfying
  \begin{equation}
    \label{eq:alt-step}
    0<\eta\le\min\left\{
      \frac{h_-}{4Lh_+^2},\;
      \frac{(1-\beta)h_-}{\sqrt{24}\,\beta Lh_+^2}
    \right\},
  \end{equation}
  the iterates satisfy
  \begin{equation}
    \label{eq:stationarity}
    \begin{aligned}
      \frac1T\sum_{t=1}^T\E\|\nabla f(\vtheta_t)\|^2
      \le{}&\frac{8(f(\vtheta_1)-f^\star)}{\eta h_-T}
      +\frac{12\kappa_{\mH}^2\E\|\ve_1\|^2}{(1-\beta)T}\\
      &+12\kappa_{\mH}^2\left(1+\frac1{1-\beta}\right)\bar\sigma_T^2.
    \end{aligned}
  \end{equation}
\end{theorem}

\Appref{app:altthm} gives a full proof. It controls the gradient-dependent
mixture pointwise and uses conditional unbiasedness only for the ordinary
stored-moment recurrence. With exact gradients, the theorem gives an
$\mathcal O(1/T)$ average squared-gradient bound. At fixed nonzero oracle
variance it gives a stationarity neighborhood, not a vanishing stochastic
rate. Decreasing the step size alone does not remove the noise term in this
bound. Vanishing-variance consequences, a deterministic Polyak--{\L}ojasiewicz (PL) result, and weight
decay are treated in \appref{app:altthm}.

This result is proved directly for the stated updates. A QHAdam
representation does not automatically transfer theorems proved for fixed mixing
weights or for recursively varying momentum to AGAM. Likewise, substituting Adam's
time-varying preconditioner into a constant-step heavy-ball auxiliary sequence
would introduce additional variation and dependence terms
\citep{reddi2018convergence,defossez2022adam}. The theorem does not cover
Lion's nonlinear sign operation.

\begin{remark}[Alignment geometry for Adam]
  \label{rem:geometry}
  The default cosine compares $\gt$ with
  $\mathbf D_t^{-1}\hat\vm_t$. Its numerator is exactly the observed-gradient
  descent score of the base direction. The metric cosine
  $\cossim(\mathbf D_t^{-1/2}\gt,\, \mathbf D_t^{-1/2}\hat\vm_t)$ has the same
  numerator and therefore the same sign. The raw-moment cosine and the cosine
  after applying $\mathbf D_t^{-1}$ to both vectors need not have that sign
  (\appref{app:geometry} gives explicit counterexamples).
\end{remark}

These results do not establish acceleration, improved generalization, or
uniformly improved SNR. The frozen-gate calculation in
\appref{app:noiselag} separates variance reduction from tracking a changing
mean, and \appref{app:bias} shows why an unbiased oracle need not yield an
unbiased gated update. Performance comparisons are established by the
experiments, not by the stationarity bound.

\section{Proofs and Exact Representations}
\label{app:proofs}

We suppress the tensor index in blockwise identities. The convergence proof uses the full parameter vector and the filtration defined in \appref{sec:theory}. The gate may depend on the current gradient, whereas the pre-step state is measurable before that gradient is sampled.

\subsection{Exact representations and initialization}
\label{app:representations}

\paragraph{AGAM-SGD.} With the undampened buffer
$\vm_t = \beta\vm_{t-1} + \gt$, the identity
$\ueff = (1-\gamt)\gt + \gamt\vm_t$ follows directly by substituting this recursion into the right-hand side. For the
normalized state $\vz_t = (1-\beta)\vm_t$, matching the coefficients of $\gt$
and $\vz_t$ in $\ueff = k_t\{(1-\nu_t)\gt + \nu_t\vz_t\}$ gives
$k_t(1-\nu_t) = 1-\gamt$ and $k_t\nu_t = \gamt/(1-\beta)$, hence
$k_t = (1-\beta+\beta\gamt)/(1-\beta)$ and
$\nu_t = \gamt/(1-\beta+\beta\gamt)$, which is \remref{rem:gain}. The
normalized state obeys $\vz_t = \beta\vz_{t-1} + (1-\beta)\gt$ with
$\vz_0 = \vzero$.

\paragraph{AGAM-Adam.} Before step $t$ the stored first-moment mass is
$1-\beta_1^{t-1}$. With $a_t = \beta_1\gamt$ and complementary gradient
weight $1-a_t$, the applied mass is
\[
  a_t\bigl(1-\beta_1^{t-1}\bigr) + 1 - a_t = 1 - \gamt\beta_1^{t} > 0,
\]
which is the denominator in \eqref{eq:agam_adam_m}. Substituting
$\vm_t = (1-\beta_1^t)\hat{\vm}_t$ into
$\gamt\vm_t + (1-\gamt)\gt$ and dividing by that mass proves
\eqref{eq:agam_adam_identity1} with
$\nu_t = \gamt(1-\beta_1^t)/(1-\gamt\beta_1^t)$. The normalized Adam state
$\vz_t = \hat{\vm}_t$ obeys
\begin{equation}
  \label{eq:adam-normalized}
  \vz_t = \rho_t\vz_{t-1} + (1-\rho_t)\gt,
  \qquad
  \rho_t = \frac{\beta_1(1-\beta_1^{t-1})}{1-\beta_1^{t}} \le \beta_1,
\end{equation}
with $\rho_1 = 0$, so $\vz_1 = \vg_1$. Direct subtraction gives
\[
  \nu_t-\gamt=-\frac{\gamt(1-\gamt)\beta_1^t}{1-\gamt\beta_1^t},
\]
so $0\le\nu_t\le\gamt\le1$ and $\nu_t-\gamt\to0$. For Adam, the tracking error of \thmref{thm:alt} is $\ve_1=\vxi_1$. For SGD, $\ve_1=-\beta\nabla f(\vtheta_1)+(1-\beta)\vxi_1$, hence
\[
  \E\|\ve_1\|^2\le\beta^2\|\nabla f(\vtheta_1)\|^2+(1-\beta)^2\sigma_1^2.
\]
Both representations assume a shared per-step clock and zero initialization. Missing gradients, Nesterov updates, rescaling the applied step to the base step's norm, writing the gated momentum back to the buffer, and alternative fresh-gradient weights are outside the stated configuration.

\paragraph{Degenerate cases.} The implementation clamps each alignment norm at
$10^{-8}$ and clamps the reported cosine to $[-1,1]$. The algebra and the
convergence result require only $\gamt \in [0,1]$ and are unaffected by this
floor in exact arithmetic. The angle-specific score of \lemref{lem:descent} and
the Gaussian limits of \propref{prop:snr} use the ideal cosine, for which the
floor is inactive. For SGD and Adam, a zero probe with a nonzero gradient gives gate $1/2$, and a zero gradient uses the base memory coefficient, represented here by $\gamt=1$. Lion uses the base coefficient if either vector is zero. For example, with the SGD norm floor active, the scalars $g=10^{-12}$ and $m=-2\cdot10^{-12}$ give a gate close to $1/2$ and a negative score despite a norm ratio of two. Thus the sharp ideal-cosine threshold is not asserted in this numerical regime.

\subsection{Proof of \lemref{lem:descent}}
\label{app:proof-descent}

By \propref{prop:unified}, $\inner{\gt}{\ueff} = (1-\gamt)\|\gt\|^2 +
\gamt\inner{\gt}{\vm_t} = (1-\gamt)\|\gt\|^2 + \gamt s_t\|\gt\|\|\vm_t\|$.
Substituting $\gamt = (1+s_t)/2$ and $\cosal_t = \|\vm_t\|/\|\gt\|$ and dividing by $\|\gt\|^2$ gives
\eqref{eq:descent-score}.

For $s_t \ge 0$ both numerator terms are nonnegative and not both zero. At $s_t=-1$, $\gamt=0$ and $\ueff=\gt$, so the score equals one. For $-1<s_t<0$ the
numerator is nonnegative exactly when
$\cosal_t \le h(s_t) := (1-s_t)/\{-s_t(1+s_t)\}$. Writing $a = -s_t \in (0,1)$,
$h = (1+a)/\{a(1-a)\}$ and
$h'(a) = (a^2+2a-1)/\{a(1-a)\}^2$, whose unique root in $(0,1)$ is
$a = \sqrt{2}-1$. This is a minimum, with $h = 3+2\sqrt{2}$. Hence
$\cosal_t \le 3+2\sqrt{2}$ guarantees a nonnegative score at \emph{every}
angle. At $s_t = 1-\sqrt2$, which is attainable in dimension at least two, equality gives a zero score and any larger
$\cosal_t$ gives a negative one, so the constant is sharp as a uniform
condition.

Finally, $\gamt s_t = s_t(1+s_t)/2$ is a parabola in $s_t$ minimized at
$s_t = -\tfrac12$, where it equals $-\tfrac18$, so the momentum term $\cosal_t\gamt s_t$ of the score in \eqref{eq:descent-score} is never below $-\cosal_t/8$.

A related geometric statement, for nonzero $\gt,\vm_t,\ueff$, is that
$\cossim(\gt,\, \ueff) \ge \cossim(\gt,\, \vm_t)$: a nonnegative combination
$(1-\gamt)\gt + \gamt\vm_t$ lies in the cone spanned by $\gt$ and $\vm_t$, so
adding a nonnegative multiple of $\gt$ to a positive multiple of $\vm_t$
cannot increase the polar angle from $\gt$ in $[0,\pi]$. Gating therefore never
worsens the angle to the current gradient. \emph{Angle improvement is not
descent}: an obtuse angle can remain obtuse, which is exactly what the
threshold quantifies. For AGAM-Adam, linearity of $\mathbf{D}_t^{-1}$ gives
$\ueff = (1-\nu_t)\mathbf{D}_t^{-1}\gt + \nu_t\mathbf{D}_t^{-1}\hat{\vm}_t$ and
hence the same cone property relative to $\mathbf{D}_t^{-1}\gt$. The directional score in \eqref{eq:adam-score} and its positivity condition are given in \appref{sec:theory}.

\subsection{One-step interpolation}
\label{app:interp}

\begin{lemma}
  \label{lem:interp}
  Consider AGAM-SGD on a single parameter block with all other blocks held fixed. Let $f$
  denote the resulting $L$-smooth objective, let
  $\Phi_t^{\mathrm{SGD}} = f(\vtheta_t) - \eta\inner{\nabla f(\vtheta_t)}{\gt} +
  \tfrac{L\eta^2}{2}\|\gt\|^2$, and let $\Phi_t^{\mathrm{SHB}}$ be the same
  expression with $\vm_t$ in place of $\gt$ (these are the one-step
  descent-lemma bounds of SGD and of stochastic heavy ball). Then
  \[
    f(\vtheta_t - \eta\ueff)
    \le (1-\gamt)\,\Phi_t^{\mathrm{SGD}} + \gamt\,\Phi_t^{\mathrm{SHB}} .
  \]
\end{lemma}

\begin{proof}
  By $L$-smoothness, $f(\vtheta_t - \eta\vd) \le f(\vtheta_t) -
  \eta\inner{\nabla f(\vtheta_t)}{\vd} + \tfrac{L\eta^2}{2}\|\vd\|^2$ for any
  $\vd$. Apply this with $\vd = \ueff = (1-\gamt)\gt + \gamt\vm_t$. The inner
  product is linear in $\vd$ and $\|\cdot\|^2$ is convex, so
  $\|\ueff\|^2 \le (1-\gamt)\|\gt\|^2 + \gamt\|\vm_t\|^2$. Collecting terms
  gives the claim.
\end{proof}

This is a pathwise upper bound on the next objective value. As a convex combination of the two endpoint bounds, it never falls below the smaller of them, and it does not identify the cosine gate as the minimizer of that bound. The result is stated for one block, and the full-vector convergence analysis separately accounts for simultaneous block updates.

\subsection{Proof of \propref{prop:snr} and the finite-dimensional spread}
\label{app:snr}

In the stationary local model $\gt = \vmu + \vxi_t$ with $\vxi_t$ i.i.d.,
zero-mean, and with covariance $\mSigma$, the equilibrated buffer is
$\vm_t = \vmu/(1-\beta) + \sum_{j\ge0}\beta^j\vxi_{t-j}$. Independence and
zero mean give $\mathrm{Cov}(\gt,\vm_t) = \mSigma$ and
$\mathrm{Cov}(\vm_t) = \mSigma/(1-\beta^2)$, hence
\begin{equation}
  \label{eq:snr-moments}
  \E\inner{\gt}{\vm_t} = \frac{\|\vmu\|^2}{1-\beta} + \tr\mSigma,
  \quad
  \E\|\gt\|^2 = \|\vmu\|^2 + \tr\mSigma,
  \quad
  \E\|\vm_t\|^2 = \frac{\|\vmu\|^2}{(1-\beta)^2} + \frac{\tr\mSigma}{1-\beta^2}.
\end{equation}
For isotropic Gaussian noise in a sequence of dimensions $d \to \infty$ with
$\kappa = \|\vmu\|^2/(d\sigma^2)$ held fixed, Gaussian quadratic-form
concentration and concentration of $\vmu^\top\vxi_t/d$ imply that the inner
product and both squared norms, divided by $d$, converge in probability to
their normalized means. Taking the ratio and noting that, for isotropic noise,
$\kappa = \|\vmu\|^2/\tr\mSigma$,
\[
  s_\infty
  = \frac{\kappa/(1-\beta) + 1}
  {\sqrt{(\kappa+1)\left\{\kappa/(1-\beta)^2 + 1/(1-\beta^2)\right\}}}
  = \frac{\kappa+1-\beta}{\sqrt{(\kappa+1)\{\kappa + (1-\beta)/(1+\beta)\}}},
\]
which is \eqref{eq:snr}. Boundedness of the cosine upgrades convergence in
probability to convergence of the expectation. At $\kappa = 0$ this is
$(1-\beta)\sqrt{(1+\beta)/(1-\beta)} = \sqrt{1-\beta^2}$, giving
\eqref{eq:floor}, and as $\kappa\to\infty$ it tends to $1$. Writing $c=(1-\beta)/(1+\beta)$, differentiation gives
\[
  s_\infty'(\kappa)=\frac{\beta^2\kappa}{(1+\beta)[(\kappa+1)(\kappa+c)]^{3/2}},
\]
which is positive for $\kappa>0$. The same Gaussian variance estimates and the smoothness of the ratio near its nonzero limiting norms give the stated $\mathcal O_p(d^{-1/2})$ error. For zero-initialized memory at a fixed step
$t$, the corresponding limit at $\kappa=0$ is
$\gamma_t \to \tfrac12\{1 + \sqrt{(1-\beta^2)/(1-\beta^{2t})}\}$, which starts at $1$ and decreases to the value in \eqref{eq:floor}. This is a startup calculation for the frozen Gaussian model, not a prediction of the whole training transient.

\paragraph{Spread at zero signal.} For $\vmu=\vzero$, standardize $\gt$ and $\vm_t$ to $X, Y$ whose coordinate
pairs are i.i.d.\ centered normal with correlation
$\varrho = \sqrt{1-\beta^2}$. Applying the multivariate delta method to
$(d^{-1}\sum X_iY_i,\, d^{-1}\sum X_i^2,\, d^{-1}\sum Y_i^2)$ and the map
$(x,y,z)\mapsto x/\sqrt{yz}$, with Gaussian fourth moments, gives the asymptotic cosine variance
$(1-\varrho^2)^2/d$. Since $\gamt = (1+s_t)/2$,
$\mathrm{Var}(\gamt) = \beta^4/(4d) + o(d^{-1})$.

\paragraph{Finite-sample check.} For $\beta = 0.9$ and $8{,}000$ independent
draws per value of $d$, the simulated means in the table below approach the limiting value $0.71794$, and the simulated standard deviations follow the leading-order spread. A finite-dimensional mean can lie below that limit.

\begin{center}
  \begin{tabular}{rccc}
    \toprule
    $d$ & mean gate & gate s.d. & leading-order s.d.\ $\beta^2/(2\sqrt d)$ \\
    \midrule
    $16$    & $0.71100$ & $0.10446$ & $0.10125$ \\
    $128$   & $0.71672$ & $0.03588$ & $0.03580$ \\
    $1024$  & $0.71798$ & $0.01270$ & $0.01266$ \\
    \bottomrule
  \end{tabular}
\end{center}

Correlated coordinates, anisotropy, a non-stationary mean, and Adam's
gradient-dependent preconditioner can all invalidate the isotropic prediction.
We therefore do not identify $d$ with actual tensor sizes, and we do
not use the formula to predict AGAM-Adam gates.

\section{Proof and Consequences of the Stationarity Bound}
\label{app:altthm}

\begin{proof}[Proof of \thmref{thm:alt}]
  Write $\vF_t=\nabla f(\vtheta_t)$ and
  $\Delta=f(\vtheta_1)-f^\star$. The exact common representation in \eqref{eq:common} gives
  \[
    \ueff=\mH_t(\vF_t+\vw_t),\qquad
    \vw_t=(\mI-\mN_t)\vxi_t+\mN_t\ve_t.
  \]
  Since $\mN_t$ is block-scalar with coefficients in $[0,1]$, convexity of the
  squared norm within each block gives the pointwise inequality
  \begin{equation}
    \label{eq:residual-bound}
    \|\vw_t\|^2\le\|\vxi_t\|^2+\|\ve_t\|^2.
  \end{equation}
  No expectation is factored across the gate and the noise.

  Let $b=3h_+^2/(4h_-)$. Smoothness, the spectral bounds, and Young's
  inequality imply
  \begin{align}
    f(\vtheta_{t+1})-f(\vtheta_t)
    &\le-\eta h_-\|\vF_t\|^2+\eta h_+\|\vF_t\|\|\vw_t\|
    +L\eta^2h_+^2(\|\vF_t\|^2+\|\vw_t\|^2)\nonumber\\
    &\le-\eta(h_-/2-L\eta h_+^2)\|\vF_t\|^2
    +\eta\{h_+^2/(2h_-)+L\eta h_+^2\}\|\vw_t\|^2\nonumber\\
    &\le-\frac{\eta h_-}{4}\|\vF_t\|^2+\eta b\|\vw_t\|^2,
    \label{eq:pointwise-descent}
  \end{align}
  where the last line uses the first restriction in \eqref{eq:alt-step}.
  Also,
  \begin{equation}
    \label{eq:update-norm}
    \|\ueff\|^2\le2h_+^2(\|\vF_t\|^2+\|\vw_t\|^2).
  \end{equation}

  For $t\ge2$, the normalized stored state satisfies
  $\vz_t=\rho_t\vz_{t-1}+(1-\rho_t)\gt$ with deterministic
  $0\le\rho_t\le\beta$. For SGD, $\rho_t=\beta$, and for Adam it is given by
  \eqref{eq:adam-normalized}. Hence
  \[
    \ve_t=\rho_t(\ve_{t-1}+\vF_{t-1}-\vF_t)+(1-\rho_t)\vxi_t.
  \]
  The first term is $\mathcal F_{t-1}$-measurable, so conditional unbiasedness
  eliminates its cross term with $\vxi_t$. Using
  $\rho^2\|\vx+\vy\|^2\le\rho\|\vx\|^2+
  \rho^2\|\vy\|^2/(1-\rho)$ and
  $\|\vF_t-\vF_{t-1}\|\le L\eta\|\vu_{\mathrm{eff},t-1}\|$ gives
  \begin{equation}
    \label{eq:tracking-bound}
    \E\|\ve_t\|^2\le\beta\E\|\ve_{t-1}\|^2
    +\frac{\beta^2L^2\eta^2}{1-\beta}
    \E\|\vu_{\mathrm{eff},t-1}\|^2+\sigma_t^2.
  \end{equation}
  The noise coefficient $(1-\rho_t)^2$ has been bounded by one. The cross-term
  cancellation uses the fixed stored recurrence, not independence of the gate.
  Predictability of past state also holds for ordinary recursively gated
  optimizers, so it is not a property exclusive to state preservation.

  Define the finite-horizon sums
  \[
    S_T=\sum_{t=1}^T\E\|\vF_t\|^2,\quad
    E_T=\sum_{t=1}^T\E\|\ve_t\|^2,\quad
    W_T=\sum_{t=1}^T\E\|\vw_t\|^2,\quad
    V_T=\sum_{t=1}^T\sigma_t^2.
  \]
  Summing \eqref{eq:tracking-bound} and dropping nonnegative terminal terms
  gives
  \[
    E_T\le C_0+C\eta^2\sum_{t=1}^T\E\|\ueff\|^2
    +\frac{V_T}{1-\beta},\qquad
    C_0=\frac{\E\|\ve_1\|^2}{1-\beta},\quad
    C=\frac{\beta^2L^2}{(1-\beta)^2}.
  \]
  Combining Equations~\ref{eq:residual-bound} and~\ref{eq:update-norm}, and setting
  $a=2C\eta^2h_+^2$, yields
  \[
    (1-a)W_T\le C_0+aS_T+\left(1+\frac1{1-\beta}\right)V_T.
  \]
  The second step-size restriction implies
  $a\le1/(12\kappa_{\mH}^2)\le1/12$. Therefore
  \[
    W_T\le2C_0+2aS_T+2\left(1+\frac1{1-\beta}\right)V_T.
  \]
  Telescoping \eqref{eq:pointwise-descent} gives
  $S_T\le4\Delta/(\eta h_-)+3\kappa_{\mH}^2W_T$.
  Substituting the preceding bound and absorbing
  $6\kappa_{\mH}^2aS_T\le S_T/2$ proves \eqref{eq:stationarity}.
  All expectations are finite at finite horizons under the variance,
  smoothness, and spectral assumptions: the moment and parameter recurrences
  give finite second moments inductively.
\end{proof}

\begin{corollary}[Consequences]
  \label{cor:alt}
  Under the assumptions of \thmref{thm:alt}, exact gradients give an
  $\mathcal O(1/T)$ average squared-gradient bound and
  $\|\nabla f(\vtheta_t)\|\to0$. If $\bar\sigma_T^2\to0$, the average
  expected squared gradient also tends to zero. In particular,
  $\sigma_t^2\le\sigma^2/t$ gives an $\mathcal O(\log T/T)$ bound in optimizer iterations.
  If $\sum_t\sigma_t^2<\infty$, then
  $\|\nabla f(\vtheta_t)\|\to0$ almost surely. For a fixed batch with
  $\sigma_t^2\le\sigma^2/B$, the bound is instead
  $\mathcal O(1/T)+\mathcal O(\sigma^2/B)$.
\end{corollary}
\begin{proof}
  For exact gradients, the bound on $S_T$ is uniform in $T$, so the squared
  gradient norms are summable. The averaged claims follow by dividing the
  bound by $T$. With summable variances, the sum of the expected squared
  gradient norms is finite, and Tonelli's theorem then gives almost-sure
  summability. None of these statements asserts convergence of the parameters
  or convergence to a local minimum.
\end{proof}

Reducing variance by increasing the batch size changes the oracle cost.
If independent averaging gives variance at most $\sigma^2/B$ and all other
constants are uniform in $B$, choosing $B=T$ gives an
$\mathcal O(1/T)$ bound with $N=T^2$ individual gradient evaluations,
equivalently $\mathcal O(N^{-1/2})$. This is not a fixed-batch
$\mathcal O(T^{-1/2})$ guarantee.

\begin{corollary}[Deterministic PL convergence]
  \label{cor:pl}
  Suppose additionally that
  $\|\nabla f(\vx)\|^2\ge2\mu(f(\vx)-f^\star)$ for all $\vx$ and some $\mu>0$.
  Under the step-size restriction in \eqref{eq:alt-step} and exact gradients, define
  \[
    \Phi_t=f(\vtheta_t)-f^\star+\omega\|\ve_t\|^2,\qquad
    \omega=\frac{3\eta h_+^2}{2h_-(1-\beta)}.
  \]
  Then $\Phi_{t+1}\le(1-\chi)\Phi_t$, where
  $\chi=\min\{\eta h_-\mu/4,(1-\beta)/4\}$.
\end{corollary}
\begin{proof}
  Here $\vw_t=\mN_t\ve_t$, so $\|\vw_t\|\le\|\ve_t\|$.
  Equations~\ref{eq:tracking-bound} and~\ref{eq:update-norm} imply
  \[
    \|\ve_{t+1}\|^2\le(\beta+d_0)\|\ve_t\|^2+d_0\|\vF_t\|^2,
    \qquad d_0=\frac{2\beta^2L^2\eta^2h_+^2}{1-\beta}.
  \]
  The step-size bound gives
  $d_0\le(1-\beta)/(12\kappa_{\mH}^2)$. With
  $b=3h_+^2/(4h_-)$ and $\omega=2\eta b/(1-\beta)$, it follows that
  $\omega d_0\le\eta h_-/8$ and
  $\eta b-\omega(1-\beta-d_0)\le-\eta b/2$.
  Adding the tracking inequality times $\omega$ to
  \eqref{eq:pointwise-descent} gives
  \[
    \Phi_{t+1}\le\Phi_t-\frac{\eta h_-}{8}\|\vF_t\|^2
    -\frac{\eta b}{2}\|\ve_t\|^2.
  \]
  The PL inequality and $\eta b/(2\omega)=(1-\beta)/4$ prove the claim.
\end{proof}
The PL assumption is additional structure. The result establishes linear
convergence under that assumption, not accelerated complexity for general
deep-network training.

\subsection{Weight decay}
\label{app:wd}

Coupled SGD decay on a fixed coordinate selector
$\mJ=\mJ^\top=\mJ^2$ supplies the oracle
$\gt+\lambda\mJ\vtheta_t$, with $\lambda\ge0$. Applying
\thmref{thm:alt} to
$f_\lambda(\vx)=f(\vx)+\lambda\|\mJ\vx\|^2/2$ gives a stationarity
bound for this regularized objective, whose smoothness constant is at most
$L+\lambda$. The descent certificate then concerns the consumed gradient
of the regularized mini-batch loss.

Decoupled AdamW decay applies
$\vtheta_{t+1}=\vtheta_t-\eta\{\ueff+\lambda\mJ\vtheta_t\}$.
Let $\vdelta_t=\lambda\mJ\vtheta_t$ and
$D_T=\sum_{t=1}^T\E\|\mH_t^{-1}\vdelta_t\|^2$.
Under the stricter restriction
\[
  0<\eta\le\min\left\{
    \frac{h_-}{4Lh_+^2},\;
    \frac{(1-\beta)h_-}{\sqrt{48}\,\beta Lh_+^2}
  \right\},
\]
the same argument gives
\begin{equation}
  \label{eq:weight-decay-bound}
  \begin{aligned}
    \frac1T\sum_{t=1}^T\E\|\nabla f(\vtheta_t)\|^2
    \le{}&\frac{8\Delta}{\eta h_-T}
    +\frac{24\kappa_{\mH}^2\E\|\ve_1\|^2}{(1-\beta)T}\\
    &+24\kappa_{\mH}^2\left[
    \left(1+\frac1{1-\beta}\right)\bar\sigma_T^2+\frac{D_T}{T}\right].
  \end{aligned}
\end{equation}
To verify the constants, replace $\vw_t$ by
$\vw_t+\mH_t^{-1}\vdelta_t$ and let $W_T$ denote the sum of its expected squared norms.
Then $W_T\le2E_T+2V_T+2D_T$, while the tracking bound uses the actual
parameter displacement. With the same $C_0,C,a$ as in the proof above,
\[
  (1-2a)W_T\le2C_0+2aS_T
  +2\left(1+\frac1{1-\beta}\right)V_T+2D_T.
\]
Now $a\le1/(24\kappa_{\mH}^2)$, so using $(1-2a)^{-1}\le2$ and
absorbing $12\kappa_{\mH}^2aS_T\le S_T/2$ proves
\eqref{eq:weight-decay-bound}.

If $\|\mJ\vtheta_t\|\le R$ almost surely, then
$D_T/T\le\lambda^2R^2/h_-^2$. This is a neighborhood bound for the
unregularized $f$, with decay treated as a perturbation. A changing diagonal
preconditioner generally prevents identifying decoupled decay with one
fixed Euclidean $L_2$-regularized objective.

\section{Frozen-Gate Noise--Lag Tradeoff}
\label{app:noiselag}

To separate smoothing from lag, consider a local model $\gt=\vmu_t+\vxi_t$ with independent zero-mean noise of covariance $\mSigma$ satisfying $\tr\mSigma>0$, and fix $0<\beta<1$. Freeze the gate at a constant
$\gamma\in[0,1]$ and let the local mean drift linearly,
$\vmu_{t-j} = \vmu_t - j\va$, with
$\ueff = \gt + \gamma\sum_{j\ge1}\beta^j\vg_{t-j}$ and
$k(\gamma) = 1 + \beta\gamma/(1-\beta)$. Writing $S = \tr\mSigma$, the
scale-calibrated direction $\ueff/k(\gamma)$ has bias
$-\gamma\beta\va/\{k(\gamma)(1-\beta)^2\}$ and covariance
$\{1+\gamma^2\beta^2/(1-\beta^2)\}\mSigma/k(\gamma)^2$, so
\begin{equation}
  \label{eq:mse}
  \E\left\|\frac{\ueff}{k(\gamma)} - \vmu_t\right\|^2
  =
  \frac{S + \gamma^2\left\{\dfrac{\beta^2S}{1-\beta^2}
  + \dfrac{\beta^2\|\va\|^2}{(1-\beta)^4}\right\}}
  {\left\{1+\beta\gamma/(1-\beta)\right\}^2}.
\end{equation}
Differentiating with $b_0 = \beta/(1-\beta)$ and
$C_1 = \beta^2S/(1-\beta^2) + \beta^2\|\va\|^2/(1-\beta)^4$ gives the derivative
$2(C_1\gamma - b_0S)/(1+b_0\gamma)^3$, so the MSE-optimal fixed gate is
\[
  \gamma^\star = \min\left\{1,\;
  \frac{(1+\beta)/\beta}{1+(1+\beta)\|\va\|^2/\{(1-\beta)^3S\}}\right\}.
\]
This calculation has two regimes. With a \emph{stationary} mean ($\va = \vzero$), the unconstrained
optimum is $(1+\beta)/\beta > 1$, so $\gamma^\star = 1$: ordinary momentum is
best within this family, the MSE decreases throughout $\gamma\in[0,1]$, and the
squared SNR $k(\gamma)^2\|\vmu\|^2/[\{1+\gamma^2\beta^2/(1-\beta^2)\}S]$
is nondecreasing on $[0,1]$ (strictly increasing when $\|\vmu\|>0$). \emph{Attenuation therefore has no universal
stationary-noise SNR advantage.} With sufficient drift, an interior gate
minimizes MSE by trading smoothing for reduced lag. This motivates adaptive
mixing under non-stationarity. The calculation does not assert that the cosine rule equals
the MSE-optimal gate, and it requires a frozen gate, so it does not factor
expectations through the implemented random gate.

\section{Gate-Induced Bias Under Bounded Noise}
\label{app:bias}

The following example shows that an unbiased gradient oracle need not make the
AGAM update unbiased, even at a stationary mean. It rules out treating the gated update as an unbiased gradient estimate. The proof of \thmref{thm:alt} retains the gate--noise dependence explicitly.

Consider a frozen one-dimensional oracle at a population stationary point,
$g_t = \xi_t$, where the $\xi_t$ are independent, equal to $1$ with probability $0.9$ and to $-9$ with
probability $0.1$, and hence bounded with mean zero. For $\beta = 0.9$ the
stationary heavy-ball state $m_{t-1} = \sum_{j\ge0}\beta^j\xi_{t-1-j}$ has mean
zero, lies in $[-90,10]$, and is independent of $g_t$. In one dimension, away
from a zero probe, the ideal gate is $1$ when $g_t$ and $g_t + \beta m_{t-1}$
share a sign and $0$ otherwise. For $g_t = -9$ it is $1$ almost surely, and for
$g_t = 1$ it is $1$ when $m_{t-1} > -1/\beta$, $1/2$ at the zero probe $m_{t-1} = -1/\beta$, and $0$ below. Hence
\[
  \E[u_{\mathrm{eff},t}]
  = 0.9\beta\,\E\bigl[m_{t-1}\mathbf{1}\{m_{t-1} > -1/\beta\}\bigr]
  + 0.45\beta\,\E\bigl[m_{t-1}\mathbf{1}\{m_{t-1} = -1/\beta\}\bigr] > 0,
\]
because two consecutive negative samples place the state below
$-1/\beta$ with positive probability. This is a frozen-oracle bias example, not
a nonconvergence counterexample on a changing objective: it does not prove that
every noisy AGAM trajectory has a nonzero limiting error.

\section{Alignment Geometry}
\label{app:geometry}

Let $\mP=\mathbf D_t^{-1}\succ0$ and $\vm=\hat\vm_t$. The default
update cosine and the metric cosine have numerators
$\gt^\top\mP\vm$ and $(\mP^{1/2}\gt)^\top(\mP^{1/2}\vm)$, respectively,
which are identical. Their denominators can differ, so the two cosines can still produce
different gates.

The raw-moment cosine and the cosine after applying $\mP$ to both vectors
need not detect the sign of the descent score of the applied base
direction. For $\gt=(1,1)$, $\vm=(2,-1)$, and
$\mP=\operatorname{diag}(0.1,1)$,
the raw-moment numerator is $\gt^\top\vm=1$, but the actual score is $\gt^\top\mP\vm=-0.8$.
For $\gt=(1,1)$, $\vm=(-3,1)$, and
$\mP=\operatorname{diag}(1,2)$, the actual score is
$\gt^\top\mP\vm=-1$, whereas the numerator after preconditioning both
vectors is $\gt^\top\mP^2\vm=1$.
These examples concern gradient-driven directions. Adding weight decay
introduces a separate directional-derivative term.

\section{Verification of the Derivations}
\label{app:verification}

The accompanying numerical and symbolic checks supplement the written proofs. In direct runs of the optimizer with explicit paper configurations, float64 arithmetic, and a fixed seed, across
three momentum values, three parameter tensors, and $32$ steps, the largest
discrepancy between an actual parameter update and the derived mixture of
\propref{prop:unified} was below $1.8\times10^{-14}$. These cases include
startup, zero gradients, and gradients below the alignment norm floor. Symbolic
checks confirm the sharp threshold of \lemref{lem:descent}, the MSE derivative
of \eqref{eq:mse}, and the delta-method variance of \appref{app:snr}.
Additional numerical checks cover $100{,}000$ random AGAM-SGD geometric configurations and the descent, tracking, and PL inequalities along two $400$-step quadratic trajectories. For Lion, $288$ tensor-steps check the state recurrence and the pre-sign QHM identity, whose maximum discrepancy is below $3.4\times10^{-16}$, and $100{,}000$ random mixtures also check the signed-agreement inequality. Further symbolic checks cover the derivative of $s_\infty(\kappa)$ and Adam's exact normalized-mixture coefficient. These checks would expose algebraic and implementation mismatches, but they
do not replace the written proofs, establish training performance, or validate
the Gaussian assumptions for the recorded telemetry.

\section{Implementation}
\label{app:implementation}

\begin{algorithm}[ht]
  \caption{AGAM in PyTorch. Differences from the base optimizers are in \textcolor{agamadded}{\textbf{blue}}. The gate never writes to the momentum buffer.}
  \label{alg:agam_pytorch}
\begin{lstlisting}[style=agampy]
# AGAM-SGD  (base: heavy-ball momentum SGD)
# g: grad; m: momentum; cos(.,.): cosine similarity
m.mul_(beta).add_(g)                       # SGDM buffer, unchanged
`gate = (1 + cos(g, m)) / 2                 # alignment gate`
p.add_(m`.lerp(g, 1 - gate)`, alpha=-lr)

# AGAM-Adam  (base: Adam)
# m, v: 1st and 2nd moments; bc_i = (1 - beta_i**t)
# denom = sqrt(v / bc_2) + eps
m.lerp_(g, 1 - beta_1)                       # Adam buffer, unchanged
u = m / (bc_1 * denom)                        # Adam's direction
`gate = (1 + cos(g, u)) / 2                   # alignment gate`
`nu   = gate * bc_1 / (1 - gate * beta_1**t)    # normalized gate`
p.add_(u `* nu + (1 - nu) * g / denom`, alpha=-lr)

# AGAM-Lion  (base: Lion)
u = m.lerp(g, 1 - beta_1).sign()              # Lion's direction
`gate = (1 + cos(g, u)) / 2                    # alignment gate`
p.add_(m.lerp(g, 1 - `gate *` beta_1).sign(), alpha=-lr)
m.lerp_(g, 1 - beta_2)                        # Lion buffer, unchanged
\end{lstlisting}
\end{algorithm}

All three variants compute one inner product and two norms per tensor per step and keep no state beyond the base optimizer's. In every variant, the norms in the cosine are clamped at $10^{-8}$, and a zero gradient falls back to the base coefficient, as does a zero proposed update in AGAM-Lion (\appref{app:representations}). Apart from the ablations of \appref{app:ablations}, all experiments use the gate of Equation~\ref{eq:gate}, the transient (non-persistent) update, and alignment with the proposed update. For AGAM-AdamW, the first moment is normalized by the realized mass of Equation~\ref{eq:agam_adam_m}. TAM and AM use the published defaults: a smoothing rate of $0.9$ and a gradient floor of $10^{-8}$ for TAM and AdaTAMW, and a proximal weight of $\lambda = 0.1$ for AM and a momentum cap of $\beta_{\max}=0.9$ for AM-MSGD and $\beta_{1,\max}=0.89$ for AM-AdamW.

\paragraph{Overhead.} We timed complete training runs of AGAM and of its base optimizer on the same NVIDIA A10G GPU. ResNet-50 on CIFAR-100 for $200$ epochs takes $7{,}915$\,s with AGAM-SGD against $7{,}837$\,s with SGDM ($+1.0\%$), and LoRA fine-tuning of Qwen2.5-3B on GSM8K takes $4{,}069$\,s with AGAM-AdamW against $4{,}028$\,s with AdamW ($+1.0\%$). MAE pre-training shows no measurable difference. The AGAM-SGD timing uses an optimized implementation that evaluates the gates of all tensors with batched multi-tensor operations rather than a per-tensor loop, and yields the same update up to floating-point rounding.

\clearpage
\section{Experimental Details}
\label{app:experimental-details}

\Tabref{tab:hyperparams} summarizes the grids, coefficients, and seeds, and the paragraphs below give the full recipes.

\begin{table}[H]
  \caption{Training recipes and hyperparameter grids. Every configuration is run with seeds 42, 1337, and 2026. AGAM variants use exactly their base optimizer's grid and coefficients, and TAM and AM use the same grid as their base optimizer except where noted, with their method-specific hyperparameters at the defaults of \appref{app:implementation}.}
  \label{tab:hyperparams}
  \begin{center}
    \small
    \setlength{\tabcolsep}{3pt}
    \begin{tabular}{@{}>{\raggedright}p{1.7cm}>{\raggedright}p{1.85cm}>{\raggedright}p{1.85cm}>{\raggedright}p{2.7cm}>{\raggedright}p{1.85cm}>{\raggedright\arraybackslash}p{2.7cm}@{}}
      \toprule
      & \textbf{CIFAR-10} & \textbf{CIFAR-100} & \textbf{MAE (Tiny-ImageNet)} & \textbf{SmolLM2 (WikiText-2)} & \textbf{Qwen2.5 (GSM8K)} \tabularnewline
      \midrule
      Model & ResNet-18 (GN) & ResNet-50 (GN) & ViT-Tiny MAE, patch 8 & SmolLM2-135M, full & Qwen2.5-3B, LoRA $r{=}32$ \tabularnewline
      Base optimizer & SGDM & SGDM & AdamW; Lion & AdamW & AdamW; Lion \tabularnewline
      Momentum & $\beta=0.9$ & $\beta=0.9$ & AdamW $(0.9, 0.95)$; Lion $(0.9, 0.99)$ & $(0.9, 0.999)$ & AdamW $(0.9, 0.999)$; Lion $(0.9, 0.99)$ \tabularnewline
      Learning rate & $0.025\cdot2^{i}$, $i=0,\dots,5$ & $0.025\cdot2^{i}$, $i=0,\dots,5$ & base LR $\times B/256$; AdamW \{1.5e-4, 1e-3, 1.5e-3, 2e-3\}; Lion \{5e-5, 1e-4, 1.5e-4, 2e-4\} & \{0.3, 1, 3\} $\times$ 5e-5 & AdamW family \{5e-5, 1e-4, 2e-4, 8e-4\}; AdaTAMW \{1e-5, 4e-5, 5e-5, 1e-4\}; Lion \{1e-5, 1e-4, 1.5e-4\} \tabularnewline
      Batch size & $64\cdot2^{j}$, $j=0,\dots,6$ & $128\cdot2^{j}$, $j=0,\dots,5$ & 1024 & 32 blocks & 32 examples \tabularnewline
      Weight decay & 5e-4 (coupled) & 5e-4 (coupled) & AdamW \{1e-3, 0.05, 0.15\}; Lion \{0.15, 0.3, 0.5\} & 0 & AdamW family \{0, 0.1\}; Lion \{0, 0.1, 0.5\} \tabularnewline
      Schedule & 5-epoch warmup, cosine to $10^{-6}$ & 5-epoch warmup, cosine to $10^{-6}$ & 15-epoch warmup, cosine & constant; $10\%$ warmup, cosine to 0 & $5\%$ warmup, cosine to $10\%$ of peak \tabularnewline
      Budget & 200 epochs & 200 epochs & 300 epochs & 5 epochs (780 steps) & 3 epochs (633 steps) \tabularnewline
      Selection & final; best validation & final; best validation & probe accuracy (LR, WD) & validation loss & validation loss \tabularnewline
      \bottomrule
    \end{tabular}
  \end{center}
\end{table}

\paragraph{Image classification.} Both networks are torchvision ResNets \citep{he2016resnet} trained from scratch and adapted to $32\times32$ inputs: the $7\times7$, stride-2 stem is replaced by a $3\times3$, stride-1 convolution with padding 1 and Kaiming-normal initialization, the initial max-pooling layer is removed, every BatchNorm layer is replaced by GroupNorm \citep{wu2018groupnorm} with $\min(32, C/4)$ groups for $C$ channels, and the classifier outputs 10 or 100 classes. Training images are randomly cropped to $32\times32$ after four-pixel reflective padding, flipped horizontally with probability $0.5$, augmented with RandAugment \citep{cubuk2020randaugment} (two operations, magnitude 9), normalized per dataset, and randomly erased \citep{zhong2020erasing} with probability $0.1$, area scale $[0.02, 0.33]$, and aspect ratio $[0.3, 3.3]$. We train for 200 epochs with label smoothing $0$ on CIFAR-10 and $0.1$ on CIFAR-100. The learning rate warms up linearly over five epochs from $1\%$ of its nominal value and then follows a per-step cosine decay to $10^{-6}$. Weight decay $5\times10^{-4}$ is applied as coupled $L_2$ regularization and excludes biases and one-dimensional normalization parameters. Batches larger than 512 are formed by gradient accumulation over micro-batches of at most 512. We use two protocols. \emph{Final:} train on all 50{,}000 training images and report the test accuracy after the last epoch on the official 10{,}000-image test set. \emph{Validation-selected:} split the training set once into a stratified $85\%/15\%$ partition (42{,}500 training and 7{,}500 validation images, i.e., 750 per class on CIFAR-10 and 75 on CIFAR-100), evaluate validation accuracy after every epoch, and report the test accuracy of the checkpoint with the highest validation accuracy. The epochs-to-target diagnostic (Figures~\ref{fig:speedup} and~\ref{fig:speedup-alt}) records the first epoch at which validation accuracy reaches $90\%$ on CIFAR-10 or $70\%$ on CIFAR-100.

\paragraph{MAE pre-training.} We pre-train an MAE \citep{he2022mae} with a ViT-Tiny encoder \citep{dosovitskiy2021vit} and a 4-block decoder on Tiny-ImageNet \citep{le2015tiny} at $64\times64$ resolution, with patch size 8, $75\%$ masking, random resized crops, and horizontal flips. Training lasts 300 epochs at batch size 1024 (micro-batches of 256 with gradient accumulation), with a 15-epoch linear warmup followed by cosine decay, BF16 autocast, and TF32. The peak learning rate is the base learning rate times $B/256$. The AdamW family uses $(\beta_1,\beta_2)=(0.9,0.95)$ and sweeps base learning rates $\{1.5\times10^{-4}, 10^{-3}, 1.5\times10^{-3}, 2\times10^{-3}\}$ and weight decays $\{10^{-3}, 0.05, 0.15\}$. The Lion family uses $(\beta_1,\beta_2)=(0.9,0.99)$ and sweeps base learning rates $\{5\times10^{-5}, 10^{-4}, 1.5\times10^{-4}, 2\times10^{-4}\}$ and weight decays $\{0.15, 0.3, 0.5\}$. We split the 100{,}000 training images once into a stratified development-training set of 90{,}000 images and a development-validation set of 10{,}000 images (50 per class). Every configuration is pre-trained on the development-training set for the full 300 epochs without early stopping, and each optimizer's learning rate and weight decay are selected by the linear-probe accuracy of the epoch-300 encoder on the development-validation set.

\paragraph{Linear probe.} The encoder is frozen and the unmasked class-token features are extracted once, from images resized deterministically to $64\times64$ with bicubic interpolation and ImageNet normalization, without augmentation. The head is a non-affine BatchNorm (${\epsilon=10^{-6}}$) followed by a linear layer initialized from a truncated normal with standard deviation $0.01$ and zero bias. It is trained on the development-training set with LARS \citep{you2017lars} (momentum 0.9, no weight decay, trust coefficient $0.001$) at batch size 4096 and base learning rate $0.1$ (peak $0.1\times4096/256=1.6$) for 90 epochs, with a 10-epoch linear warmup and cosine decay to zero, and evaluated on the development-validation set. The same probe also monitors every 50th pre-training epoch.

\paragraph{MAE fine-tuning.} The selected epoch-300 encoder of each optimizer is fine-tuned end to end with one fixed recipe on all 100{,}000 training images and evaluated on the official 10{,}000-image validation set after epoch 100 (top-1 and top-5). The recipe uses AdamW with $(\beta_1,\beta_2)=(0.9,0.999)$, base learning rate $5\times10^{-4}$ (peak $2\times10^{-3}$ at effective batch size 1024, micro-batches of 256 with 4 accumulation steps), a 5-epoch linear warmup followed by cosine decay to $10^{-6}$, weight decay $0.05$, layer-wise learning-rate decay $0.65$, drop path $0.1$, Mixup $0.8$, CutMix $1.0$, label smoothing $0.1$, global average pooling over the patch tokens, BF16 autocast, and TF32.

\paragraph{SmolLM2 fine-tuning.} We fine-tune all 134{,}515{,}008 parameters of the pre-trained \texttt{HuggingFaceTB/SmolLM2-135M} \citep{allal2025smollm2} on the official splits of WikiText-2 (\texttt{wikitext-2-raw-v1}) \citep{merity2017pointer}. Each non-empty document is tokenized without added special tokens and followed by the EOS token, and the resulting stream is cut into non-overlapping 512-token blocks, giving 5{,}013 training blocks (4{,}992 used per epoch, since the incomplete effective batch is dropped), 523 validation blocks, and 595 test blocks. Each block contributes 511 next-token targets, about $2.55$M per epoch. Training lasts 5 epochs at an effective batch size of 32 blocks (micro-batch 8, 4 accumulation steps), i.e., 156 updates per epoch and 780 in total, with FP32 parameters and optimizer states, BF16 autocast, TF32, PyTorch SDPA, global gradient-norm clipping at $1.0$, no weight decay, and $(\beta_1,\beta_2)=(0.9,0.999)$. The learning rate is swept over multipliers $\{0.3, 1, 3\}$ of the base learning rate $5\times10^{-5}$, under both a constant learning rate and a $10\%$ linear warmup (78 updates) followed by cosine decay to zero. Validation loss is measured before fine-tuning and after every epoch, and the checkpoint with the lowest validation loss is restored and evaluated once on the test split. Since perplexity is the exponential of the loss, this is equivalent to selecting by validation perplexity.

\paragraph{Qwen2.5-3B on GSM8K.} We fine-tune the pre-trained base (not instruction-tuned) \texttt{Qwen/Qwen2.5-3B} \citep{qwen2025qwen25} on GSM8K \citep{cobbe2021gsm8k} with LoRA \citep{hu2022lora} of rank 32, scaling $\alpha=64$, and no dropout, applied to the attention projections (\texttt{q\_proj}, \texttt{k\_proj}, \texttt{v\_proj}, \texttt{o\_proj}) and the MLP projections (\texttt{gate\_proj}, \texttt{up\_proj}, \texttt{down\_proj}), for $59{,}867{,}136$ trainable adapter parameters. The base weights, embeddings, and biases stay frozen. The official 7{,}473 training examples are split once, by a question hash with seed 20260918 shared across optimizers and seeds, into 6{,}726 training and 747 validation examples, and all 1{,}319 official test examples are held out. Training lasts 3 epochs (633 updates) at an effective batch size of 32 examples (micro-batch 2, normally 16 accumulation steps, with final partial batches kept), on variable-length sequences of at most 1{,}024 tokens with dynamic padding and neither packing nor truncation. The objective is teacher-forced, token-level cross-entropy on the response tokens including EOS, normalized over response tokens across accumulated micro-batches, and prompt and padding tokens are excluded. Each run processes 3{,}762{,}045 non-padding input tokens over the three epochs, 2{,}481{,}381 of them supervised. The schedule is a $5\%$ linear warmup (32 updates) followed by cosine decay to $10\%$ of the peak learning rate, with global gradient-norm clipping at $1.0$ after accumulation. Frozen base weights and the forward pass use BF16, while adapter parameters and optimizer states use FP32, without quantization. Each run uses one NVIDIA A10G GPU. The checkpoint with the lowest validation response cross-entropy is evaluated on the test set with one greedy completion per question, without in-context examples, sampling, voting, or a verifier, allowing 512 new tokens and stopping at EOS or at a subsequent \texttt{Question:} delimiter. Exact match compares the normalized number after \texttt{\#\#\#\#} with the reference answer, and the reasoning itself need not match. The same recipe with Qwen2.5-7B gives the results in \tabref{tab:gsm8k_qwen7b}.

\section{Additional Results}
\label{app:additional}

\begin{figure}[ht]
  \begin{center}
    \includegraphics[width=\textwidth]{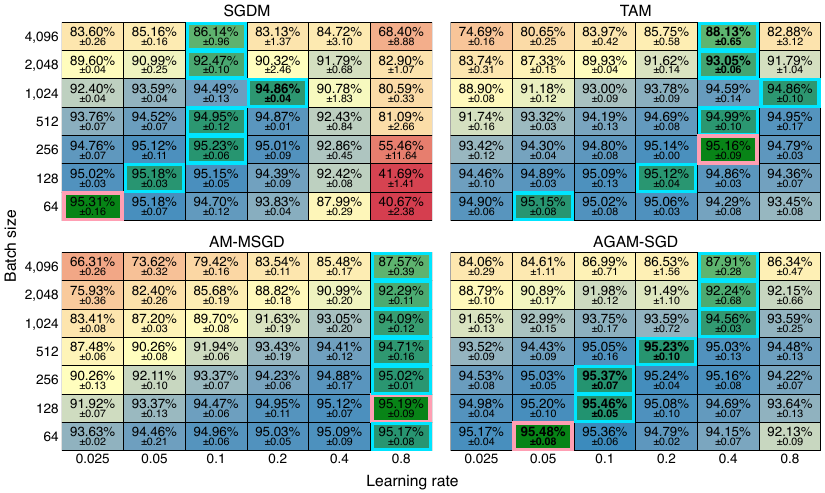}
  \end{center}
  \caption{Validation-selected test accuracy (\%) on ResNet-18/CIFAR-10 over the full
    grid (mean $\pm$ s.e.\ over three seeds). AGAM attains the best cell overall,
    $95.48\%$ at $\eta = 0.05$, $B = 64$. The clearest structure is the
    $\eta = 0.8$ column: SGDM degrades sharply there at every batch size
    (to $40.67\%$ at $B = 64$ and $41.69\%$ at $B = 128$), while AGAM stays
    between $92.13\%$ and $94.48\%$ up to $B = 2048$. TAM and AM are stable in that column but each
    pays for it elsewhere, TAM at small $\eta$ and AM across the whole low-$\eta$
  region.}
  \label{fig:c10-heatmap}
\end{figure}

\begin{figure}[ht]
  \begin{center}
    \includegraphics[width=\textwidth]{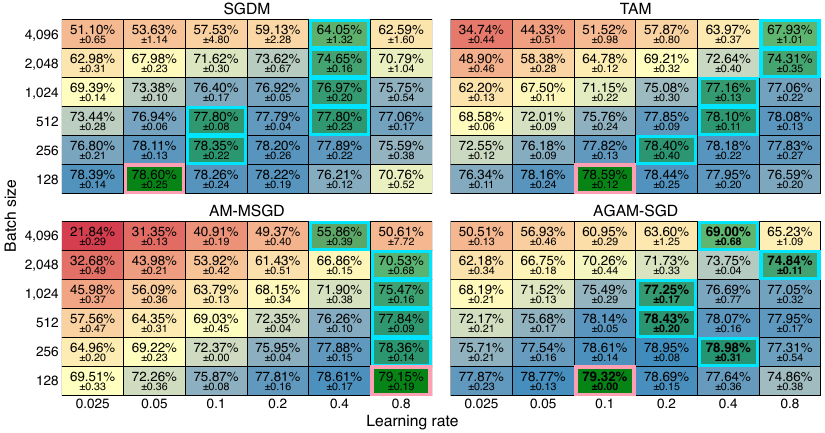}
  \end{center}
  \caption{Validation-selected test accuracy (\%) on ResNet-50/CIFAR-100 over the full
    grid (mean $\pm$ s.e.\ over three seeds). AGAM attains the best cell overall ($79.32\%$ at $\eta=0.1$, $B=128$) and
    the best cell in every batch-size row. At $B=4096$ its best reaches $69.00\%$,
  against $64.05\%$ for SGDM, $67.93\%$ for TAM, and $55.86\%$ for AM.}
  \label{fig:c100-heatmap-val}
\end{figure}

\begin{figure}[ht]
  \begin{center}
    \includegraphics[width=\textwidth]{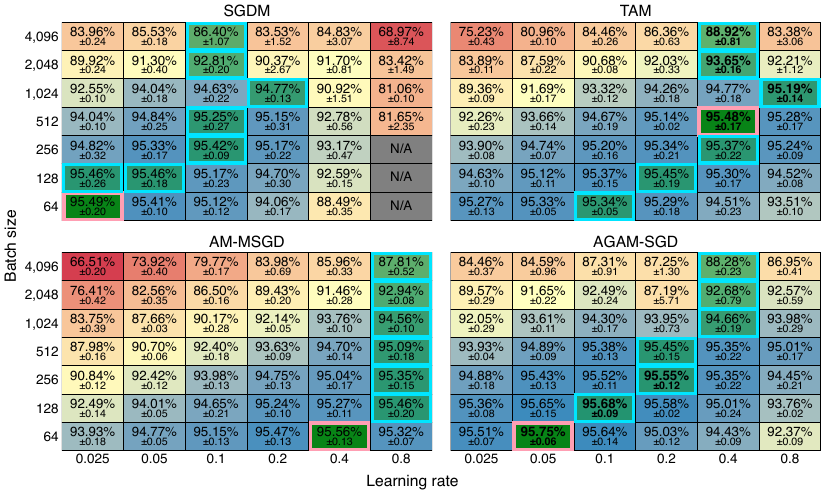}
  \end{center}
  \caption{Final-epoch test accuracy (\%) on ResNet-18/CIFAR-10 over the full grid (mean $\pm$ s.e.\ over three seeds). The CIFAR-100 counterpart is \figref{fig:heatmap}. Cells marked N/A indicate optimizer divergence. The conclusions of \secref{sec:classification} do not depend on the selection rule. The best final-epoch cells are $95.75\%$ (CIFAR-10) and $79.41\%$ (CIFAR-100) for AGAM, against $95.49\%$ and $78.82\%$ for the base optimizer SGDM.}
  \label{fig:raw-heatmaps}
\end{figure}

\begin{figure}[ht]
  \begin{center}
    \begin{subfigure}{0.43\textwidth}
      \includegraphics[width=\linewidth]{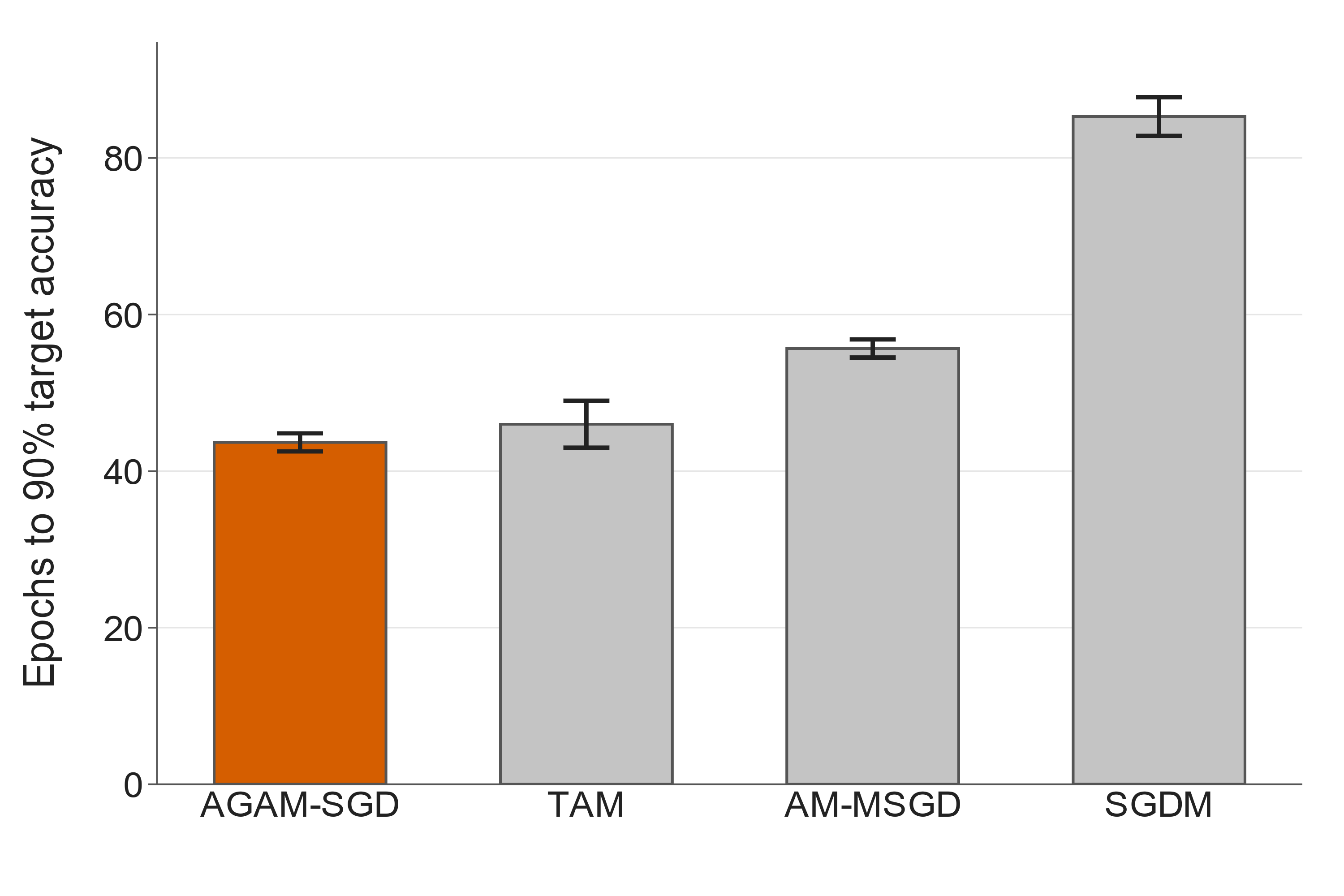}
      \caption{ResNet-18/CIFAR-10, target $90\%$.}
      \label{fig:speedup-alt-a}
    \end{subfigure}\hspace{0.04\textwidth}
    \begin{subfigure}{0.43\textwidth}
      \includegraphics[width=\linewidth]{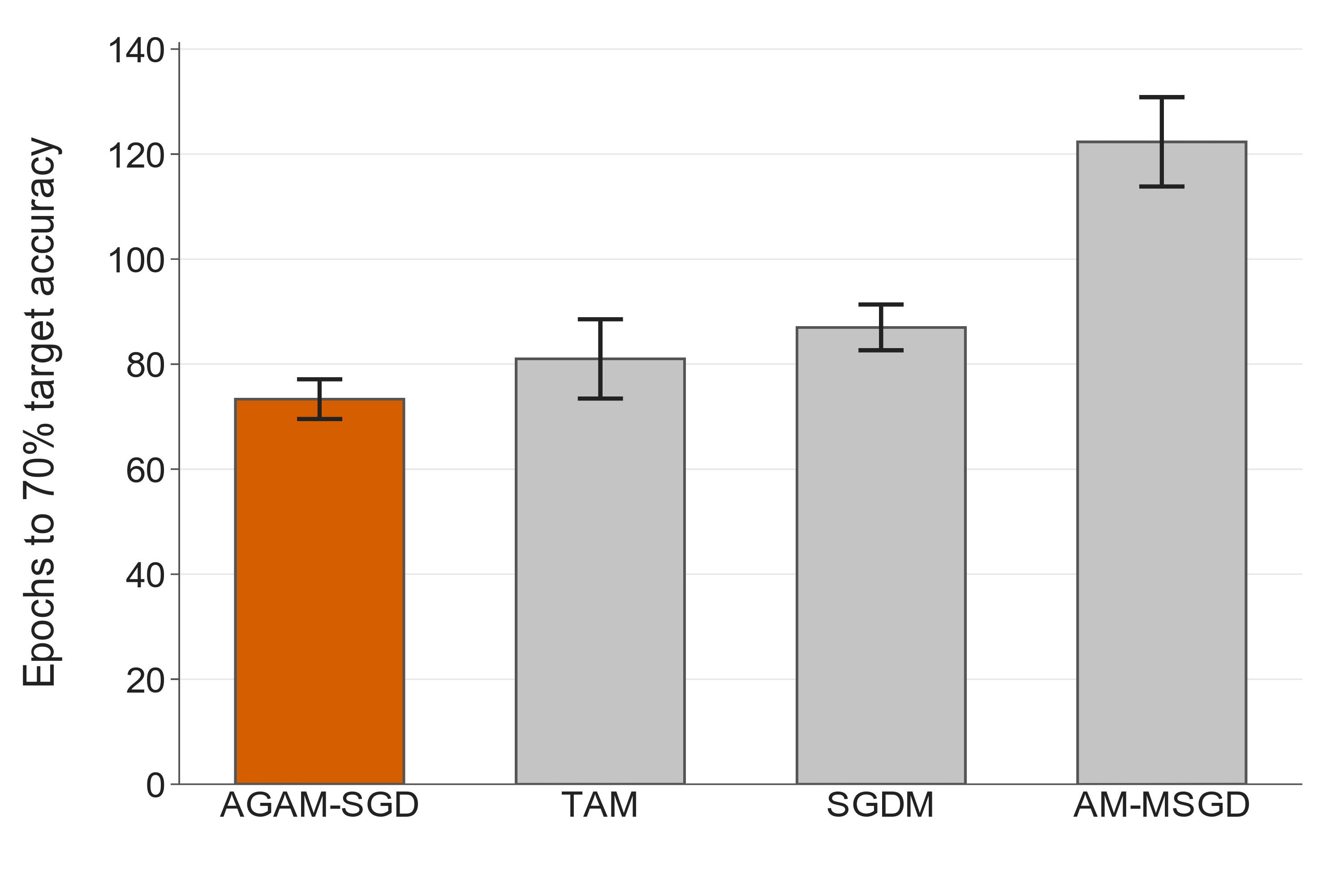}
      \caption{ResNet-50/CIFAR-100, target $70\%$.}
      \label{fig:speedup-alt-b}
    \end{subfigure}
  \end{center}
  \caption{Epochs until the validation accuracy first reaches a fixed target at $\eta = 0.05$, $B = 128$ (mean $\pm$ s.d.\ over three seeds). AGAM-SGD needs $43.7$ epochs on CIFAR-10, against $46.0$ for TAM, $55.7$ for AM, and $85.3$ for SGDM. On CIFAR-100, AGAM-SGD needs $73.3$ epochs, against $81.0$, $122.3$, and $87.0$, respectively.}
  \label{fig:speedup-alt}
\end{figure}

Figures~\ref{fig:c10-heatmap}--\ref{fig:raw-heatmaps} complete \figref{fig:heatmap}, and Figures~\ref{fig:speedup} and~\ref{fig:speedup-alt} give the epochs-to-target counts discussed in \secref{sec:classification}. \tabref{tab:gsm8k_qwen7b} extends the GSM8K benchmark to Qwen2.5-7B.

\clearpage

\paragraph{Qwen2.5-7B on GSM8K.} To test whether AGAM's gains persist at a larger model scale, we repeat the GSM8K benchmark of \tabref{tab:gsm8k_qwen} with \texttt{Qwen/Qwen2.5-7B} \citep{qwen2025qwen25}, keeping every other part of the recipe in \appref{app:experimental-details} unchanged. For AdamW, AM-AdamW, and AGAM-AdamW, we sweep learning rates from $10^{-5}$ to $2\times10^{-4}$ and weight decays between $0$ and $0.5$. AdaTAMW uses its own lower learning rates, from $2\times10^{-6}$ to $10^{-4}$. Each optimizer is reported at the configuration with the lowest validation loss averaged over three seeds, the same criterion that selects each run's checkpoint. AGAM-AdamW attains the lowest validation loss of all four optimizers and improves exact match over AdamW by $0.61$ points (\tabref{tab:gsm8k_qwen7b}). AM-AdamW reaches a higher exact match, but its $0.33$-point lead over AGAM-AdamW is within the seed variation. AdamW, AM-AdamW, and AGAM-AdamW all select the same configuration ($\eta=10^{-4}$, $\lambda=0.1$), so AGAM's improvement over AdamW is obtained at the base optimizer's own hyperparameters. Holding AGAM-AdamW's gate fixed at the best of the four values of \appref{app:agam-control} in the same configuration raises its validation loss from $0.11538$ to $0.11589$ and lowers exact match by $0.71$ points, to below AdamW (\appref{app:agam-control}).

\begin{table}[ht]
  \centering
  \caption{Qwen2.5-7B LoRA on GSM8K, with each optimizer at the configuration of lowest mean validation loss (mean $\pm$ s.e.\ over three seeds). Validation loss is the response cross-entropy of the selected checkpoint, and exact match is its greedy zero-shot test accuracy. The fixed gate is the best of the four gates of \appref{app:agam-control}, which is AGAM-AdamW's measured mean gate here, and it uses AGAM-AdamW's selected configuration. Best in \textbf{bold}.}
  \label{tab:gsm8k_qwen7b}
  \begin{tabular}{lcc}
    \toprule
    \textbf{Method} & \textbf{Val.\ loss $\downarrow$} & \textbf{Exact match (\%) $\uparrow$} \\
    \midrule
    AdamW      & $0.11640 \pm 0.00023$ & $77.63 \pm 0.42$ \\
    AdaTAMW    & $0.11554 \pm 0.00012$ & $77.53 \pm 0.39$ \\
    AM-AdamW   & $0.11577 \pm 0.00038$ & $\mathbf{78.57 \pm 0.49}$ \\
    AGAM-AdamW & $\mathbf{0.11538 \pm 0.00040}$ & $78.24 \pm 0.16$ \\
    \midrule
    Fixed gate ($c=0.672$) & $0.11589 \pm 0.00046$ & $77.53 \pm 0.20$ \\
    \bottomrule
  \end{tabular}
\end{table}

\FloatBarrier
\section{Ablations and Controls}
\label{app:ablations}

Each variant changes one design choice relative to default AGAM and is otherwise trained with the same recipe, with eight seeds for the AdamW-based MAE pre-training ablations and three for the CIFAR-100 ablations. \emph{Persistent} stores the gated momentum in the buffer, so the attenuation persists as in TAM and AM. \emph{Stale reference} measures alignment against the stored buffer $\vm_{t-1}$ instead of the proposed update $\ut$. \emph{Hard reset} keeps the soft gate for $s_t\ge0$ but sets $\gamt=0$ whenever $s_t<0$. Like the default gate, it acts only on the current step and never clears the buffer. \emph{Model-wide gate} computes a single gate from the concatenated gradients and updates of all tensors. \Tabref{tab:ablation-sgd} reports AGAM-SGD on ResNet-50/CIFAR-100 at $\eta=0.1$ and $B=256$, and \tabref{tab:ablation-adamw} reports AGAM-AdamW during MAE pre-training with the configuration selected for \tabref{tab:mae}. In both tables, AUC is the area under the accuracy curve over training, normalized by the training length.

\begin{table}[ht]
  \centering
  \caption{Ablations of AGAM-SGD on ResNet-50/CIFAR-100 at $\eta = 0.1$, $B = 256$. Final test accuracy is reported as mean $\pm$ s.e.\ over three seeds, and $\Delta$ is its change relative to default AGAM. Higher accuracy and AUC are better.}
  \label{tab:ablation-sgd}
  \begin{tabular}{lccc}
    \toprule
    \textbf{Variant} & \textbf{Final test acc.\ (\%) $\uparrow$} & \textbf{$\Delta$ (pp)} & \textbf{Test AUC $\uparrow$} \\
    \midrule
    Default AGAM    & $\mathbf{79.02 \pm 0.07}$ & --      & $\mathbf{67.20}$ \\
    Hard reset      & $78.56 \pm 0.17$ & $-0.46$ & $67.08$ \\
    Model-wide gate & $78.47 \pm 0.22$ & $-0.55$ & $67.06$ \\
    Stale reference & $77.94 \pm 0.14$ & $-1.08$ & $65.85$ \\
    Persistent      & $77.84 \pm 0.09$ & $-1.18$ & $64.55$ \\
    \bottomrule
  \end{tabular}
\end{table}

\begin{table}[ht]
  \centering
  \caption{Ablations of AGAM-AdamW during MAE pre-training of ViT-Tiny on Tiny-ImageNet. Linear probe is the linear-probe top-1 accuracy of the epoch-300 encoder, reported as mean $\pm$ s.e.\ over \emph{eight} seeds, and $\Delta$ is its change relative to default AGAM. Higher accuracy and AUC are better, and lower validation loss is better.}
  \label{tab:ablation-adamw}
  \begin{tabular}{lcccc}
    \toprule
    \textbf{Variant} & \textbf{Linear probe (\%) $\uparrow$} & \textbf{$\Delta$ (pp)} & \textbf{Probe AUC $\uparrow$} & \textbf{Final val.\ loss $\downarrow$} \\
    \midrule
    Default AGAM    & $\mathbf{29.70 \pm 0.13}$ & --      & $\mathbf{26.71}$ & $\mathbf{0.58381}$ \\
    Model-wide gate & $29.24 \pm 0.25$ & $-0.46$ & $25.97$ & $0.58543$ \\
    Stale reference & $28.38 \pm 0.43$ & $-1.32$ & $25.19$ & $0.58735$ \\
    Persistent      & $28.18 \pm 0.58$ & $-1.52$ & $24.74$ & $0.58674$ \\
    Hard reset      & $28.13 \pm 0.87$ & $-1.57$ & $24.21$ & $0.59214$ \\
    \bottomrule
  \end{tabular}
\end{table}

Every variant is worse than default AGAM with both base optimizers, in final accuracy and in AUC. Removing either of the two properties that separate AGAM from TAM and AM costs more than a point in both settings. Storing the gated momentum costs $1.18$ points on CIFAR-100 and $1.52$ on the MAE probe, and measuring alignment against the stale buffer costs $1.08$ and $1.32$ points. On CIFAR-100 these two variants have the largest accuracy drops and the lowest AUC, so their deficit builds up during training and is not confined to the final epochs. The hard reset costs only $0.46$ points on CIFAR-100 but $1.57$ on MAE, exhibiting the largest probe accuracy drop, the largest seed variance, and the highest validation loss. This favors rescaling the memory continuously over switching it off. The model-wide gate costs the least on MAE ($0.46$ points) and little on CIFAR-100, even though it misses most per-tensor conflicts (Figures~\ref{fig:tel-r50-modelwide} and~\ref{fig:tel-mae-modelwide}). Because its initial three-seed deficit on the MAE probe was within seed variability, we extended the MAE ablations from three to eight seeds.
Paired by seed over eight seeds, the default tensor-wise gate outperforms the model-wide gate in seven of the eight.

\subsection{Fixed-gate, quasi-hyperbolic, and matched-step SGDM controls}
\label{app:agam-control}
In this subsection, we aim to further isolate the effects induced by AGAM's gating mechanism. We ablate AGAM's gate adaptivity and compare it to QHM \citep{ma2019qh} and SGDM with a matched step size. Holding AGAM's gate at a constant, $\gamt \equiv c$, removes the update--gradient alignment signal and keeps everything else. For SGDM, this exactly reduces to QHM with $\nu=c/(1-\beta+\beta c)$ and a learning rate scaled by $(1-\beta+\beta c)/(1-\beta)$ (\remref{rem:gain}). For Adam, it yields the QHAdam form with $\nu_2=1$ and a discount $\nu_t$ that settles at $c$ once the bias-correction transient vanishes (\eqref{eq:adaptive_nu}). We therefore treat the fixed gate as an ablation of AGAM and add three controls with the same recipe and seeds from \appref{app:experimental-details}. \emph{Fixed gate} holds AGAM's gate value fixed, and its best gate is selected over $c \in \{0.2,0.5, \bar{c}, 0.9\}$ for every learning rate, where $\bar{c}$ is AGAM's gate averaged over all tensors and all steps of training in the same setting, which evaluates to $\bar{c}=0.73$ on ResNet-50/CIFAR-100 and corresponds to QHM with $\nu=0.96$. The same four gates are searched in every experiment of this subsection, with SGDM, AdamW, and Lion alike. Every fixed-gate result we report (Tables~\ref{tab:agam-control}--\ref{tab:fixed-gate-gsm8k} and \tabref{tab:gsm8k_qwen7b}) is therefore the best of the four, and each table lists the selected value. \emph{Matched-step SGDM} runs SGDM at $0.757\eta$, the heavy-ball step size implied by $c=0.73$, and separates the step size from the mixture to control for its effect. \emph{QHM} uses the setting recommended by~\citet{ma2019qh}, $(\nu,\beta)=(0.7,0.999)$. Each control is run at $\eta\in\{0.05,0.1,0.2\}$, with the warmup and cosine schedule and with a constant learning rate, and is reported at its best learning rate.

\begin{table}[ht]
  \centering
  \caption{Fixed-gate, QHM, and matched-step SGDM controls at $B=256$ on ResNet-50/CIFAR-100. Each cell is the final test accuracy in \% (mean $\pm$ s.e.\ over three seeds), each method at its best learning rate in $\{0.05,0.1,0.2\}$ (and best $c$ for fixed gate).}
  \label{tab:agam-control}
  \small
  \begin{tabular}{lcc}
    \toprule
    \textbf{Method} & \textbf{Cosine} & \textbf{Constant} \\
    \midrule
    SGDM & $78.50 \pm 0.12$ & $69.23 \pm 0.35$\\
    Matched-step SGDM ($0.757\eta$) & $78.45 \pm 0.10$ & $70.22 \pm 0.12$ \\
    QHM $(0.7, 0.999)$ & $76.17 \pm 0.13$ & $68.22 \pm 1.46$ \\
    Fixed gate ($c=0.73$) & $78.75 \pm 0.03$ & $70.28 \pm 0.44$ \\
    AGAM-SGD & $\mathbf{79.03 \pm 0.15}$ & $\mathbf{70.83 \pm 0.43}$ \\
    \bottomrule
  \end{tabular}
\end{table}

\begin{figure}[ht]
  \centering
  \includegraphics[width=0.6\linewidth]{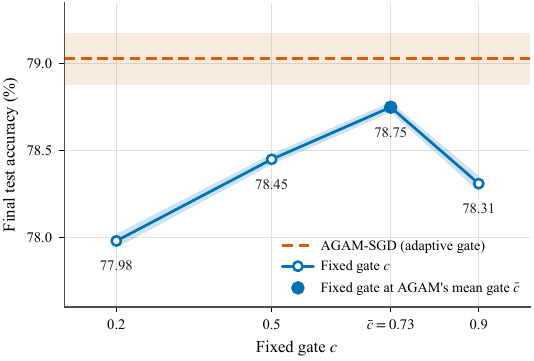}
  \caption{Sensitivity to the fixed gate on ResNet-50/CIFAR-100 at $\eta=0.2$ (best learning rate for both gates) and $B=256$ with warmup + cosine decay. Final test accuracy varies by $0.77$ points over $c\in\{0.2,0.5,0.73,0.9\}$ and peaks at AGAM's mean gate $(\bar{c}=0.73)$ here, which is only known after running AGAM. The adaptive gate is above every fixed value. Shaded bands show $\pm$ s.e.\ over three seeds.}
  \label{fig:fixed-gate-sensitivity}
\end{figure}

At these moderate settings, AGAM-SGD performs favorably overall under both schedules as seen in~\tabref{tab:agam-control}. Compared to the fixed gate, it leads by $0.28$ points with cosine decay and by $0.55$ points at a constant learning rate. Evaluating performance at each method's best learning rate in \tabref{tab:agam-control}, gate adaptivity accounts for roughly half of the $+0.53$-point gain over SGDM under the cosine schedule ($+0.25$ from the fixed mixture and $+0.28$ from adapting the gate) and roughly a third of the $+1.60$-point gain under the constant schedule ($+0.99$ from the smaller effective step size, $+0.06$ from the fixed mixture, and $+0.55$ from adaptivity). Moreover, over the swept gate values, the best fixed gate usually coincides with AGAM's own measured mean gate in the same training setting (\figref{fig:fixed-gate-sensitivity}), which is not known in advance and varies across settings ($\bar{c} \in [0.65, 0.815]$ in our experiments). A wrong choice of the gate value is costly, lowering performance by up to $1.82$ points in our experiments. QHM at its published recommended setting is $2.9$ points behind AGAM on CIFAR-100 with the cosine schedule. We also evaluated a variant of AGAM that rescales the gated update to the norm of its base optimizer's update: $\hat{\vu}_{\mathrm{eff},t} = \ueff\,\|\ut\|/\|\ueff\|$, which removes the change in effective step length altogether. It performed comparably to default AGAM across our tasks, and we leave its theoretical analysis to future work. AGAM also reaches the validation target sooner than the fixed gate in $8$ of the $10$ cells in which both reach it, for example in $132$ against $175$ epochs at a constant $\eta=0.1$ on CIFAR-100.

\begin{table}[ht]
  \centering
  \caption{Harder settings: final test accuracy in \% (mean $\pm$ s.e.\ over three seeds, eight for $B=4096$) using $B=256$ on ResNet-50/CIFAR-100 with cosine decay unless otherwise noted. The last column lists the selected fixed gate.}
  \label{tab:fixed-gate-harsh}
  \small
  \begin{tabular}{lccc}
    \toprule
    \textbf{Setting} & \textbf{Fixed gate} & \textbf{AGAM-SGD} & \textbf{Gate} \\
    \midrule
    $\eta=0.4$ & $78.13 \pm 0.09$ & $\mathbf{78.61 \pm 0.15}$ & $0.5$ \\
    $B=4096$, $\eta=0.4$ & $56.69 \pm 7.25$ & $\mathbf{68.14 \pm 0.68}$ & $0.782$ \\
    $40\%$ label noise, $\eta=0.1$ & $52.98 \pm 0.21$ & $53.05 \pm 0.13$ & $0.728$ \\
    ResNet-18/CIFAR-10, $\eta=0.8$ & $93.96 \pm 0.20$ & $\mathbf{94.45 \pm 0.21}$ & $0.738$ \\
    \bottomrule
  \end{tabular}
\end{table}

\Tabref{tab:fixed-gate-harsh} repeats the comparison where training is less stable. At the harshest configuration with $B=4096$ and $\eta=0.4$, AGAM-SGD outperforms the fixed gate by $11.45$ points, where the fixed gate finishes below $60\%$ in three of eight seeds and collapses to $7.4\%$ in one, whereas AGAM stays between $64.60\%$ and $70.17\%$. AGAM-SGD also stays ahead at high learning rates, whereas under $40\%$ label noise, the two are within seed variation. Additionally, a fixed gate lacks the misalignment profile diagnostics and insights from~\appref{sec:telemetry-gain} and the descent certificate of \lemref{lem:descent} (\remref{rem:fixed-certificate}) that AGAM provides. Moreover, the fixed gate is not a hyperparameter-free method and generally requires tuning. Its value must be found by a sweep over $c$ for every training setting, because the best value changes with the data, model, batch size, and learning rate, whereas AGAM sets its alignment gate adaptively per tensor and per step without any search.

\begin{table}[ht]
  \centering
  \caption{Fixed-gate controls for AGAM-AdamW and AGAM-Lion during MAE pre-training of ViT-Tiny on Tiny-ImageNet. Linear probe is the epoch-300 linear-probe top-1 accuracy (mean $\pm$ s.e.\ over eight seeds for AdamW-based runs and three seeds for Lion-based runs), and $\Delta$ is the change relative to the corresponding adaptive AGAM optimizer.}
  \label{tab:fixed-gate-mae}
  \begin{tabular}{lccc}
    \toprule
    \textbf{Method} & \textbf{Linear probe (\%) $\uparrow$} & \textbf{$\Delta$ (pp)} & \textbf{Final val.\ loss $\downarrow$} \\
    \midrule
    AGAM-AdamW              & $\mathbf{29.70 \pm 0.13}$ & --      & $\mathbf{0.58381}$ \\
    Fixed gate ($c=0.7$)    & $29.15 \pm 0.35$          & $-0.55$ & $0.58385$ \\
    \midrule
    AGAM-Lion               & $\mathbf{28.99 \pm 0.31}$ & --      & $\mathbf{0.58637}$ \\
    Fixed gate ($c=0.815$)  & $26.78 \pm 0.27$          & $-2.21$ & $0.58658$ \\
    \bottomrule
  \end{tabular}
\end{table}

\begin{table}[ht]
  \centering
  \caption{Fixed-gate controls for AGAM-AdamW and AGAM-Lion during LoRA fine-tuning of Qwen2.5-3B on GSM8K. Exact match is the final test-set exact-match accuracy (mean $\pm$ s.e.\ over three seeds).}
  \label{tab:fixed-gate-gsm8k}
  \begin{tabular}{lc}
    \toprule
    \textbf{Method} & \textbf{Exact match (\%) $\uparrow$} \\
    \midrule
    AGAM-AdamW             & $\mathbf{69.37 \pm 0.36}$ \\
    Fixed gate ($c=0.65$)  & $68.11 \pm 0.73$ \\
    \midrule
    AGAM-Lion              & $\mathbf{69.57 \pm 0.50}$ \\
    Fixed gate ($c=0.766$) & $68.01 \pm 0.34$ \\
    \bottomrule
  \end{tabular}
\end{table}

In both transformer experiments, the best of the four fixed gates is the optimizer's measured mean gate $\bar{c}$, so the controls reported hold the gate at that value. On MAE pre-training (\tabref{tab:fixed-gate-mae}), the best fixed gate leaves final reconstruction validation loss nearly unchanged ($0.58385$ vs.\ $0.58381$ for AdamW; $0.58658$ vs.\ $0.58637$ for Lion), yet degrades linear-probe accuracy across both base optimizers, where fixed-gate AdamW ($c=0.7$) trails adaptive AGAM-AdamW by $0.55$ points and fixed-gate Lion ($c=0.815$) falls behind adaptive AGAM-Lion by $2.21$ points. This validates that alignment-adaptive gating during pre-training is indeed beneficial for learning improved representations at nearly the same reconstruction loss. Similarly, on the LLM fine-tuning task (\tabref{tab:fixed-gate-gsm8k}), the best fixed gate degrades GSM8K exact match across both base optimizers, with fixed-gate AdamW ($c=0.65$) trailing adaptive AGAM-AdamW by $1.26$ points, and fixed-gate Lion ($c=0.766$) falling behind adaptive AGAM-Lion by $1.56$ points, so adaptive per-tensor gating remains helpful in parameter-efficient fine-tuning. The same holds at a larger scale. With Qwen2.5-7B, the best fixed gate ($c=0.672$) has a higher validation loss than adaptive AGAM-AdamW ($0.11589$ against $0.11538$) and trails it by $0.71$ points in exact match, which places it below AdamW ($77.53\%$ against $77.63\%$, \tabref{tab:gsm8k_qwen7b}).

\FloatBarrier
\section{Gate and Misalignment Telemetry}
\label{sec:telemetry}

This appendix records AGAM's gate for every tensor at every step ($\gamk$) in three settings: AGAM-SGD on ResNet-18/CIFAR-10 and on ResNet-50/CIFAR-100, each under warmup + cosine decay and under a constant learning rate, and AGAM-AdamW during MAE pre-training. A tensor-step is \emph{misaligned} when $\cossim(\gt,\, \ut) < 0$, equivalently $\gamk < 0.5$. \Propref{prop:snr} supplies the reference $\tfrac12(1+\sqrt{1-\beta^2})=0.718$ at $\beta=0.9$ for an equilibrated high-dimensional tensor under independent zero-mean Gaussian noise. We use it as a comparison level, without assuming that the training gradients satisfy that model. Unless stated otherwise, statistics are pooled over tensor-steps: over every tensor of a group at every optimizer step of an epoch. Epoch axes use a square-root scale to resolve the early transient, and misalignment rates use a symmetric-log axis that is linear below $0.01\%$, so a plotted zero is an exact zero.

\subsection{AGAM-SGD on ResNet-18/CIFAR-10}
\label{sec:telemetry-r18}

\begin{figure}[ht]
  \centering
  \includegraphics[width=\textwidth]{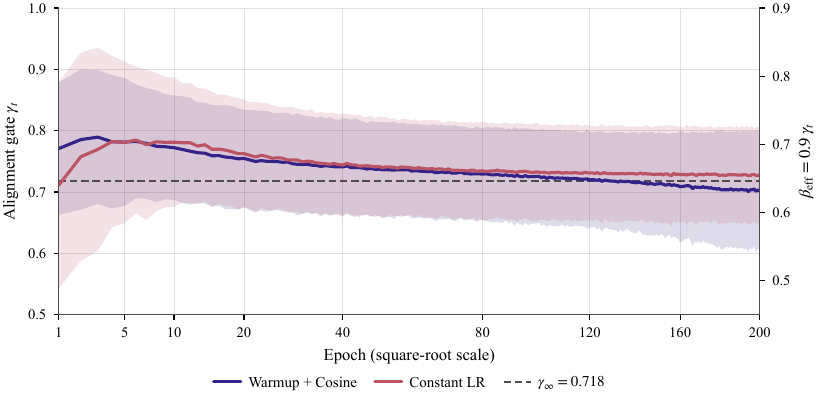}
  \caption{Model-mean gate of AGAM-SGD on ResNet-18/CIFAR-10 ($\beta = 0.9$). Solid lines are
    the mean of $\gamk$ over all tensors and all steps of an epoch, pooled over three seeds. The shaded bands
    span $\pm1$ standard deviation of the same tensor-step observations. The dashed
    line is the Gaussian reference value $\gamma_\infty = 0.718$ of Equation~\ref{eq:floor}, which depends on $\beta$ alone, and the
    right axis gives the corresponding effective momentum coefficient
    $\beta_{\mathrm{eff}} = 0.9\,\gamma_t$. With warmup the mean gate peaks at
    $0.79$ in the third epoch. Without warmup it starts near $\gamma_\infty$ and reaches the same level by epoch 6,
    with a much wider spread across tensor-steps early on. Both runs then descend toward the reference level $\gamma_\infty$: the
    decayed run crosses below it after roughly epoch 130 and ends near $0.70$,
  while the constant-rate run ends above it, near $0.73$.}
  \label{fig:telemetry-a}
\end{figure}

\begin{figure}[ht]
  \centering
  \includegraphics[width=\textwidth]{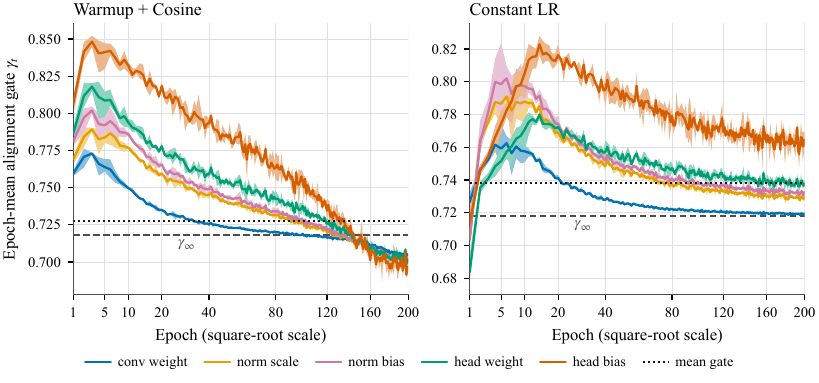}
  \caption{Epoch-mean gate of AGAM-SGD per parameter group on ResNet-18/CIFAR-10, expanding on observation (O2). Lines are means over seeds and the thin bands show their range across seeds. After an early transient, every group relaxes toward the reference value $\gamma_\infty$, but at markedly different rates and to different steady-state values. Under the decayed schedule, all groups converge onto $\gamma_\infty$ and then drop below it, whereas under a constant learning rate, they stratify and remain separated, with the classifier bias holding the highest gate throughout. The dotted line is AGAM's mean gate value for that setting.}
  \label{fig:kind-traj}
\end{figure}

We instrument AGAM-SGD ($\beta = 0.9$) on a GroupNorm ResNet-18 trained on CIFAR-10 for 200 epochs across three seeds, using a representative configuration: learning rate $\eta = 0.1$ and batch size $B = 256$. The 62 parameter tensors are pooled into five groups: convolutional weights, normalization scales, normalization biases, and the weight and bias of the classification head. Figures~\ref{fig:telemetry-a} and~\ref{fig:kind-traj} show how the gate evolves over training for the whole model and for each group, respectively. We summarize the resulting gate dynamics in three observations, (O1)--(O3), which we refer to below.

\paragraph{(O1) Late-training gates are near the Gaussian reference.}
Over the last $40$ epochs, the model-mean gates are $0.705$ under warmup + cosine
and $0.728$ under a constant learning rate, compared with the Gaussian
reference of $0.718$ (\figref{fig:telemetry-a}). These values are numerically
close but do not validate the local model. In particular, the limiting
formula is minimized at zero SNR, so a value below $0.718$ cannot be
explained merely by a lower nonnegative SNR within that formula. Finite
dimension, anisotropy, temporal dependence, and non-stationarity can all
contribute. Notably, after the first $20$ epochs, the epoch-mean gate tracks the training loss closely (Pearson $r=0.99$ under both schedules), but this relationship is descriptive since training loss is not itself an estimate of gradient SNR.
A gate held at its mean would reduce AGAM-SGD to a fixed QHM mixture (\remref{rem:gain}), the control examined in \appref{app:agam-control}.

\paragraph{(O2) Conflict is strongly heterogeneous across tensors.}
The groups differ most in their gates early in training. Over the first $20$ epochs, the mean gate ranges from $0.750$ for the convolutional weights to $0.833$ for the classifier bias under cosine decay, and from $0.751$ to $0.794$ at a constant learning rate (\figref{fig:kind-traj}). At steady state (the last $40$ epochs), the range narrows to $0.700$--$0.707$ under cosine decay and remains at $0.719$--$0.764$ at a constant learning rate. The share of misaligned tensor-steps differs far more, and most at steady state. Under cosine decay, it ranges across groups from $0.2\%$ to $1.7\%$ in the first $20$ epochs, and from $0.3\%$ for the convolutional weights to $13.0\%$ for the classifier bias in the last $40$.
A model-wide scalar must therefore
either under-correct the conflicting tensors or over-damp the aligned ones, and
would in any case be dominated by the convolutional weights that hold most of
the parameters and almost never conflict. This is the empirical case for the
per-tensor design.

\paragraph{(O3) Observed conflict and population stationarity are distinct.}
The classifier-bias measurements identify steps on which the proposed update
opposes the consumed mini-batch gradient. The descent certificate predicts
when gating removes that conflict only after the probe-to-gradient norm
ratio is also taken into account. Misalignment percentages alone do not
measure the true-gradient tracking error in \thmref{thm:alt}, and cannot
establish a better convergence rate. Comparing proposed and applied
directions at the same step isolates the immediate geometric effect of the
gate, whereas a comparison across optimizers also reflects their different
parameter trajectories (Figures~\ref{fig:tel-r50-mis-opt} and~\ref{fig:tel-r50-mis-buffer}).

\clearpage
\subsection{AGAM-SGD on ResNet-50/CIFAR-100}
\label{sec:telemetry-r50}
\begin{figure}[htbp]
  \centering
  \includegraphics[width=\textwidth]{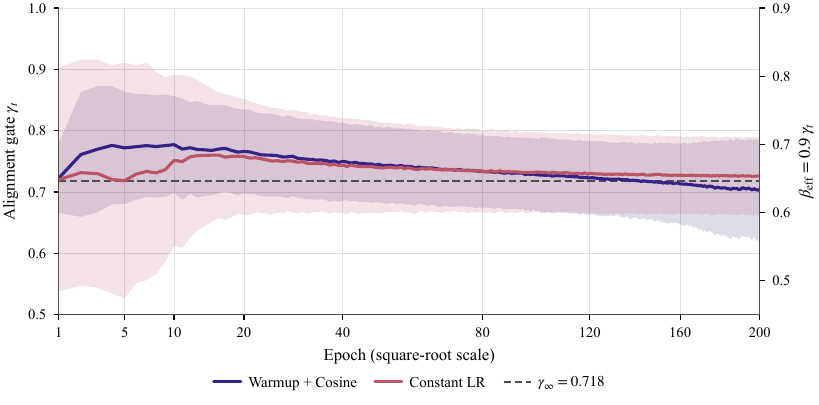}
  \caption{Model-mean gate of AGAM-SGD on ResNet-50/CIFAR-100. Solid lines are
    the mean of $\gamk$ over all 161 tensors and all steps of an epoch. The shaded bands
    span $\pm1$ standard deviation of the same tensor-step observations. The dashed
    line is the Gaussian reference value $\gamma_\infty = 0.718$ of Equation~\ref{eq:floor}, and the
    right axis gives the corresponding effective momentum coefficient
    $\beta_{\mathrm{eff}} = 0.9\,\gamma_t$. With warmup the mean gate rises to about
    $0.78$ within the first ten epochs. Without warmup it stays near $\gamma_\infty$
    for the first five epochs, peaks at $0.76$ around epoch 15, and has a much wider
    spread across tensor-steps early on. Both runs then relax toward the reference level $\gamma_\infty$: the
    decayed run crosses below it after roughly epoch 140 and ends near $0.705$,
    while the constant-rate run ends marginally above it, near $0.725$. This is the
  same ordering as described in observation (O1).}
  \label{fig:tel-r50-mean}
\end{figure}

\begin{figure}[htbp]
  \centering
  \includegraphics[width=\textwidth]{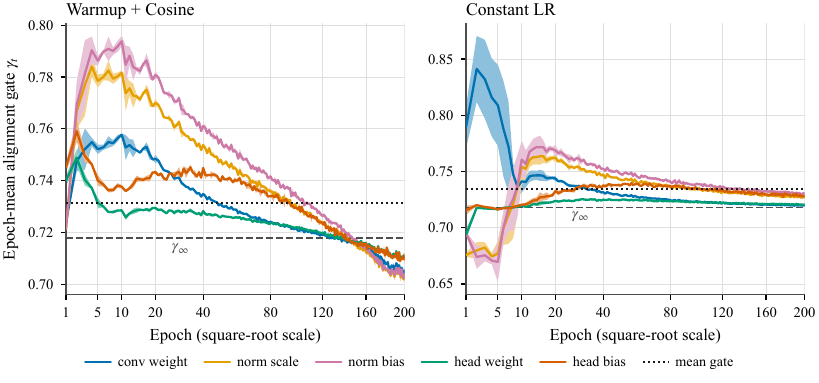}
  \caption{Epoch-mean gate of AGAM-SGD per parameter group on ResNet-50/CIFAR-100. Lines are means over seeds and the thin bands show their range across seeds. Under warmup + cosine decay (left),
    normalization parameters call for the least damping early in training (up to
    $0.78$--$0.79$), convolutional weights and the head bias sit near $0.75$, and
    the head weight stays close to $\gamma_\infty$ throughout. The groups converge
    after roughly epoch 100 and cross below $\gamma_\infty$ together. Without warmup
    (right), the first five epochs push the groups in opposite directions:
    convolutional weights peak at $0.84$ while normalization parameters fall to
    about $0.67$. The ordering reverses by epoch 10, and at a constant learning
    rate the groups never fully merge: normalization parameters and the head bias
    remain near $0.73$, while convolutional and head weights settle onto
  $\gamma_\infty$. The dotted line is AGAM's mean gate value for that setting.}
  \label{fig:tel-r50-groups}
\end{figure}

\begin{figure}[htbp]
  \centering
  \includegraphics[width=\textwidth]{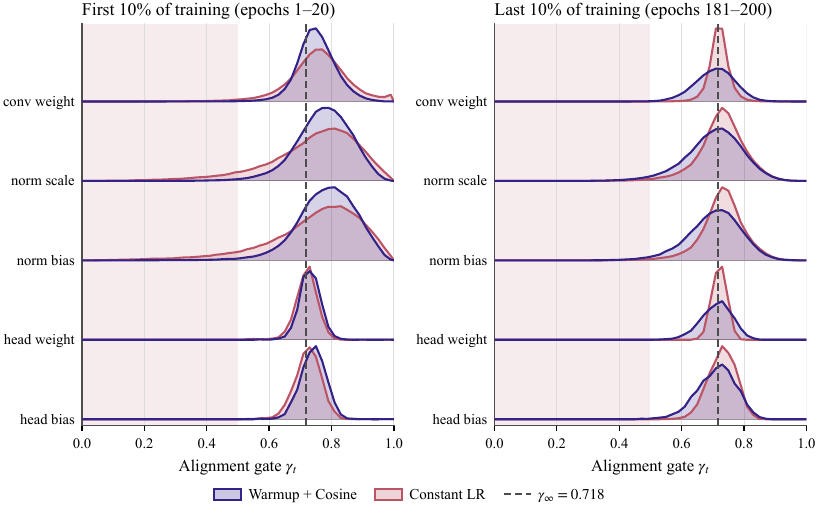}
  \caption{Distribution of the AGAM-SGD gate by parameter group on
    ResNet-50/CIFAR-100, over all tensor-steps in the first (epochs 1--20) and last
    (epochs 181--200) 10\% of training. The shaded region $\gamk < 0.5$ contains the
    steps on which the gradient opposes the proposed heavy-ball update, and the
    dashed line marks $\gamma_\infty$. Early in training the normalization
    parameters have the widest distributions and, without warmup, a long tail into
    the shaded region, whereas the head tensors are already concentrated around
    $\gamma_\infty$. By the end of training every group is centered near
    $\gamma_\infty$, more tightly under a constant learning rate than under cosine
  decay, where the distributions broaden toward lower gates.}
  \label{fig:tel-r50-dist}
\end{figure}

\begin{figure}[htbp]
  \centering
  \includegraphics[width=\textwidth]{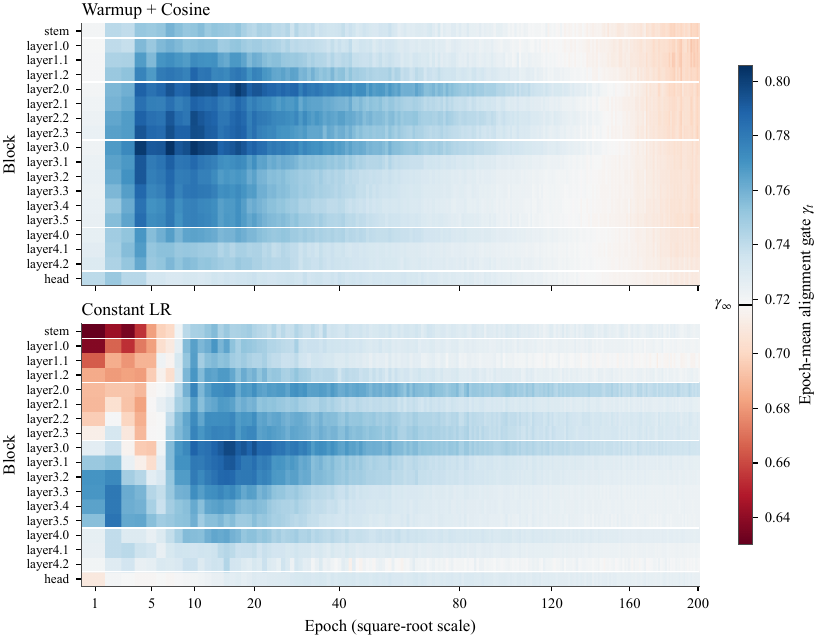}
  \caption{Epoch-mean AGAM-SGD gate per residual block on ResNet-50/CIFAR-100,
    averaged over the tensors of each block, on a diverging scale centered at
    $\gamma_\infty$ (blue for $\gamma_t > \gamma_\infty$ and red for
    $\gamma_t < \gamma_\infty$). White lines separate the four stages. Under warmup
    + cosine decay (top), the whole network sits above the reference level for roughly the
    first forty epochs, most strongly in the first block of stages 2 and 3
    (\texttt{layer2.0}, \texttt{layer3.0}), and drifts below it in the final third
    of training, starting from the stem and first stage. Without warmup (bottom),
    the stem and first stage start well below the reference level
    ($\gamma_t \approx 0.63$--$0.67$) while the third stage starts above it. This
    pattern reverses within about eight epochs, after which \texttt{layer2.0} and
  \texttt{layer3.0} stay above the reference level for the rest of training.}
  \label{fig:tel-r50-depth}
\end{figure}

\begin{figure}[htbp]
  \centering
  \includegraphics[width=\textwidth]{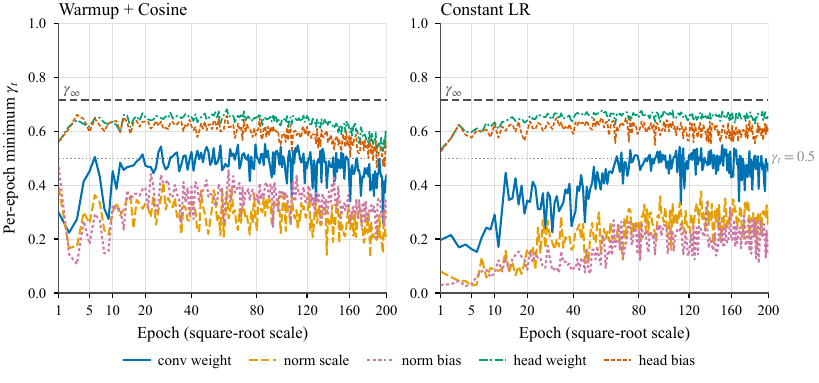}
  \caption{Per-epoch minimum of $\gamk$ over the tensor-steps of each parameter
    group on ResNet-50/CIFAR-100. The dashed line is $\gamma_\infty$, and the dotted
    line marks $\gamma_t = 0.5$, below which the gradient opposes the proposed
    update and the gate removes more than half of the momentum. The head weight
    never falls below $0.5$, and the head bias does so only at the end of the
    decayed run. Convolutional weights dip below $0.5$ in most epochs, and
    normalization parameters are damped hardest, with minima near $0.03$ in the
    first epochs without warmup and between $0.1$ and $0.4$ for most of training.
    Even where the mean gate sits on the reference level (\figref{fig:tel-r50-mean}),
  individual tensor-steps are therefore gated close to plain SGD.}
  \label{fig:tel-r50-min}
\end{figure}

\begin{figure}[htbp]
  \centering
  \includegraphics[width=\textwidth]{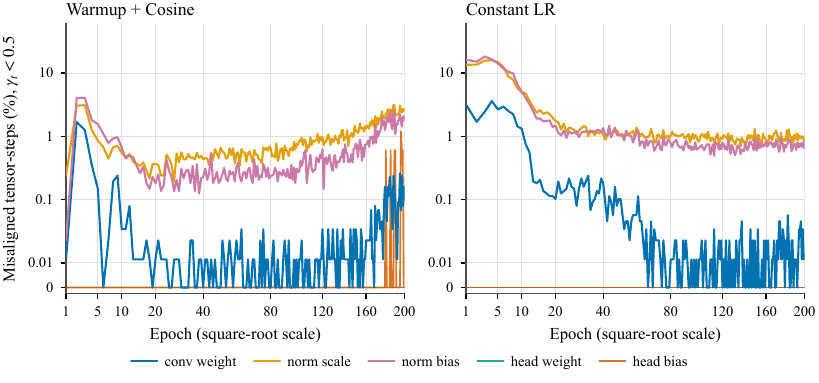}
  \caption{Share of misaligned tensor-steps ($\gamk < 0.5$) of AGAM-SGD on
    ResNet-50/CIFAR-100 per epoch and parameter group, on a symmetric-log axis that
    is linear below $0.01\%$, so a plotted zero is exact. Normalization scales and
    biases carry most of the misalignment. Without warmup they start at
    $13$--$18\%$ and settle near $1\%$. With warmup they stay below $5\%$, reach
    their minimum (about $0.2\%$) around epochs 20--30, and then rise to about
    $2\%$ as the learning rate anneals. Convolutional weights stay at or below about $0.2\%$ after
  the first ten epochs, and the head weight never misaligns.}
  \label{fig:tel-r50-mis-evo}
\end{figure}

\begin{figure}[htbp]
  \centering
  \includegraphics[width=\textwidth]{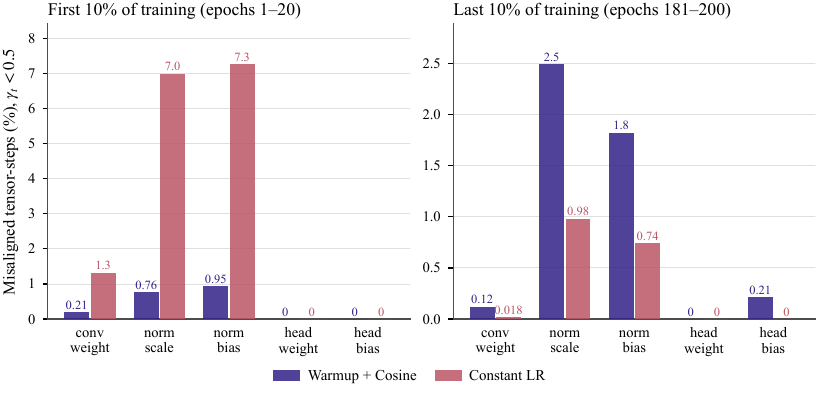}
  \caption{Share of misaligned tensor-steps ($\gamk < 0.5$) per parameter group on
    ResNet-50/CIFAR-100 in the first (epochs 1--20) and last (epochs 181--200) 10\%
    of training. Early on, removing warmup raises misalignment six- to nine-fold,
    most of it in the normalization parameters (scales $7.0\%$ and biases $7.3\%$, against
    $0.76\%$ and $0.95\%$ with warmup). Late in training the ordering reverses:
    cosine decay produces more misalignment than a constant learning rate in every
    group except the head weight, with normalization scales reaching $2.5\%$. The
    head weight is never misaligned in either window. The late rise under the
    decayed schedule is the regime anticipated in \secref{sec:design}: as gradients
    shrink relative to the buffer, $\beta\|\mt{t-1}\|$ can exceed $\|\gt\|$ and
  misalignment becomes reachable.}
  \label{fig:tel-r50-mis-group}
\end{figure}

\begin{figure}[htbp]
  \centering
  \includegraphics[width=\textwidth]{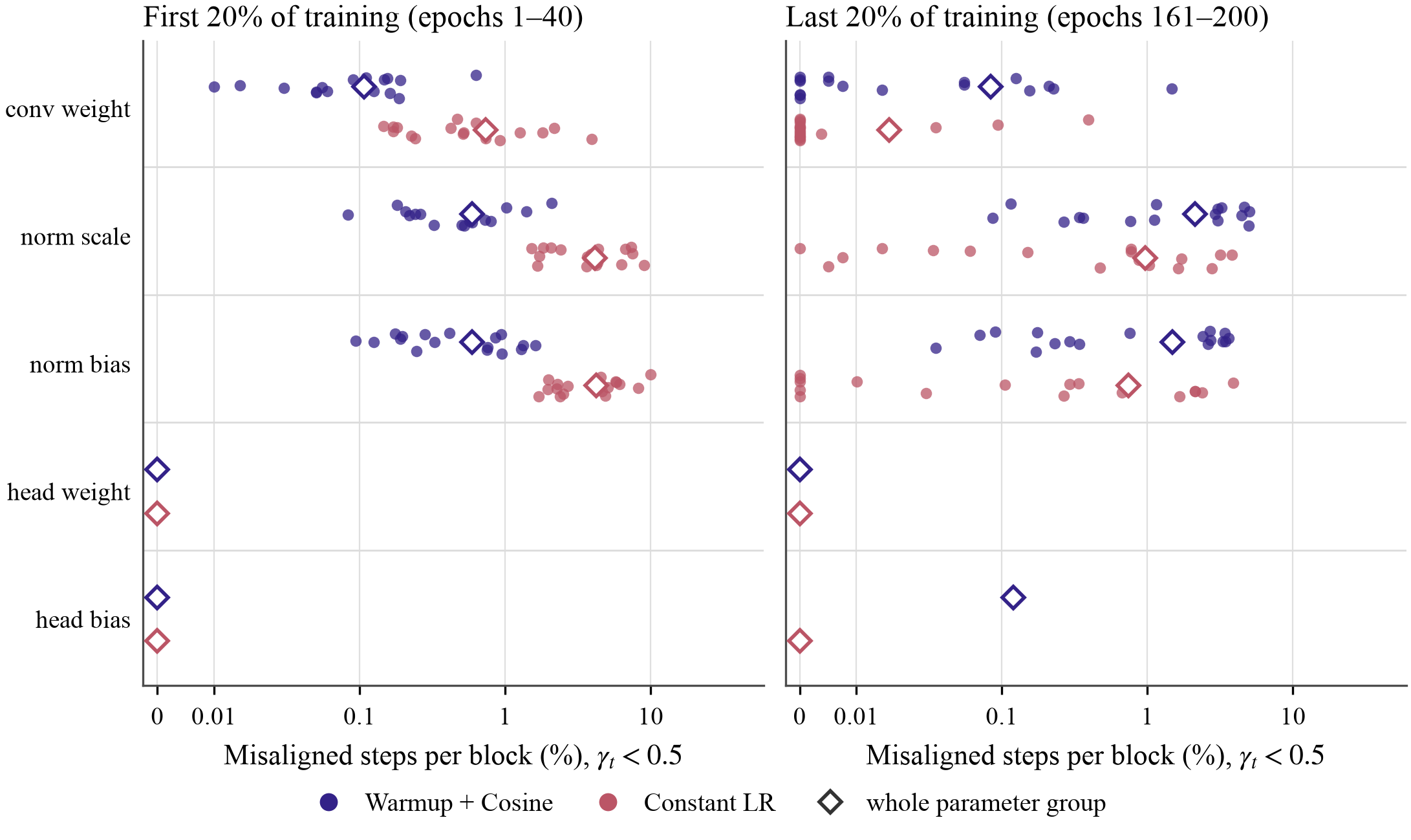}
  \caption{Per-block view of \figref{fig:tel-r50-mis-group} over wider windows,
    the first (epochs 1--40) and last (epochs 161--200) 20\% of training. Each dot
    is one residual block within a parameter group (convolution dots pool the three
    or four convolutions of a bottleneck block). Diamonds give the whole group, and
    the head weight and bias are single tensors. The horizontal axis is symmetric-log and linear
    below $0.01\%$. Early in training the constant-rate run lies about an order of
    magnitude to the right of the decayed run in every multi-block group. Late in
    training, blocks of the same group range from zero to several percent: under a
    constant learning rate most convolutional blocks are never misaligned, while
    under cosine decay several normalization layers misalign on $3$--$5\%$ of
  steps.}
  \label{fig:tel-r50-mis-block}
\end{figure}

\begin{figure}[htbp]
  \centering
  \includegraphics[width=\textwidth]{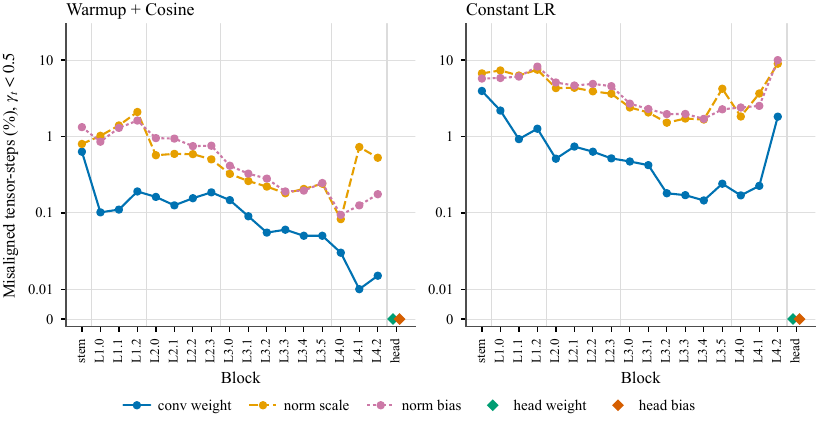}
  \caption{Share of misaligned tensor-steps ($\gamk < 0.5$) per residual block and
    parameter group on ResNet-50/CIFAR-100 in the first 20\% of training (epochs
    1--40). Without warmup (right), misalignment concentrates at both ends of the
    network: convolutional weights' misalignment is highest in the stem ($3.9\%$), lowest in
    the third stage (down to $0.15\%$), and rises again to $1.8\%$ in the last
    block, while normalization parameters reach $10\%$ in \texttt{layer4.2}.
    Warmup (left) lowers every rate, to $0.01$--$0.63\%$ for convolutional weights
    and $0.08$--$2.1\%$ for normalization parameters, and the convolutional rate
    then decreases steadily with depth. Neither head tensor misaligns in this
  window.}
  \label{fig:tel-r50-mis-depth}
\end{figure}

\begin{figure}[htbp]
  \centering
  \includegraphics[width=\textwidth]{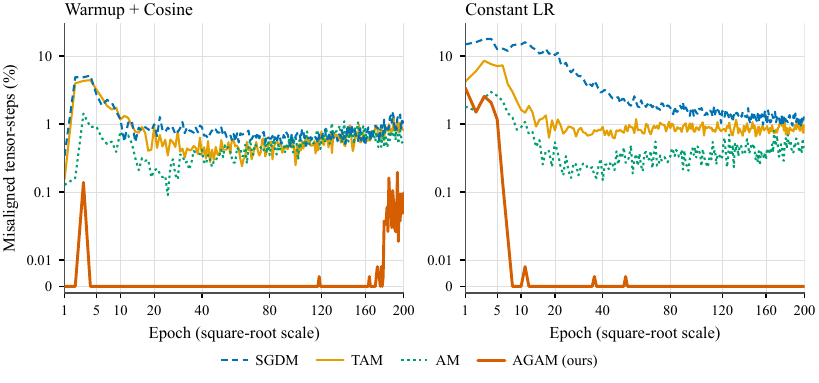}
  \caption{Misalignment between the gradient and the update each optimizer applies on ResNet-50/CIFAR-100, measured as the fraction of tensor-steps with $\inner{\gt}{\vu_t^{\text{Opt}}} < 0$, where $\vu_t^{\text{Opt}}$ is the update applied by optimizer Opt: the momentum buffer $\usgdm = \mt{t}$ for SGDM, the modified momentum direction for TAM and AM, and the gated update $\uagamsgd = \meff$ for AGAM-SGD. Each optimizer follows its own trajectory under the same schedule.
    SGDM applies an update that opposes the current gradient on up to $5\%$ of
    tensor-steps with warmup and up to $18\%$ without it. TAM and AM reduce this
    rate but do not remove it. AGAM's rate is exactly zero in most epochs of both
    runs. Its nonzero values are confined to the first eight epochs without warmup
    (up to $3.5\%$) and to isolated epochs, mostly near the end of cosine decay.
    When the alignment norm floor is inactive, \lemref{lem:descent} states that $\inner{\gt}{\ueff} < 0$ requires
  both $s_t < 0$ and $\|\mt{t}\| > (3+2\sqrt2)\,\|\gt\|$.}
  \label{fig:tel-r50-mis-opt}
\end{figure}

\begin{figure}[htbp]
  \centering
  \includegraphics[width=\textwidth]{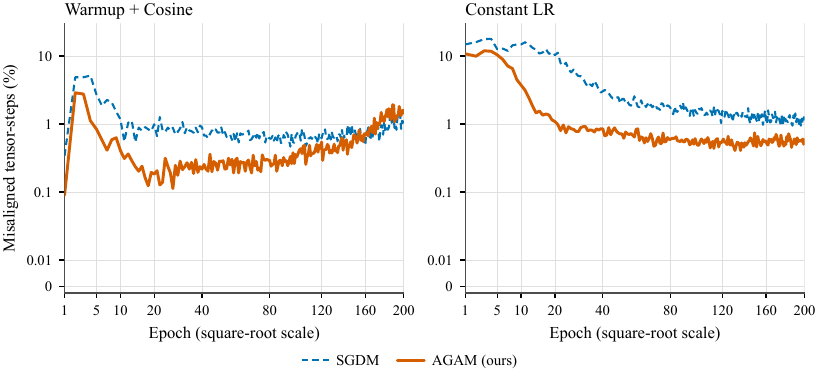}
  \caption{Misalignment between the gradient and the heavy-ball momentum buffer
    $\mt{t} = \beta\mt{t-1} + \gt$ for SGDM and AGAM-SGD on ResNet-50/CIFAR-100.
    Both optimizers maintain this buffer by the same recursion, because AGAM gates
    only the transient update and never writes the gated momentum back into the
    optimizer state. Any difference therefore reflects the trajectory AGAM follows,
    not a change to the stored momentum. For AGAM-SGD, $\mt{t}$ is also the
    proposed update, so its curve is the share of tensor-steps with $\gamk < 0.5$.
    Together with \figref{fig:tel-r50-mis-opt}, this isolates the effect of the
    gate: on the steps where AGAM's proposed update conflicts with the gradient, the
    gated update it applies almost never does. AGAM's buffer conflicts
    with the gradient less often than SGDM's for most of training: about
    $0.2$--$0.5\%$ against $0.6$--$1\%$ in the middle of the decayed run, and
    roughly half of SGDM's rate throughout the constant-rate run. The exception is
  the last $\sim$40 epochs of cosine decay, where AGAM's rate rises above SGDM's.}
  \label{fig:tel-r50-mis-buffer}
\end{figure}

\begin{figure}[htbp]
  \centering
  \includegraphics[width=\textwidth]{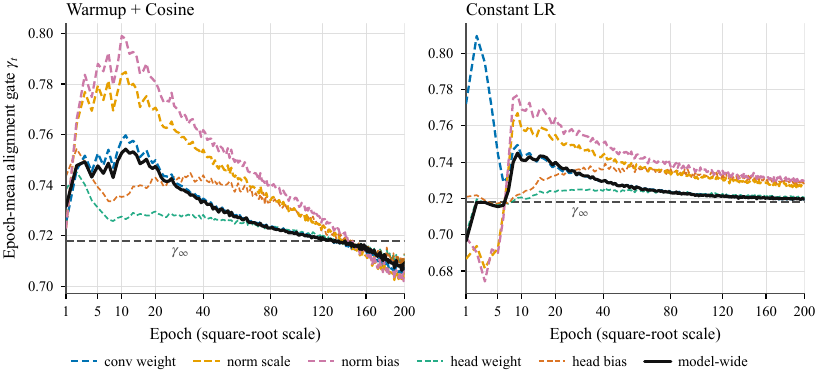}
  \caption{Ablation of gate granularity on ResNet-50/CIFAR-100. The network is
    trained with a single model-wide gate, computed from the cosine between the
    concatenated gradient and the concatenated proposed update of all tensors and
    applied to every tensor (black). At the same steps of the same run we also
    compute, without applying them, the per-tensor gates that AGAM would have used,
    and plot their epoch means for each parameter group (dashed). The concatenated
    cosine is dominated by the tensors with the largest gradient and update norms,
    so under warmup + cosine decay the model-wide gate follows the convolutional weights and largely ignores
    the other groups: normalization parameters call
    for gates up to $0.78$--$0.80$ while the model-wide gate stays near $0.75$.
    Without warmup the mismatch is sharper. In the first four epochs, convolutional
    weights call for $0.77$--$0.81$ and normalization parameters for
    $0.67$--$0.70$, on opposite sides of $\gamma_\infty$, and the model-wide gate
    ($0.70$--$0.72$) matches neither. The per-group curves closely resemble those
  of the per-tensor run in \figref{fig:tel-r50-groups}.}
  \label{fig:tel-r50-modelwide}
\end{figure}

We repeat the AGAM-SGD ($\beta = 0.9$) instrumentation on a GroupNorm ResNet-50 trained on CIFAR-100 for 200 epochs, also with learning rate $\eta = 0.1$ and batch size $B = 256$. The 161 parameter tensors are pooled into the same five groups as in \appref{sec:telemetry-r18}. The gate telemetry itself is reported in Figures~\ref{fig:tel-r50-mean}--\ref{fig:tel-r50-min}, misalignment in Figures~\ref{fig:tel-r50-mis-evo}--\ref{fig:tel-r50-mis-buffer}, and the granularity ablation in \figref{fig:tel-r50-modelwide}.

\clearpage

\subsection{AGAM-AdamW on MAE ViT pre-training}
\label{sec:telemetry-mae}

\begin{figure}[htbp]
  \centering
  \includegraphics[width=\textwidth]{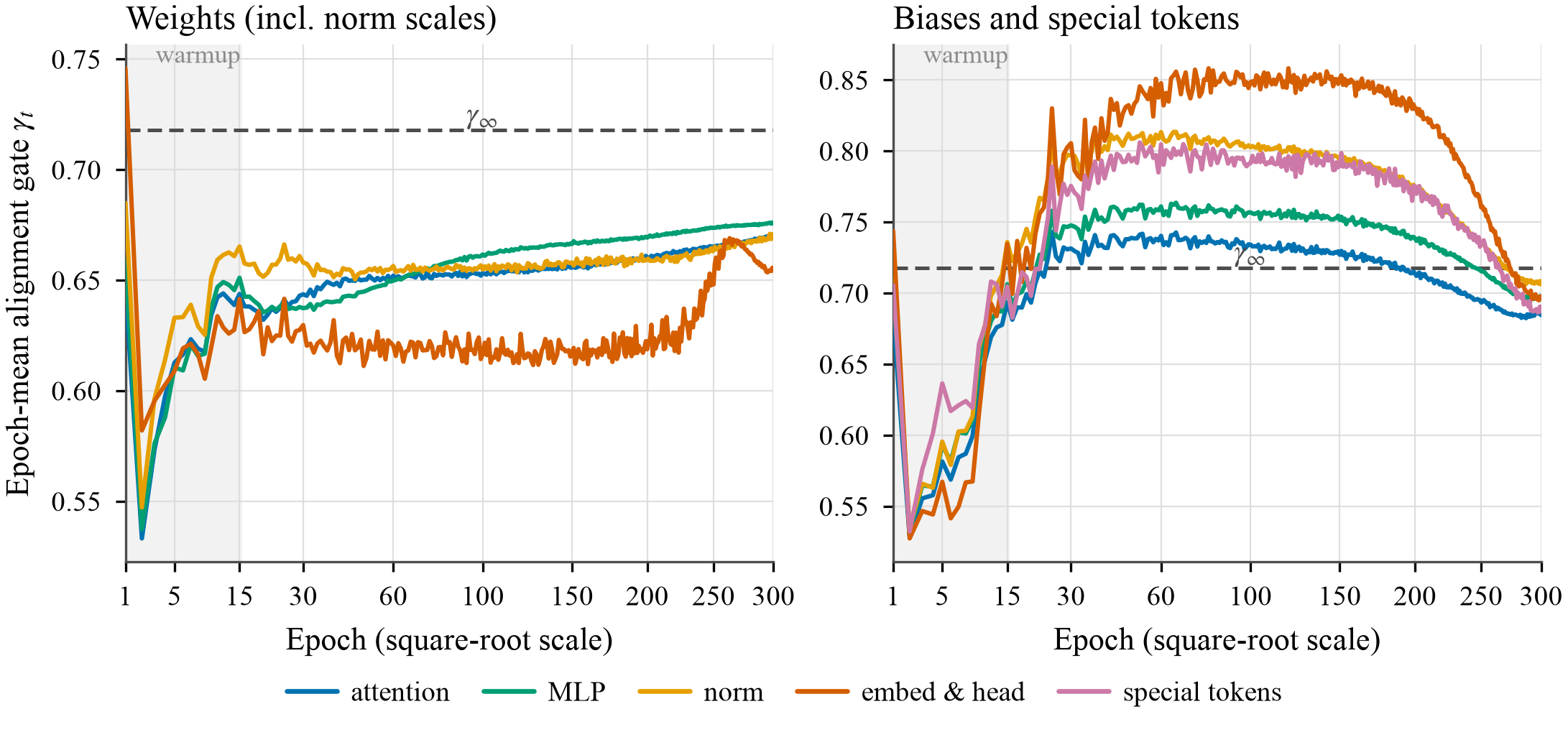}
  \caption{Epoch-mean AGAM-AdamW gate by module during MAE pre-training, for
    weights (left, normalization scales included) and for biases and special
    tokens (right). Every group drops to $0.53$--$0.58$ in the second epoch and
    recovers over the warmup. Weights then stay below the reference level for the
    entire run: attention, MLP, and normalization weights rise slowly from about
    $0.64$ to $0.67$, and the embedding and head weights stay near $0.62$ until
    about epoch 220. Biases and special tokens behave differently. After warmup
    they rise well above the reference level, from about $0.74$ for attention
    biases to $0.85$ for the embedding and head biases, and all of them fall below
    it again over the last hundred epochs. The same optimizer thus applies
    systematically different amounts of momentum to the weights and biases of a
  single module, which a shared gate could not represent.}
  \label{fig:tel-mae-groups}
\end{figure}

\begin{figure}[htbp]
  \centering
  \includegraphics[width=\textwidth]{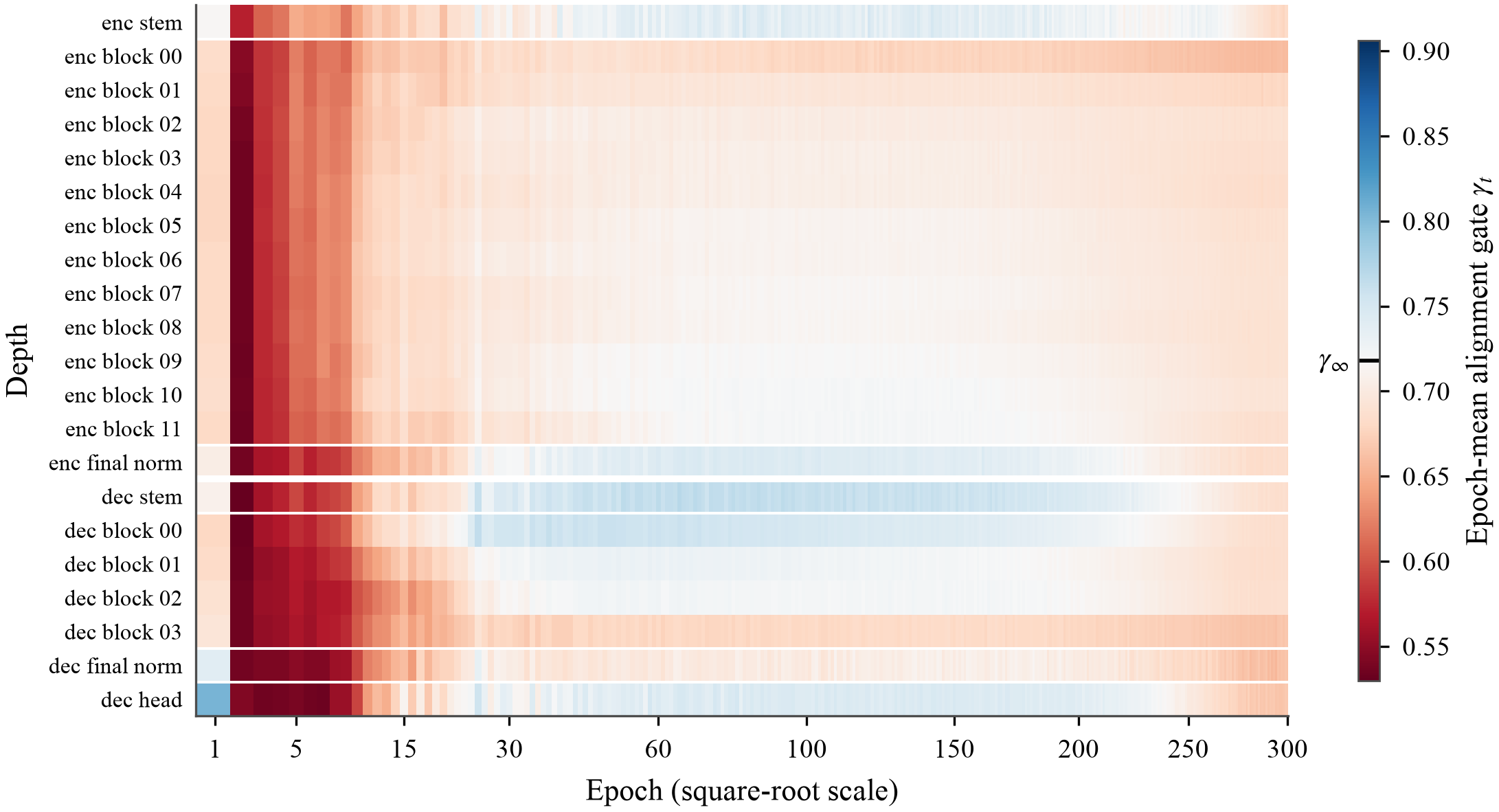}
  \caption{Epoch-mean AGAM-AdamW gate per depth position during MAE
    pre-training, on a diverging scale centered at $\gamma_\infty$. White lines
    separate the encoder stem, encoder blocks, encoder final normalization, decoder
    stem, decoder blocks, decoder final normalization, and prediction head. Every
    position is strongly damped during warmup ($\gamma_t \approx 0.53$--$0.62$ for
    epochs 2--10). Afterwards the encoder blocks remain just below the reference
    level for the rest of training, whereas the entry and exit points of each stack
    (encoder stem, encoder final normalization, decoder stem, first decoder block,
    and prediction head) sit above it from roughly epoch 30 to epoch 200. The first
    encoder block and the last decoder block are the most damped transformer blocks
  throughout.}
  \label{fig:tel-mae-depth}
\end{figure}

\begin{figure}[htbp]
  \centering
  \includegraphics[width=\textwidth]{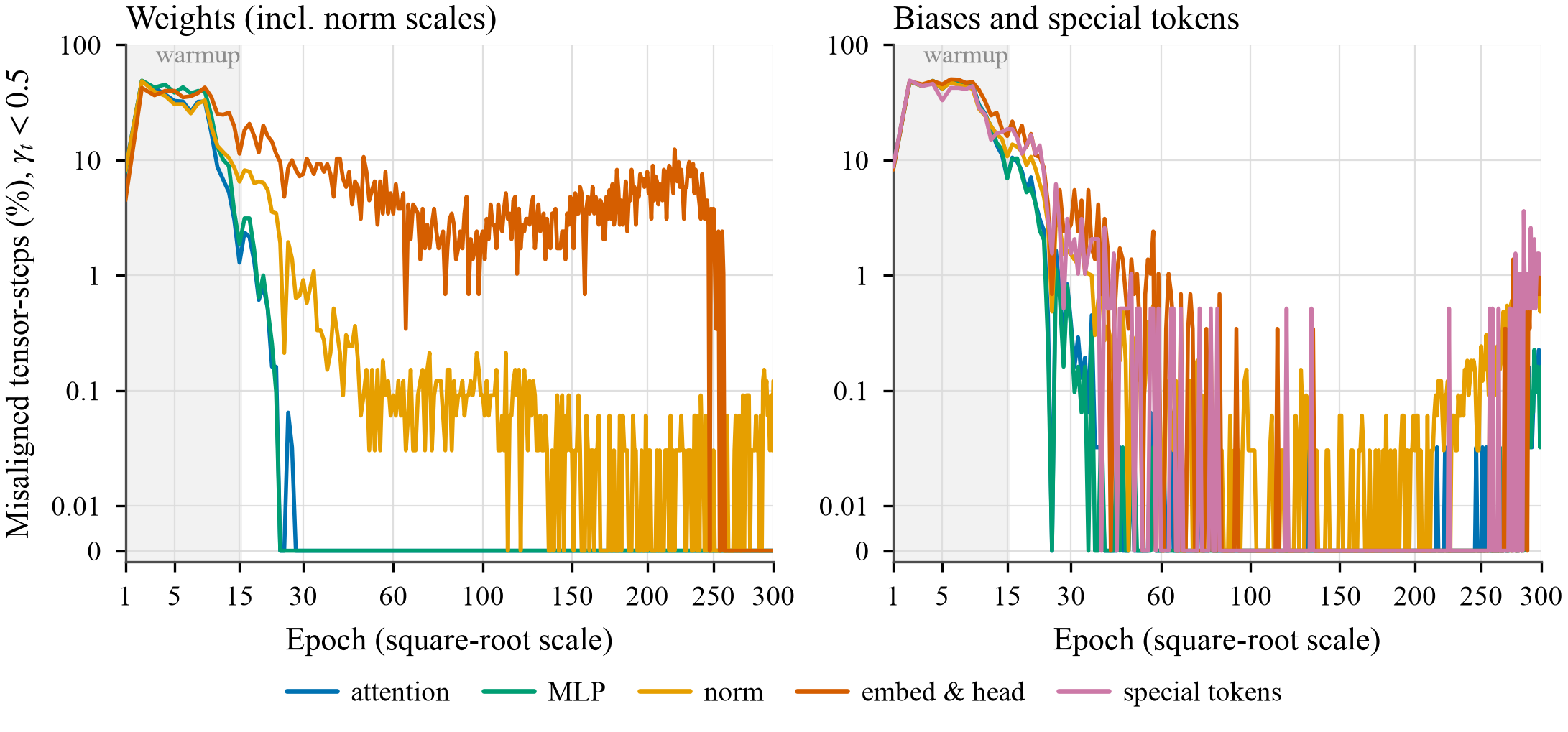}
  \caption{Share of misaligned tensor-steps ($\gamk < 0.5$) by module during MAE
    pre-training, for weights (left) and for biases and special tokens (right).
    Between epochs 2 and 10, the proposed update opposes the gradient on
    $30$--$50\%$ of tensor-steps in every group. After warmup, attention and MLP
    weights stop misaligning altogether by epoch 30, and normalization weights
    settle at or below $0.2\%$. The embedding and head weights are the exception:
    they remain misaligned on $1$--$10\%$ of steps until about epoch 250 and then
    drop to zero. Biases and special tokens fall to sporadic, mostly zero rates by
  epoch 60 and rise again to $1$--$3\%$ over the final fifty epochs.}
  \label{fig:tel-mae-mis-groups}
\end{figure}

\begin{figure}[htbp]
  \centering
  \includegraphics[width=\textwidth]{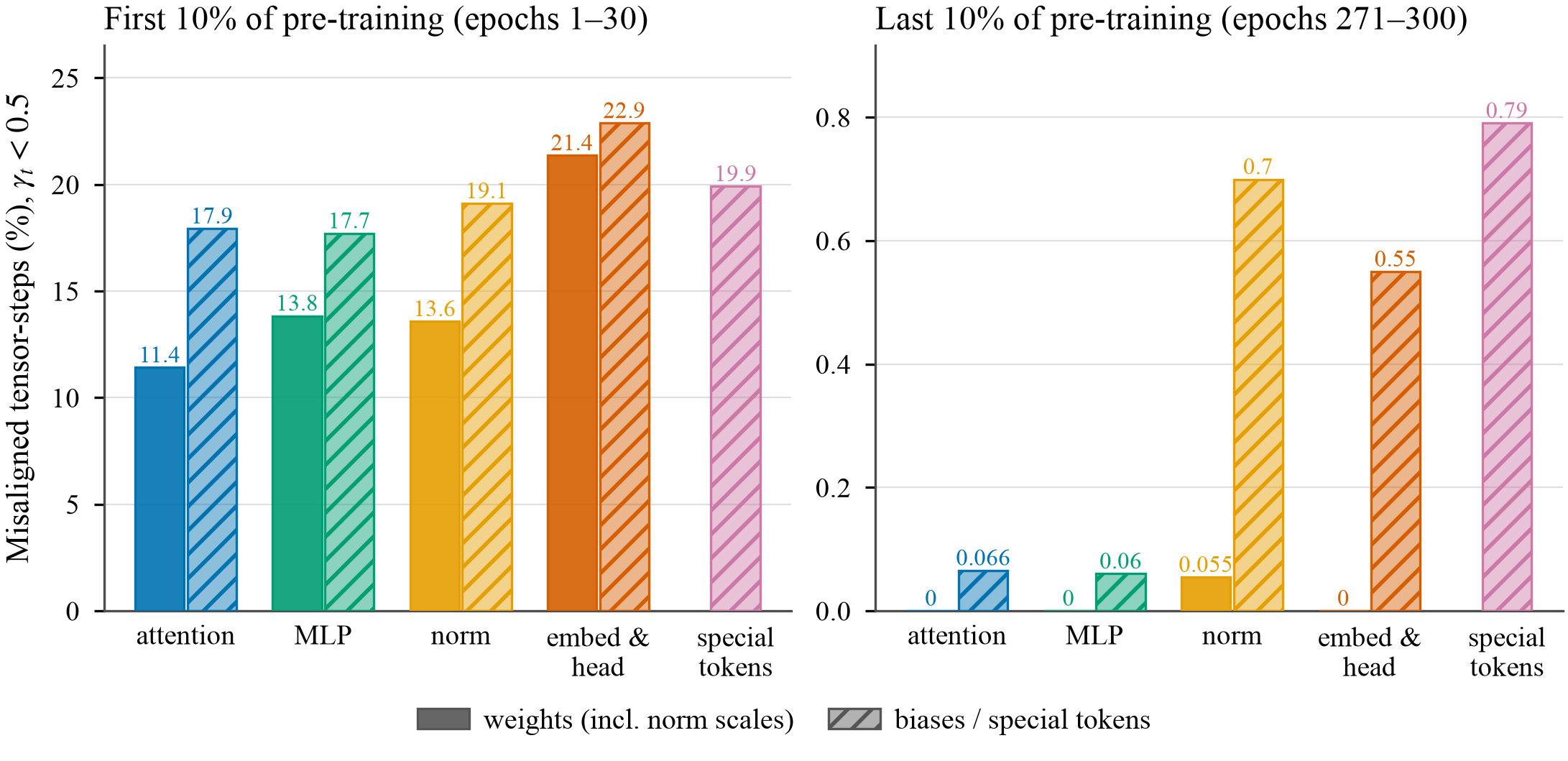}
  \caption{Share of misaligned tensor-steps by module in the first (epochs
    1--30) and last (epochs 271--300) 10\% of MAE pre-training. Solid bars are
    weights (including normalization scales) and hatched bars are biases and
    special tokens. Early in training every group is misaligned on $11$--$23\%$ of
    steps, and in every module the biases are misaligned more often than the weights. By the end,
    attention, MLP, and embedding/head weights are never misaligned and
    normalization weights only on $0.055\%$ of steps, whereas biases and special
  tokens still misalign on $0.06$--$0.79\%$.}
  \label{fig:tel-mae-mis-bars}
\end{figure}

\begin{figure}[htbp]
  \centering
  \includegraphics[width=\textwidth]{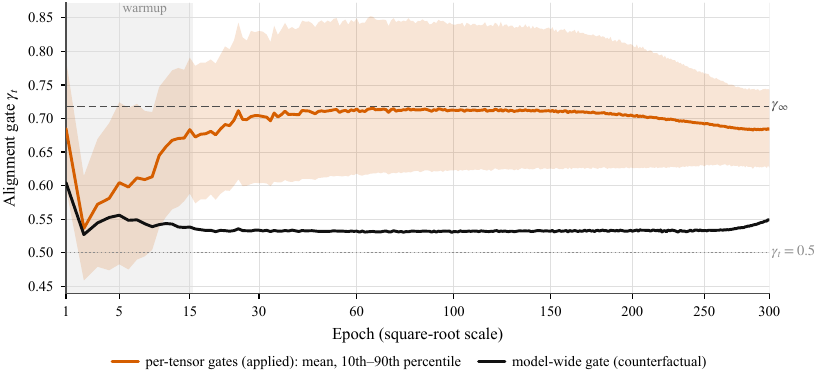}
  \caption{Per-tensor versus model-wide gating in AGAM-AdamW MAE pre-training.
    The orange line is the mean of the per-tensor gates applied during training,
    and the band covers their 10th to 90th percentiles. The black line is the
    model-wide gate that a single cosine between the concatenated gradient and
    proposed update would have produced at the same steps. It is computed but not
    applied. After warmup the per-tensor mean stays near $0.71$ and declines to
    $0.68$ by the end of training, while the model-wide gate remains at
    $0.53$--$0.55$, below the 10th percentile of the per-tensor gates from about
    epoch 12 onward. A model-wide gate would therefore have held every tensor at
    $\beta_{\mathrm{eff}} \approx 0.48$ for nearly the entire run, damping most tensors
  far more than their own alignment calls for.}
  \label{fig:tel-mae-modelwide}
\end{figure}

We record the same statistics for the AGAM-AdamW MAE pre-training run of
\secref{sec:vit}: 300 epochs, of which the first 15 are warmup (shaded in the
plots), with a 12-block encoder and a 4-block decoder. Tensors are grouped by
module (attention, MLP, normalization, patch embedding together with the
prediction head, and the learned special tokens), and each module is further split
into weights (including normalization scales) and biases. Here $\ut$ is the
preconditioned update $\mathbf{D}_t^{-1}\hat{\vm}_t$, so \eqref{eq:floor} does
not apply directly, and we draw $\gamma_\infty = 0.718$ only as a reference level.
Figures~\ref{fig:tel-mae-groups} and~\ref{fig:tel-mae-depth} report the gate,
Figures~\ref{fig:tel-mae-mis-groups} and~\ref{fig:tel-mae-mis-bars} misalignment, and
\figref{fig:tel-mae-modelwide} compares per-tensor and model-wide gating.

\FloatBarrier
\subsection{Does misalignment predict the gain?}
\label{sec:telemetry-gain}

The telemetry above describes when and where momentum (or proposed update) conflicts with the gradient. We now ask whether it predicts how much AGAM helps. For each training configuration, we average three statistics over its AGAM-SGD runs:
\begin{itemize}[leftmargin=1.5em,itemsep=1pt,topsep=2pt]
  \item \emph{Misaligned fraction} (frequency): the share of tensor-steps with $\cossim(\gt,\, \vm_t)<0$.
  \item \emph{Conflict mass} (frequency $\times$ severity): the mean of $\max(0,-\cossim(\gt,\, \vm_t))$ over all tensor-steps, which weights each misaligned tensor-step by how strongly the two directions oppose.
  \item \emph{Severity}: the ratio of the conflict mass to the misaligned fraction: the mean of $-\cossim(\gt,\, \vm_t)$ over the misaligned tensor-steps alone.
\end{itemize}
The target is the share of SGDM's final test error that AGAM removes. The configurations form a full grid at $B=256$ under the recipe of \appref{app:experimental-details}: both datasets, three architectures (ResNet-18, ResNet-50, and a GroupNorm VGG-16), both schedules, and five learning rates per combination (from $0.05$ to $0.8$, except for VGG-16 at a constant learning rate, where they run from $0.0125$ to $0.2$). In two of these $60$ configurations neither optimizer trains. The remaining $58$, of which $29$ belong to each schedule, all have matched SGDM and AGAM runs.

\begin{table}[ht]
  \centering
  \caption{Spearman rank correlation between misalignment statistics of AGAM-SGD and the share of SGDM's final test error that AGAM removes, over $58$ configurations on CIFAR-10 and CIFAR-100. Each statistic is averaged over the stated epoch window. The last column weights every epoch by its learning rate, which leaves the constant-rate values unchanged.}
  \label{tab:misalignment}
  \small
  \begin{tabular}{llccccc}
    \toprule
    & & \multicolumn{3}{c}{\textbf{Epochs}} & \multicolumn{2}{c}{\textbf{Whole run}} \\
    \cmidrule(lr){3-5}\cmidrule(lr){6-7}
    \textbf{Schedule} & \textbf{Statistic} & \textbf{1--20} & \textbf{21--150} & \textbf{151--200} & \textbf{Uniform} & \textbf{LR-weighted} \\
    \midrule
    \multirow{3}{*}{Warmup + cosine} & Misaligned fraction & $0.78$ & $0.48$ & $0.23$ & $0.49$ & $0.65$ \\
    & Conflict mass & $0.78$ & $0.50$ & $0.29$ & $0.52$ & $0.66$ \\
    & Severity & $0.73$ & $0.57$ & $0.36$ & $0.61$ & $0.70$ \\
    \midrule
    \multirow{3}{*}{Constant LR} & Misaligned fraction & $0.67$ & $0.73$ & $0.64$ & $0.72$ & $0.72$ \\
    & Conflict mass & $0.70$ & $0.72$ & $0.64$ & $0.73$ & $0.73$ \\
    & Severity & $0.77$ & $0.75$ & $0.66$ & $0.77$ & $0.77$ \\
    \midrule
    \multirow{3}{*}{Both schedules} & Misaligned fraction & $0.81$ & $0.55$ & $0.14$ & $0.55$ & $0.70$ \\
    & Conflict mass & $0.83$ & $0.58$ & $0.24$ & $0.63$ & $0.75$ \\
    & Severity & $0.83$ & $0.61$ & $0.43$ & $0.74$ & $0.78$ \\
    \bottomrule
  \end{tabular}
\end{table}

Early misalignment statistics strongly predict the gain under both schedules (\tabref{tab:misalignment}). Measured in the first $20$ epochs, the three statistics correlate with the gain at $\rho$ between $0.73$ and $0.78$ with cosine decay, between $0.67$ and $0.77$ at a constant learning rate, and between $0.81$ and $0.83$ over both ($p<0.001$ in every case). The prediction reliability of later misalignments depends on the schedule. With cosine decay, the correlation fades to between $0.23$ and $0.36$ in the last $50$ epochs because misalignment rises again late in training (\figref{fig:tel-r50-mis-evo}) but the steps are too small to change the outcome. At a constant learning rate the steps keep their size, and late misalignment remains nearly as informative as early misalignment ($0.64$ to $0.66$). The pooled late-window values therefore describe neither schedule. For the same reason, the uniform whole-run average is a weaker predictor under cosine decay ($0.49$ to $0.61$), and weighting each epoch by its learning rate recovers much of the signal ($0.65$ to $0.70$).

\begin{figure}[ht]
  \centering
  \includegraphics[width=\linewidth]{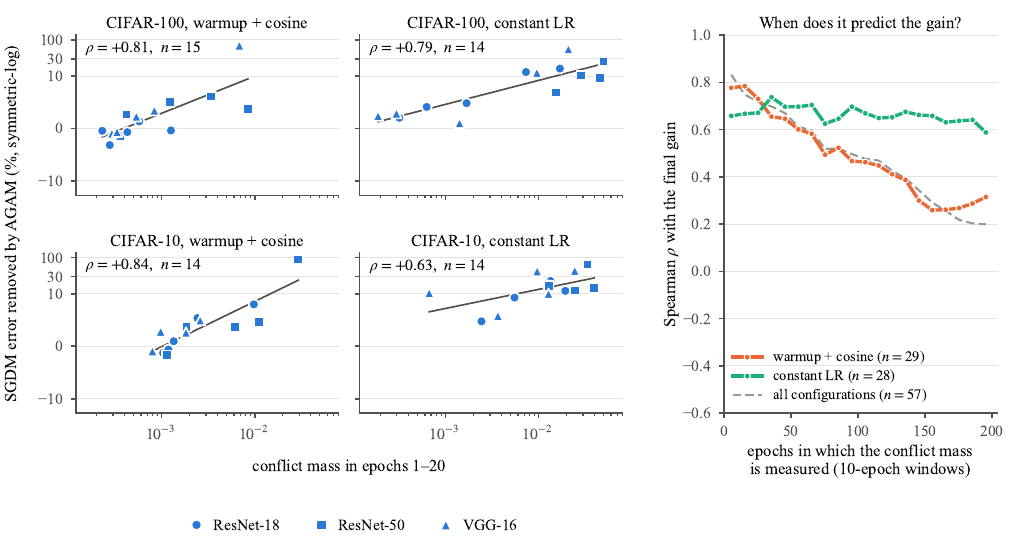}
  \caption{Conflict mass and gain over the configurations of \tabref{tab:misalignment}. \emph{Left:} share of SGDM's final test error removed by AGAM (symmetric-log axis, linear within $\pm10\%$) against the conflict mass in the first $20$ epochs, one panel per dataset and schedule and one marker shape per architecture. Each marker is one configuration averaged over its seeds, the line is a least-squares guide, and $\rho$ is Spearman's rank correlation. \emph{Right:} $\rho$ between the gain and the conflict mass measured in successive $10$-epoch windows, for each schedule and over all configurations (dashed). Here $n=57$ because one of the $58$ configurations logged only the misaligned fraction.}
  \label{fig:misalignment-gain}
\end{figure}

The left subplot in \Figref{fig:misalignment-gain} illustrates the same relationship for each dataset and schedule, and the right subplot shows the correlation by learning-rate schedule in $10$-epoch windows. Both subplots use the conflict mass measure, which together with severity is the strongest early predictor over both schedules ($\rho=0.83$ each). Severity, however, is the stronger predictor in the later windows and over the whole run (\tabref{tab:misalignment}). The correlation is positive in all four groups ($0.63$ to $0.84$), and pooling the ranks centered inside the groups gives $\rho=0.77$ (permutation $p<0.001$). In $10$-epoch windows it falls from $0.78$ to about $0.3$ under cosine decay and stays between $0.59$ and $0.74$ at a constant learning rate. The timing matches when AGAM's lead is built. Averaged over seeds, the gap in validation accuracy between AGAM and SGDM peaks before epoch $45$ in $50$ of the $58$ configurations. The relationship is not the learning rate in disguise. The logarithm of the learning rate alone gives $\rho=0.41$, and the early conflict mass keeps a partial correlation of $0.79$ after it is removed. It also holds for each model, with $\rho=0.87$ for ResNet-18, $0.85$ for ResNet-50, and $0.78$ for VGG-16, and along the learning-rate ladder of a fixed dataset, model, and schedule it is positive in $11$ of $12$ ladders. A median split gives a simple reading. In the $28$ configurations with above-median early conflict mass, AGAM beats SGDM in all $28$ and removes $21.9\%$ of its error on average. In the other $29$, it wins $18$ times and removes $1.8\%$. The relationship is not specific to this grid. Adding $16$ configurations with larger batch sizes, $40\%$ label noise, no warmup, or no normalization layers leaves the early correlations between $0.74$ and $0.77$. These rank correlations are measured over the configurations above and do not establish a causal effect. Within them, the relationship is reliable: it holds for every dataset, schedule, and architecture, and it persists on the additional configurations. Early misalignment is therefore a practical diagnostic. The first five epochs alone already give $\rho=0.82$ for both the misaligned fraction and the conflict mass, so a short probe run indicates how much AGAM is likely to help.

\clearpage

\end{document}